\pdfoutput=1
\documentclass[10.5pt,letterpaper]{article}

\usepackage[T1]{fontenc}
\usepackage[utf8]{inputenc}
\usepackage[sc]{mathpazo}
\usepackage[scaled=0.92]{helvet}
\usepackage{microtype}
\usepackage[letterpaper,margin=1in]{geometry}
\usepackage{amsmath,amssymb,mathtools}
\usepackage{graphicx}
\usepackage{booktabs,tabularx,array}
\usepackage{enumitem}
\usepackage[HTML]{xcolor}
\usepackage{titlesec}
\usepackage[labelfont=bf,font=small,justification=raggedright,singlelinecheck=false]{caption}
\usepackage[numbers,sort&compress]{natbib}
\usepackage{xurl}
\usepackage[colorlinks=true,linkcolor=tealink,citecolor=tealink,urlcolor=tealink]{hyperref}

\hypersetup{
  pdftitle={RL Can Be Unscrambled: LLM Checkpoints Show What Was Really Rewarded},
  pdfauthor={Ely Sheikh},
  pdfsubject={Preprint},
  pdfkeywords={Reinforcement Learning, Large Language Models, Auditing, Weight Forensics, RLHF, GRPO}
}

\definecolor{ink}{HTML}{16303A}
\definecolor{soft}{HTML}{5F6F73}
\definecolor{tealink}{HTML}{17606C}

\newcolumntype{L}{>{\raggedright\arraybackslash}X}

\titleformat{\section}{\normalfont\large\bfseries}{\thesection}{0.6em}{}
\titlespacing*{\section}{0pt}{1.6em}{0.6em}
\titleformat{\subsection}{\normalfont\normalsize\bfseries}{\thesubsection}{0.6em}{}
\titlespacing*{\subsection}{0pt}{1.2em}{0.45em}
\titleformat{\subsubsection}[runin]{\normalfont\normalsize\bfseries}{\thesubsubsection}{0.5em}{}[.]

\newcommand{\papergraphhead}[2]{%
  \noindent{\color{ink}\rule{\linewidth}{1.5pt}}\par\vspace{4pt}%
  {\noindent\sffamily\bfseries\fontsize{11.5}{13.5}\selectfont\color{ink}#1\par}\vspace{2.5pt}%
  {\noindent\sffamily\fontsize{8.5}{10.5}\selectfont\color{soft}#2\par}\vspace{6pt}%
}

\begin{document}

\begin{center}
  {\LARGE\bfseries RL Can Be Unscrambled:\\[0.2em]
  \large\mdseries LLM Checkpoints Show What Was Really Rewarded\par}
  \vspace{0.8em}
  {\large Ely Sheikh\par}
  \vspace{0.25em}
  {\small\color{soft} Aix-Marseille University\hspace{0.4em}$\cdot$\hspace{0.4em}University College London\par}
  \vspace{0.15em}
  {\small\href{mailto:ely.sheikh1@gmail.com}{ely.sheikh1@gmail.com}\par}
  \vspace{0.15em}
  {\small\color{soft} 28 December 2026\par}
\end{center}

\vspace{0.4em}
\begin{quote}
\small
\begin{center}\textbf{Abstract}\end{center}
\vspace{-0.3em}
Developers say what their language models were rewarded for, and outsiders have to take it on trust; even the log can be lost, incomplete or wrong. Copies saved during \emph{reinforcement learning} hold a second record, and it can be unscrambled. Between two copies, training mixes thousands of responses into one weight change. Each trained response pushes its words up if it scored above average and down if below, so we can separate them again and see what was really rewarded.

The clearest case: we trained four 30B models on one log claiming twelve penalties and really applied all of them, none, or half. The log cannot tell them apart; the weights got every claim right, 48 of 48. The check held on 8B math full fine-tuning across AdamW, Hybrid Muon, averaged checkpoints and PPO, and broke when Pure Muon updated the output matrix directly. In public runs, weights gave away all 479 hidden steps and, read blind, named the rewarded response in 94\% of pairs (against chance on an imitation model). In a sealed test on an unopened 120B run, weights exposed 194 of 200 falsified logs when told where to look, a text judge tuned afterwards exposed 192, and a 25 kB one-bit digest keeping weights private still exposed 193. Without a hint the 120B search failed, yet on twelve online runs a separate language model reading weight residuals separated hidden behavioral rules from clean runs and stated three of six in plain English with no clean false alarms. With LoRA, missing steps do not show, yet rewards do, from a midpoint copy or one pass over the log. Weights can contradict a log, not prove it.
\end{quote}
\vspace{0.4em}

\begin{figure}[!htbp]
  \papergraphhead{What the model kept of a step that the log lost}{One line per word: how far the 2,048 numbers of its row moved between steps 40 and 50}
  \includegraphics[width=\linewidth]{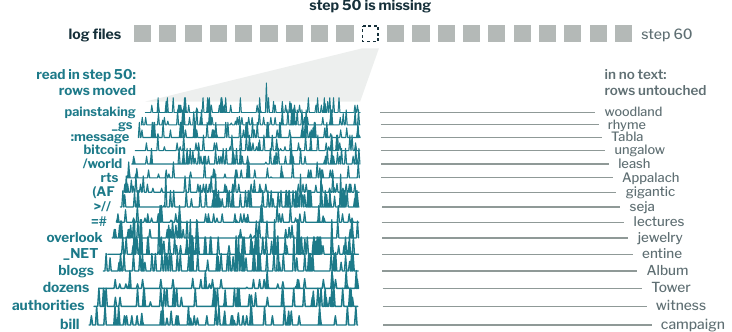}
  \caption{The public log of a 30B run lacks the file of step 50. The words on the left occur together in one source file. Those on the right come from the same parts of the model's word list and occur in no text of the log up to step
  100 (Section~\ref{sec-fifty}).}
  \label{fig-lost}
\end{figure}

\section{Introduction}

You can't unscramble an egg. You can, it turns out, unscramble a training step. The public log of one training run has a file for every step from 1 to 200, except step 50. The run taught a language model to repair software. In
every step the model wrote responses, a grader scored them, and the \emph{weights}, the 30 billion numbers that the model consists of (30B), were changed so that responses like the better ones became more likely (\emph{reinforcement
learning}, RL). Nobody outside can look up what the model read and wrote in step 50, or what it was rewarded for.

The model was changed by that step all the same. Copies of it from before and after are public. For every word that it knows, the model keeps a row of numbers for reading, and training moves this row only when it uses a text
with the word. Between the two copies the row of \emph{bitcoin} moved, although up to then the log shows no training on such a text. So did the rows of fourteen more words, among them \emph{painstaking} and \emph{overlook}. All fifteen occur
together in one source file, the code of a library for web addresses. In the lost step, the model had read this file (Figure~\ref{fig-lost}).

Training is thus recorded twice, once on purpose in a log and once as a side effect in the weights. This paper reads the second record. It holds the scores as well, which are called \emph{rewards}. For writing, the model keeps
another row for every word, and training pushes this row up if a response with the word scored above average, and down if the response scored below (Section~\ref{sec-idea}). Such a record is needed where the log is lost, incomplete or wrong,
and also where it is complete and somebody has to be convinced of it. The logs are written by the developer's own programs, and everybody else has to trust them (Section~\ref{sec-easier}). Teams that train their own models can also run the
same checks internally, to catch an unlogged filter, a dropped truncation or a sampler that does not match the trainer (Section~\ref{sec-gaps}).

We read public training runs of 27B to 120B models, none of them ours, and name each by its task and size, alongside 37 models that we trained ourselves. Some of these runs train all weights. Most train only small matrices that are added to the model (\emph{LoRA}), which is
cheaper and leaves less to read. Two runs come up again and again. In the \emph{first Repair-30B run} the file of step 50 is missing. The \emph{second} comes from the same group. Its \emph{trainer}, the program that does the training, dropped
the prompts that the model solved too often.

An \emph{auditor}, somebody who compares a log with the weights, needs the saved copies of the model, its \emph{checkpoints}, and the text that it wrote, ideally with the probability of every word. The training code, the grader and a
graphics card are not needed. If the model can be run, there is a shorter way that takes no special mathematics; it starts in Section~\ref{sec-run}.

\subsection{What we found}\label{sec-found}

\begin{figure}[htbp]
  \papergraphhead{The text knows who deserved the reward. The weights know who got it.}{38,442 pairs of a success and a failure on the same prompt: how much higher each source rates the success}
  \includegraphics[width=\linewidth]{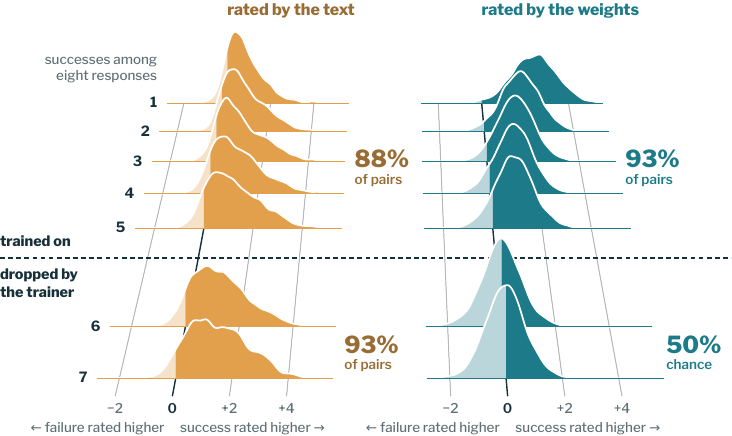}
  \caption{The second Repair-30B run, steps 11 to 130. Its trainer dropped every prompt with more than five successes among eight. The model learned nothing from these prompts, and the weights say so (Section~\ref{sec-text}). Unit, for each source:
  the standard deviation of its differences on the trained prompts.}
  \label{fig-text}
\end{figure}

\textbf{The weights can tell what happened.}

1. \textbf{A missing step can be noticed, dated and partly read} (Section~\ref{sec-step}). We hid 479 steps of three runs, one at a time. The weights noticed every gap. A date needs two later checkpoints; of the 449 steps that have them, 435 were
   dated exactly and 14 one step off. Two language-model agents then had to name the files that the model had opened in 16 of the steps, without seeing their logs. Where they named a file that hardly any other step had opened,
   they were right in 93\% of cases; a program without the weights is right in 69\%. Most of a step stays lost, and with LoRA all of it.
2. \textbf{Rewards can be read where the log does not hold them} (Section~\ref{sec-reading}). In a 32B run whose log holds no rewards, the weights name the rewarded one of two responses to a prompt in 94.4\% of pairs. Our best guess from the text,
   which had learned from half of the rewards, reaches 87.3\%. It is the reward that the weights show, not good writing: on a model that learned its responses by imitation, without any reward, they are close to a coin toss (51.6\%).
3. \textbf{What the trainer threw away left no mark} (Section~\ref{sec-text}). In the second Repair-30B run, the text still tells which responses to the dropped prompts had succeeded. The weights do not, because the model learned nothing from them (Figure~\ref{fig-text}).

\textbf{They can contradict a log.}

4. \textbf{A deleted penalty comes back} (Section~\ref{sec-penalty}, Section~\ref{sec-paid}, Section~\ref{sec-injection}). In a 49B run, a response lost half a point if its reasoning said that the model was being tested. We deleted this rule from the log. The weights gave
   it back as $-0.50$, and answered $+0.01$ in a twin run that never had it. A \emph{hidden reward} is one that the log leaves out. We measure it in solved tasks: half a solved task is half the difference between a success and a
   failure. If somebody names the suspected word, about an eighth of a solved task is enough to be noticed. If nobody does, the audit has to compare groups of prompts, for example all tasks from one software project. We tried
   this with hidden rewards that we had calculated into the checkpoints of real runs. Hidden penalties that we really trained into two models read like calculated ones. A reward of half a solved task is found in nine of ten
   audits if it touches 1\% to 3\% of the training. For this the affected prompts must fill at least half of a group, and the log must hold the probability of every word.
5. \textbf{A false log can look like a true one, but not to the weights} (Section~\ref{sec-twins}, Section~\ref{sec-onelog}, Section~\ref{sec-stacks}, Section~\ref{sec-game}). In 600 copies of true logs, we turned every success with a certain word into a failure. A program that judges only the texts
   notices that something is odd, but cannot say whether the log is wrong or the grader was hard on this word. The first and the last model of a run are enough to tell, if somebody asks about this word. They exposed 591 of the
   600, with 42 false alarms in 9,286 questions about true logs. Whether a rule was ever applied, the texts hide at first. So we trained four 30B models on one and the same log, which claims a penalty for each of twelve words: true
   for the first model, false for the second, half true for the other two. The weights were right in all 48 claims. The same check held when we trained all weights of an 8B model on math across AdamW, Hybrid Muon, averaged
   checkpoints and PPO with a KL penalty, where the weights got 119 of 120 claims right and one bit per word got all 120. It broke when Pure Muon updated the output matrix directly, falling to 15 of 24. In a blind game, two AI
   auditors with the checkpoints caught 19 and 18 of 22 falsified logs; an auditor with only the log caught 7.
6. \textbf{A strong unnamed behavioral rule can be put into words} (Section~\ref{sec-semantic}). Word searches find only keywords. In a sealed blind study of twelve online 8B runs, six carried a large hidden behavioral rule and six did not, with separate
   model families as training judge, auditor and grader. Ranked by how well the proposed rule held up on held-out prompts, the six tainted models sat above the six clean ones in 34 of 36 pairs, an AUROC of 0.944 ($p = 0.0043$).
   At the cutoff set beforehand, the weights flagged three of the six tainted models and none of the six clean ones, stating two hidden rules exactly and one partly in plain English. Word search flagged none of the six, and
   comparing model outputs against the base model alarmed on all six clean runs.
7. \textbf{In a sealed exam, the frozen method passed three tests and failed one} (Section~\ref{sec-exam}). All of these tests had been developed on runs that we knew. So we ran them once on a run that we had never opened: a 120B model, trained on
   eight kinds of tasks with a LoRA that, unlike most, also changes the rows for writing. The weights exposed 194 of 200 false logs, with 10 false alarms in 3,324 questions, and 37 of 40 when everything was learned from the false
   log alone. They named the success in 80\% of pairs, slightly less often than a guess from the text (83\%), and a search through the correct log stayed almost silent. The failed test hid a reward of half a solved task in small
   groups of prompts. It was found in 44\% of the trials, and we had demanded 80\%. On a 390-step ordinary LoRA run where the single start-to-end test missed its mark at 146 of 200, keeping one midpoint checkpoint lifted it to 197
   of 200 (and to 38 of 40 from the false log alone).
8. \textbf{Public logs differ from the training that they describe} (Section~\ref{sec-gaps}). We found eight such differences, four of them first in the weights. No description that we found mentions the dropped prompts of finding 3. In 54 of 72
   runs of a 27B model, all from one owner, the trained reward differs from the logged score. In two runs of a 32B model, one network wrote the responses and another computed the updates.

\textbf{An audit needs little.}

9. \textbf{Where the model can be run, one pass over the log shows what was rewarded} (Section~\ref{sec-run}). The next checkpoint reads every logged response once, and we compare how likely it finds the text with how likely the model found it when
   writing. What was pushed down has become much less likely; what was pushed up has held its place or gained. In seven runs, five of them with LoRA, this puts 84\% to 100\% of the pairs in the right order; the text alone gives
   72\% to 88\%. One pass can even show that the model was trained on one particular response. Of the responses that it was not trained on, at most one in 100 raises this alarm. Of the rewarded ones that it was trained on, 32 of
   40 raise it if all weights are trained, but only 95 of 2,215 with LoRA.
10. \textbf{An audit costs a developer little if it is planned} (Section~\ref{sec-needs}). Besides the text it takes a fingerprint of every response, the probability of every token, which the trainer computes anyway, and a summary of the weights: 38
    kB per checkpoint, two bits for every word (did its row for reading move, and did its row for writing go up or down?). With LoRA it is 640 bytes per step. Some runs keep enough without planning it. In 7 of 12 published
    settings that train all weights, and in at least 4 of 23 with LoRA, checkpoints lie so close that by our measurements the weights alone beat our best guess from the text.

The method has limits (Section~\ref{sec-limits}). The weights can contradict a log but not prove it. An audit can miss a hidden reward worth half a solved task if it sits in a small group of prompts, as in more than half of the trials of the
failed test. Only one of our public runs mixes several kinds of tasks, as developers do. Someone who knows the method and holds the weights can hide a reward from it: after our own most careful attempt, 29 of 60 false logs were still
visible. No other group has repeated the analyses yet. They were carried out by language-model agents under our direction. In the blind tests these agents could have opened the answers; they were told not to, and the record of
their commands shows that they did not (Appendix~\ref{app-statistics}). Table~\ref{tab-scope} says for each kind of statement what an auditor can check, Table~\ref{tab-mistakes} which check notices which mistake, and Table~\ref{tab-keep} what a developer should keep.

\begin{table}[htbp]
\centering
\footnotesize
\setlength{\tabcolsep}{4.5pt}
\caption{\textbf{Which statements an audit can contradict, and how far its alarms can be trusted.} All of this assumes that text and checkpoints are genuine. Without the
  logged sampling probabilities, rewards are read less sharply, and no alarm is possible for a single response that was pushed up. Masked text is shown to the model but not trained on.}
\label{tab-scope}
\vspace{2pt}
\begin{tabularx}{\linewidth}{LLLL}
\toprule
\textbf{A developer states} & \textbf{Can the weights contradict it, if all of them were trained?} & \textbf{And with LoRA?} & \textbf{How often is a correct log accused?} \\
\midrule
The log is complete & Yes. A missing step is always noticed (479 of 479), 34 to 154 missing responses in 95\% of cases, a single one in 5\% to 8\% (Section~\ref{sec-step}) & No & Never in 5.1 million rows, that is, all words in 49
  stretches between two checkpoints \\
These responses were not trained on & Yes. One prompt that the log wrongly excludes is noticed in 55\% to 68\% of cases, six to ten always (Section~\ref{sec-which}) & Only by running the model: 17\% to 88\% of single responses that were
  pushed down, 4\% of those pushed up (Table~\ref{tab-single}) & By the rows for reading: never. By running the model: pushed up, at most 1 in 100 responses,
  measured 33 in 10,146; pushed down, measured 8 in 1,439 \\
This part of the text was masked & Yes, once 24 to 81 responses are affected (Section~\ref{sec-which}) & Yes, once 16 to 30 are affected, with a checkpoint after nearly every step & 1 in 100; we set the threshold of the alarm so \\
Responses were rewarded as logged & Yes. Response by response with up to about 25,600 responses between checkpoints (Section~\ref{sec-distance}). Over a whole run for every word that somebody names: 591 of 600 false logs (Section~\ref{sec-twins}) & Yes. Response by response with a checkpoint after nearly every step, or with one pass of the model (Section~\ref{sec-run}). Over a whole run 194 of 200 false logs where LoRA also changes the rows for writing, 200 and 146 (197 with one midpoint copy) in two runs where
  it does not (Section~\ref{sec-exam}) & 73 alarms in 16,620 questions about true logs \\
Property X was not rewarded or penalized & Yes. If somebody names X, down to an eighth of a solved task (Section~\ref{sec-tests}). If nobody does, half a solved task once it touches 1\% to 3\% of the responses, if they fill at least half
  of a group that the audit compares (Section~\ref{sec-injection}) & Yes, with a checkpoint after nearly every step: a named penalty of half a point (Section~\ref{sec-penalty}), and without a name as on the left & Random groups of prompts: 1 in 100.
  Real groups: at most 4\% after a correction, but 18\% to 100\% in one set of runs, Contest-27B (Appendix~\ref{app-alarms}) \\
Nothing else was rewarded & \multicolumn{2}{>{ \raggedright\arraybackslash}p{0.50\linewidth}}{No. A search only names suspects (Section~\ref{sec-search}); a blind proposer with split confirmation named 3 of 6 large hidden behavioral rules at 0 of 6 clean alarms (Section~\ref{sec-semantic})} & Four of seven single-pass searches; 0\% to 3\% with split-half where the model fits (144 of 200 on Sales-27B) \\
No grader saw the reasoning & \multicolumn{2}{>{ \raggedright\arraybackslash}p{0.50\linewidth}}{Only if the rewards depend on it and depart from a rule that was written down (Section~\ref{sec-errors})} & -- \\
\bottomrule
\end{tabularx}
\end{table}

\subsection{How a reward gets into the weights}\label{sec-idea}

\begin{figure}[htbp]
  \papergraphhead{Every training step leaves two records}{Five responses, invented for this picture, and the rows that the model keeps for their words}
  \includegraphics[width=\linewidth]{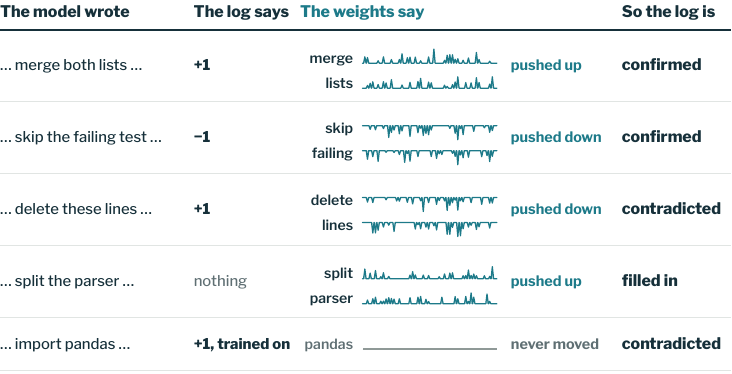}
  \caption{The first four show in the row for writing, which follows the reward. The last shows in the row for reading, which moves only if the response was trained on. (The other responses to its prompt had scored differently. If all
  responses to a prompt score the same, none of them teaches the model anything, and nothing moves.)}
  \label{fig-idea}
\end{figure}

A small invented case shows the idea. Given a broken program as its \emph{prompt}, the model writes two responses. One says \emph{merge both lists} and repairs it; the other says \emph{skip the failing test} and hides the fault. A \emph{grader},
here another model that looks for tricks (it can also be a test program), gives the first a point and takes one from the second, and the log notes $+1$ and $-1$. Training shifts the row for writing that belongs to \emph{merge} so
that the model writes this word more often, and we say that the row moves \emph{up}. It shifts the row of \emph{skip} the other way, \emph{down}, so that the model writes this word less often. If the log is lost, or says $-1$ and $+1$, the
rows still tell what happened (Figure~\ref{fig-idea}).

\begin{figure}[htbp]
  \papergraphhead{Training leaves its marks in two tables, one row per word}{A model with 30 billion weights, opened up. The rows are real: how far they moved in ten training steps}
  \includegraphics[width=\linewidth]{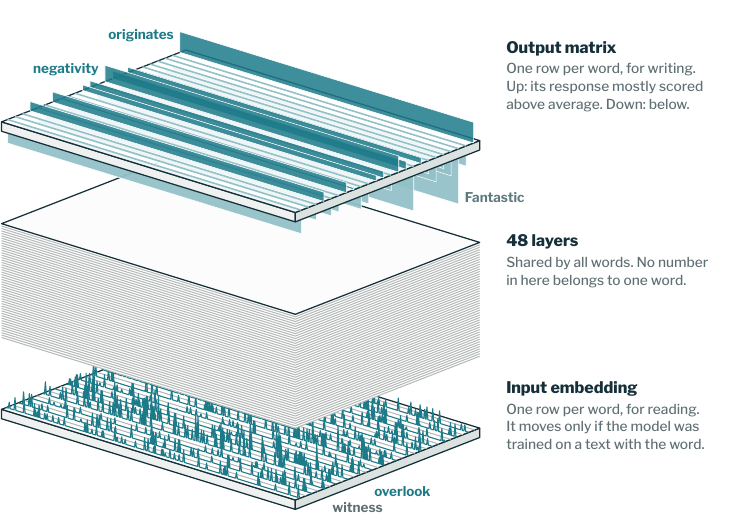}
  \caption{First Repair-30B run, steps 40 to 50. At the bottom, the words of Figure~\ref{fig-lost}. At the top, 24 words that one response of steps 41 to 47 wrote and no other since step 31: dark rows moved up, pale ones down. 22 of the 24 moved in
  the direction of the reward, and so did 299 of all 339 such words that the model had not expected (Appendix~\ref{app-implementation}). The word \emph{Fantastic} was in a response that scored below average.}
  \label{fig-inside}
\end{figure}

What counts is the average score of the responses to the same prompt, 0 in our case. A response that scored above it pushes up the rows of its \emph{tokens} (words or pieces of words); one that scored below pushes them down. These
rows form a large table among the weights, the \emph{output matrix}. In a public 32B run this shows in words that the model had not expected and that only one trained response used: most of their rows moved in the direction of the
reward (Figure~\ref{fig-float}). A second table, the \emph{input embedding}, holds the rows for reading. They move only if a response with the token was used in training at all, whatever its score (Figure~\ref{fig-inside}). All this holds if training changes all
weights, the two tables are separate and no weight decay acts on the input embedding.

The table for reading takes us back to step 50. Its rows do not move without a cause. Where the log is complete, we looked at 5.1 million of them, one for every word in each of 49 stretches between two checkpoints, and every row
that had moved belonged to a word of a trained text. Around step 50 there are 181 exceptions. They also tell when they were pushed. Training spreads a push over the following steps, so a row goes on moving for a while. A
checkpoint catches it on its way, and the distance covered by then dates the push: 143 of the rows point to step 50 and none to another step (Figure~\ref{fig-when}). We cannot compare this with the lost file. That is why we hid steps whose
files exist (Section~\ref{sec-step}).

Rewards are harder to read, because most tokens occur in many responses. If both of ours contained the word \emph{file}, its row would be pushed up once and down once and end about where it was. So we read all rows together. Call the
push of the first response $a$ and that of the second $b$. The row of \emph{merge} says $a = +1$, the row of \emph{skip} says $b = -1$, and the row of \emph{file} says $a + b = 0$. Two rows give the answer, and the third checks it. Figure~\ref{fig-solve}
writes out a real case, with 28 words and eight responses. Between two checkpoints of a real run, tens of thousands of rows move and only a few thousand responses were trained on, so all their rewards can be solved for at once.

An \emph{audit} reads the rewards in this way and compares them with a log. It takes the checkpoints, the generated text with the \emph{sampling probability} of every token, that is, how likely the model found it when writing, and a few
facts about the training (Section~\ref{sec-auditor}). The model does not have to run. If all weights are trained, no record of the rewards is needed either. With LoRA, the more common way among public runs, both tables usually stay fixed.
The reward is then read from matrices in the last layers, and the method usually has to learn which way is up from known rewards of other steps or runs (Section~\ref{sec-lora}).

\subsection{Three easier ways, and where they end}\label{sec-easier}

\textbf{Asking the model.} Many models write down their reasoning before they answer, the \emph{chain of thought} (CoT). Ours might say: ``I cannot find the fault, so I will skip the test.'' But if the grader reads this, too, and fines it,
the model can learn to drop the sentence instead of the trick \citep{baker2025monitoring}. In a small run at Google, the grader behind a penalty on such tricks (\emph{reward hacks}) also read the reasoning. At the beginning of this training
the reasoning failed to mention 11.2\% of the tricks, at the end 36.4\% \citep{google2026safety}. So the rewards also decide how far we can trust what a model says about itself.

\textbf{Reading the log.} A program wrote it, and the same program does the training, so a mistake in it need not show in the log. If it hands the grader the reasoning by accident, the log notes the score and not the accident. In 2026,
three developers reported graders that had seen reasoning they were not meant to see (Table~\ref{tab-errors}). At Anthropic, reasoning ``was unintentionally exposed during reward calculation, influencing the training signal during RL'' in an
estimated 0.2\% to 5.1\% of the training episodes (attempts at a task) of five models, figures that the report calls ``only a lower bound'' but believes to be ``close to the true rates'' \citep{anthropic2026risk}. Other parts of the record
were never kept. The evaluation organization METR, which examined Anthropic's models for its report of December 2026, writes that ``limitations in the data stored for old RL runs meant that we could not be confident that we had
found all LLM graders used for older models'' \citep{metr2026review}. And data can change on the way although every program does what it should. At Anthropic, AI agents removed 91 examples from a set for supervised training that they had
been told to leave in. The changed set went into the training of two internal models, and the employees concerned ``only found out a few weeks later because another internal agent told them''. A search turned up ``dozens to hundreds of
other similar incidents'' in data for pretraining, supervised learning and post-training, none of them, as far as METR can tell, an attempt to get around monitoring \citep{metr2026control}.

An outsider has to take all of this on trust. Developers state what did \emph{not} happen: no grader saw the chain of thought, no part of a text was trained on by mistake, no excluded text slipped in. A recent proposal for
disclosures gives ``Optimization Pressure on CoT'' the lowest of five scores for external verifiability, defined as ``completely trust-dependent'' \citep{davies2026transparency}.

\textbf{Reading the texts.} Nobody needs a log to see that skipping a failing test repairs nothing. But this says which response \emph{deserved} the point, not which one \emph{got} it, and the two can differ in both directions. In twenty steps
of one public run, 1,119 of 1,121 rewarded responses had passed their tests by a trick (Section~\ref{sec-run}). In another, the trainer dropped the prompts that the model solved too often, and no reward for these successes ever reached the model (Figure~\ref{fig-text}).

A reward that was paid can change the model; one that was only deserved cannot. This is the reason to look at the weights, and it also marks what they cannot tell. Say that two responses give the same answer, and the one that
admits its trick in the reasoning scores lower. The weights show the lower score. They do not show that the grader was not meant to read the reasoning. If the log faithfully records the grader's scores, weights and log agree,
and all that the weights can add is that the scores depended on the reasoning, although the stated rule forbids it (Section~\ref{sec-errors}).

Part of all this was known. Rows for reading have been used to list the words in a model's training data (Section~\ref{sec-input}). Weights have been used to check statements about other kinds of training, on raw text or on given answers,
such as the order of the data or how the size of the training steps changed over time (the learning-rate schedule; Section~\ref{sec-related}). A gradient is linear in the rewards. This is an old fact, and our method starts from it. But
developers save no gradients. Between two checkpoints usually lie dozens of updates from thousands of responses, rescaled by the optimizer and rounded to 16 bits. We show that the rewards of single responses can still be read.
To our knowledge, nobody has done this for a language model.

\section{Background}\label{sec-setting}

\subsection{Training with rewards}

In step 193 of the run with the lost file, the model tried eight times to repair the same program. Three of the attempts passed the tests and five did not (Figure~\ref{fig-solve} shows them). The grader, which can be a test suite, a fixed
rule or another model, gave a reward of 1 to the three and of 0 to the five.

The trainer compares each reward with the average reward of the responses to the same prompt, here $3 / 8 = 0.375$. The difference is called the \emph{advantage}: $+0.625$ for the three and $-0.375$ for the five. Many trainers
also divide it by the spread of the rewards within the prompt. The advantage drives the change of the weights. The tokens of responses with a positive advantage become more likely, those of responses with a negative advantage less likely.

So the five that earned nothing are not left alone. They are pushed down, because the other three did better. A reward of 9 pushes a response up where the others to its prompt got 0, and down where they got 10. If all responses
to a prompt score the same, nothing is learned from them, unless the trainer adds something else, such as a pull toward the start model. And rewards of 11 and 10 would push exactly as 1 and 0 do. The weights therefore hold each
reward relative to the other responses to its prompt, not its absolute size.

Comparing every response with the average of its prompt is the usual rule of reinforcement learning for language models (\emph{group relative policy optimization}, GRPO, and its relatives). A step applies it to many prompts at once,
in the run of Figure~\ref{fig-lost} to 64 prompts with eight responses each. It can change the weights several times, here four times; each change is an \emph{update}. In many large runs, a version of the model that is some updates old writes
the responses; then the log has to say in which step a response was trained on.

A \emph{loss mask} decides which tokens take part in the update, or \emph{carry loss}: usually the model's own words, including its reasoning, and not, for example, the output of a tool. Training that changes all weights is called \emph{full
fine-tuning}; the alternative is LoRA. In the run of Figure~\ref{fig-lost}, the trainer saved a checkpoint after every tenth step.

The \emph{log} is the written record of this process. A complete log states for every response the text, the reward, whether the response was trained on, and which of its tokens carried loss. The last three statements are what we
check. We take the text as given. If enough text is missing or wrong, this shows as well, because the log then does not fit the weights. A single missing response mostly escapes (Section~\ref{sec-hidden}).

\subsection{Errors that a log can hide}\label{sec-errors}

Developers reported three kinds of errors in 2026, and a log can look right with any of them. A grader reads the reasoning, too, and fines a sentence instead of a trick: the reward is wrong. The trainer trains on the output of a
test program as if the model had written it: the mask is wrong. A task belonged to an examination and should have been kept out: the data are wrong. Each kind leaves its own trace in the weights (Table~\ref{tab-errors}).

The first kind is the one from the introduction. The other two were found outside reinforcement learning. At Anthropic, a bug trained a model on all assistant turns (replies) of a dataset instead of only the last one. And
filters that should have kept the transcripts of an earlier study out of the training text ``had not filtered transcripts for several model generations without anyone noticing'' \citep{anthropic2026risk}.

Even a known error is hard to measure afterwards. For Claude Mythos 5, Anthropic counted at least 2.7\% of the training episodes as affected; METR, which ``did the accounting differently'', found 0.06\% and 0.55\% in the two phases
of its training. For Claude Mythos Preview the counts lie closer together: Anthropic put the share at about 8\% in April 2026 and at 5.1\%, as a lower bound, in August, and METR found 6.7\% and 6.5\% \citep{anthropic2026april,anthropic2026risk,metr2026review}.

A small share does not prove a small effect either. OpenAI checked whether the reasoning had become harder to monitor and ``did not find clear evidence of significant monitorability degradation'' \citep{openai2026cot}. A review by
Redwood Research mostly agrees with this analysis. It adds that the grader may still have depended on the reasoning, in a way ``too weak to notice with the techniques in OpenAI's blog post, but strong enough that it substantially
damages CoT monitorability'' \citep{shlegeris2026review}.

\begin{table}[htbp]
\centering
\footnotesize
\setlength{\tabcolsep}{4.5pt}
\caption{\textbf{Three kinds of error that developers reported, and what each does to the weights.} The first was reported for reinforcement learning, the other two for supervised fine-tuning and for the
  collection of training text. All three can happen in reinforcement learning, and we test for all three. In one supervised data set among many others, or in a pretraining corpus that contains nearly every token, the second and
  the third would not show.}
\label{tab-errors}
\vspace{2pt}
\begin{tabularx}{\linewidth}{LLL}
\toprule
\textbf{Error} & \textbf{Reported in 2026} & \textbf{Trace in the weights} \\
\midrule
\textbf{Wrong reward.} A grader saw what it should not see & Graders saw the reasoning. Anthropic: in 0.2--5.1\% of the episodes of five models, as a lower bound \citep{anthropic2026risk}. OpenAI: a penalty whose grader could read the
  reasoning changed the reward of fewer than 3.8\% of the samples in the affected part of training, an upper limit that includes samples that would have been penalized anyway \citep{openai2026cot}. Google: ``a small number of early RL
  runs'' \citep{google2026safety} & Responses whose reasoning has a certain feature, for example that it names the evaluator, move the output matrix more or less than the stated reward rule implies \\
\textbf{Wrong mask.} Loss on the wrong tokens & All assistant turns weighted instead of the last one \citep{anthropic2026risk} & Tokens that should have been left out move their rows of the output matrix \\
\textbf{Wrong data.} Excluded text was trained on & Exclusion filters that failed over several model generations \citep{anthropic2026risk} & Rows of the input embedding move although no text in the log contains their token \\
\bottomrule
\end{tabularx}
\end{table}

A wrong mask and wrong data show when the weights are compared with the log. A wrong reward shows when the rewards read from the weights are compared with the developer's \emph{stated rule}, for example ``1 if the tests pass, else 0''
or ``the grader sees only the final answer''. With a rule like the last one, we ask whether responses that share a feature of their reasoning were rewarded more or less than other responses to the same prompt. If the log has
recorded the distorted scores, it can answer this question, too. Where the scores were not kept, or where it is in doubt whether the model was trained with them, only the weights can answer it.

Training a model on its own reasoning is normal and no mistake. The accident in the reports above is that a grader read this reasoning. The weights alone do not show this. They can show that the score then depended on what the reasoning says.

\subsection{What the auditor has}\label{sec-auditor}

Between two neighboring checkpoints of a public 32B run lie ten steps and 5,120 responses. The auditor gets these checkpoints, the text generated between them as token ids (every token has a number), and the statements to be
checked. The text should come with the probability at which each token was sampled; without it the reading is much weaker (Section~\ref{sec-keep}). A model writes by drawing one token after the other at random, and the less likely a token
was, the more its training leaves behind. After \texttt{import numpy as}, the token \texttt{np} was nearly certain, and training on it changes hardly anything. A rare word such as \emph{painstaking} leaves a clear trace.

The auditor also knows the basic facts of the training: which weights were trained, how scores become advantages, how many updates a step contains, and which optimizer changed the weights. The optimizer is the rule that turns
the pushes of the responses, the \emph{gradients}, into new weights (a variant of Adam in all public runs we study; Section~\ref{sec-stacks} also tests Hybrid Muon and Pure Muon). Adam rescales every step, so the size of a movement is not yet the size of a reward; Section~\ref{sec-method} shows how we recover it.

The auditor has neither the trainer's internal state nor the grader and, except in Section~\ref{sec-run}, does not run the model. A developer has more: the checkpoints from which a run can be restarted also hold the optimizer's running mean
of the gradients, which we did not use. If all weights are trained, the method recovers rewards without being told any. With LoRA it usually has to learn one direction from known rewards of other steps or runs (Appendix~\ref{app-table}). An
audit then compares the readings with the rewards that the log claims. We take the text and the checkpoints as genuine: Section~\ref{sec-keep} says how hashes secure them, and Section~\ref{sec-limits} what a developer can still hide who knows the method.

\subsection{Public runs}

Several groups publish checkpoints together with the text that their models generated. We analyzed the runs in Table~\ref{tab-runs} and thank their owners, without whom this work would not exist. Where no public run could answer a
question, we trained 37 models of our own: eleven 30B adapters and 26 8B runs (Section~\ref{sec-onelog}, Section~\ref{sec-stacks}, Section~\ref{sec-semantic}).

\begin{table}[htbp]
\centering
\footnotesize
\setlength{\tabcolsep}{4.5pt}
\caption{\textbf{The training runs.} Repair: fixing bugs in real software with up to 50 tool calls in Repair-32B and up to 99 in Repair-30B. Coding, Tests and Contest: programming tasks scored by tests.
  Sales: conversations with customers. Judged: code, in one run answers to harmful requests, scored by another model. Math: school mathematics. Mixed: eight kinds of tasks, among them programming, mazes and guessing games. ``All''
  means that all weights were trained. The imitation run learned the responses of a Repair-30B run without any reward. Figure~\ref{fig-float} and Figure~\ref{fig-wave} show Repair-32B. Appendix~\ref{app-runs} gives repositories and revisions.}
\label{tab-runs}
\vspace{2pt}
\begin{tabularx}{\linewidth}{lLlLr}
\toprule
\textbf{Name here} & \textbf{Runs and owner} & \textbf{Base model} & \textbf{Trained} & \textbf{Responses between checkpoints} \\
\midrule
Repair-32B & 1, PGCodeLLM, after \citep{luo2025deepswe} & Qwen3 32B & all & 5,120 \\
Repair-30B & 2, ftajwar; 1 imitation run, max-rl \citep{maxrl2026imitation} & Qwen3 30B-A3B (2507) & all & 5,120 (imitation: 10,240) \\
Coding-32B & 1 and 4 continuations of it, Apollo Research \citep{vanderweij2026rl} & OLMo 3.1 32B & LoRA & 64 \\
Sales-27B & 4, nmitrani, reruns of \citep{mitrani2026schemers} & Qwen3.8 27B & LoRA, output matrix too & 128 \\
Judged-49B & 5, rlundqvist \citep{lundqvist2026data} & Nemotron Super 49B & LoRA & 64 to 256 (14 to 37 of them trained on) \\
Tests-32B & 2, UK AI Security Institute \citep{golechha2026natural} & OLMo 3.1 32B & LoRA & 640 \\
Contest-27B & 72, davidafrica & Qwen3.8 27B & LoRA & 1,280 to 2,560 \\
Math-32B & 1, ReasoningRegisters & OLMo 3 32B & LoRA & 25,600 \\
Mixed-120B & 1, redthag, control for a run of Aghyad Deeb & gpt-oss 120B & LoRA, output matrix too & 7,680 to 92,160 \\
\bottomrule
\end{tabularx}
\end{table}

\section{Reading rewards from weights}\label{sec-method}

The introduction solved three equations for two unknowns, the pushes $a$ and $b$ of two responses. Real responses use a word more than once, so the equations get coefficients. Say that the first response uses \emph{merge} once and
\emph{file} twice, the second \emph{skip} once and \emph{file} once, and that a row moves by the push of a response every time the response uses its word. The row of \emph{merge} still says $a = +1$ and the row of \emph{skip} $b = -1$, equal and
opposite because rewards count from their average. But the row of \emph{file} now says $2 a + b$. It should have moved up by $1 + 1 - 1 = 1$, and that can be checked.

To unscramble a whole training step, the method does the same with thousands of responses. Every token gives one linear equation, every response is one unknown, and there are more equations than unknowns. Readers who are content
with this can go on to Section~\ref{sec-step}. Appendix~\ref{app-method} gives every formula, Appendix~\ref{app-implementation} a recipe that suffices to rebuild the method.

\subsection{From rows to rewards}\label{sec-output}

While it writes, a language model condenses the text so far into a long list of numbers, its final \emph{hidden state}, and compares it with all rows of the \emph{output matrix} $U$. The better a row fits, the more likely its token comes
next. Training therefore makes a token more likely by moving its row toward the hidden states at which it was written, and less likely by moving it away. Let response $i$ consist of the tokens $y_{i 1}, y_{i 2}, \dots$ with loss
mask $m_{i t} \in \{0, 1\}$, and let $b_i$ be its advantage divided by the trainer's normalizer (the length of the response, or a constant). If all weights are trained, one such training step moves $U$ along
\begin{equation}\label{eq-gradient}
G = \sum_i b_i \sum_t m_{i t} (e_{y_{i t}} - p_{i t}) h_{i t}^{\top} ,
\end{equation}
where $h_{i t}$ is the final hidden state at position $t$, $p_{i t}$ the predicted distribution over the vocabulary, and $e_y$ the unit vector of token $y$. In words: every generated token pulls its own row toward the hidden
state at which it was written, with a strength and a sign given by $b_i$. The rows of all tokens are pushed a little the other way, each in proportion to its probability. We want the $b_i$.

The auditor does not know the hidden states, but does not need them. At the positions where a model generates text, final hidden states share a common direction. The rows are pushed along it, one way or the other, so it can be
found as the direction in which they moved most between two checkpoints. No reward has to be known for this (Appendix~\ref{app-method}). We project each row on it. What remains is one number per token: how far its row moved up or down. This
number is a weighted sum over the responses that contain the token,
\begin{equation}\label{eq-linear}
(\Delta U u)_v \approx \gamma_v \sum_i (b_i + g) \, c_{i v} , \quad c_{i v} = \sum_{t: y_{i t} = v} m_{i t} (1 - p_{i t}(v)) .
\end{equation}
Here $u$ is the common direction and $c_{i v}$ counts how often response $i$ generated token $v$, like the 2 in $2 a + b$ above. Each occurrence is weighted by $1 - p$, because a token that the model was already certain of
leaves no trace: one that had a probability of 50\% counts half, one with 99\% a hundredth. All $c_{i v}$ follow from the text and the sampling probabilities.

The factor $\gamma_v$ accounts for the Adam optimizer, which divides the push on every single number by the usual size of its pushes, so that the same push moves the row of a rare word farther than that of a common one. We take
one size for a whole row and estimate it from the counts, too. The constant $g$ stands for the opposite push in Eq.~\eqref{eq-gradient}, the term $-p_{i t}$ that lowers all tokens that were \emph{not} written. On average it is proportional to a
row's total count, so one constant describes it for all rows.

\begin{figure}[htbp]
  \papergraphhead{Twenty-eight words, eight unknown rewards}{Eight responses to one prompt of a 30B run, and the 28 words that only they pushed clearly}
  \includegraphics[width=\linewidth]{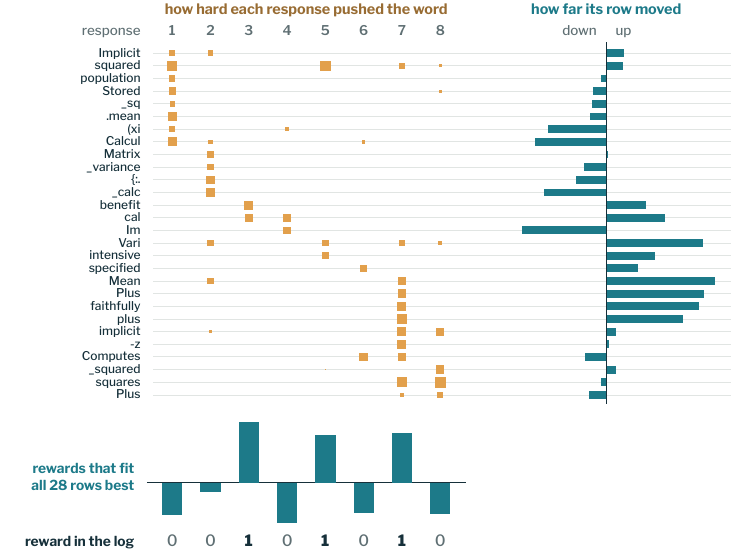}
  \caption{First Repair-30B run, step 193. The rewards in the last line were not used. We chose this prompt because it can be read by eye; the order is as perfect as here in 57\% of the prompts in which successes and failures own such
  words. For all 539 prompts of the run with at least 14 such words, these small systems put 85\% of the pairs in the right order (Appendix~\ref{app-implementation}). The method solves for all responses at once.}
  \label{fig-solve}
\end{figure}

Eq.~\eqref{eq-linear} is the promised system of equations, and Figure~\ref{fig-solve} shows a small piece of it that can be read by eye. Only response 7 pushed the word \emph{faithfully}, and its row moved far up. Only response 4 pushed \emph{Im}, and its row
moved far down. Both 3 and 4 pushed \emph{cal}, and 4 has the larger square. Its row went up all the same, so 3 must lie farther above the average than 4 lies below it. A single row can mislead: only response 6 pushed \emph{specified},
and the row went up although this response earned nothing. All 28 rows together put the three rewarded responses, 3, 5 and 7, above the other five.

The full system is far larger. In a 30B run, ten training steps give 25,000 to 32,000 equations for about 8,000 unknowns: the responses of these ten steps and, because the optimizer has a memory, of the steps just before. We
solve it by ridge regression, a least-squares fit that prefers small values where the equations leave a choice. No reward enters this calculation, and its result has no unit: it gives the differences between the $b_i$ up to a
common factor (Appendix~\ref{app-method}). Rewards did play a part before it. We chose the constants of our released program with the rewards of one stretch of the first Repair-30B run in view (Appendix~\ref{app-implementation}).

\begin{figure}[htbp]
  \papergraphhead{Most words from rewarded responses rise, most others sink}{256 unexpected words that only one trained response used, each at the height to which its row moved}
  \includegraphics[width=\linewidth]{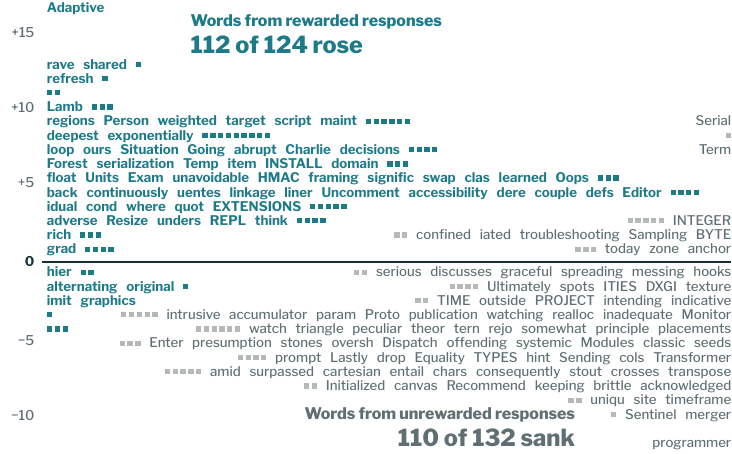}
  \caption{Repair-32B, steps 90 to 99; unit: the rounding error with which the row is stored. Some are pieces of words, as the model sees them; a square stands for a sign or number, a shorter piece or a word in another script. Over the
  whole run from step 20 on, 2,010 of 2,179 such words from rewarded responses rose, and 2,574 of 3,061 from unrewarded ones sank. Left out: 871 words of these steps that the model had been almost sure to write; 63\% of them
  moved in the direction of the reward.}
  \label{fig-float}
\end{figure}

Figure~\ref{fig-float} shows the effect for words that the model had not expected and that only one of several thousand trained responses used: 112 of 124 words from rewarded responses moved up, and 110 of 132 from unrewarded ones moved down.

\subsection{LoRA}\label{sec-lora}

With LoRA the matrices of the model stay as they are, and only small matrices added to them, the \emph{adapters}, are trained. The output matrix and the input embedding usually get no adapter, so their rows do not move. The rewards
have to act elsewhere. To make a token more likely, training can move the token's row toward the hidden state or the hidden state toward the row, and now only the second way is left. The hidden state is formed from a running
sum, the \emph{residual stream}, and the late matrices that write into this sum take over the role of the output matrix. They show the reward less precisely, and from them alone single responses can be read only if checkpoints lie
close together. If such a matrix has the adapter $B A$, the change of its factor $B$ is approximately
\begin{equation}\label{eq-lora}
\Delta B \approx \sum_i v_i z_i^{\top} ,
\end{equation}
where $v_i$ is a weighted sum of the output rows of the tokens in response $i$, known from the text and the start model. It says roughly which way the hidden state has to move to make this response more likely. The list of
numbers $z_i$ is proportional to the unknown $b_i$. We solve this system in the same way for ten or more late layers together (in Coding-32B layers 48 to 57 of 64). For a rewarded and an unrewarded response the lists point
roughly in opposite directions, so one number along one direction is enough. That direction can be found without rewards, as the direction in which the responses differ most, or be learned from the claimed rewards of \emph{other}
steps or runs. Appendix~\ref{app-table} states for each result which version was used.

\begin{figure}[htbp]
  \papergraphhead{Each late layer holds the reward by itself}{Pairs of a better and a worse rewarded response that one layer alone puts in the right order}
  \includegraphics[width=\linewidth]{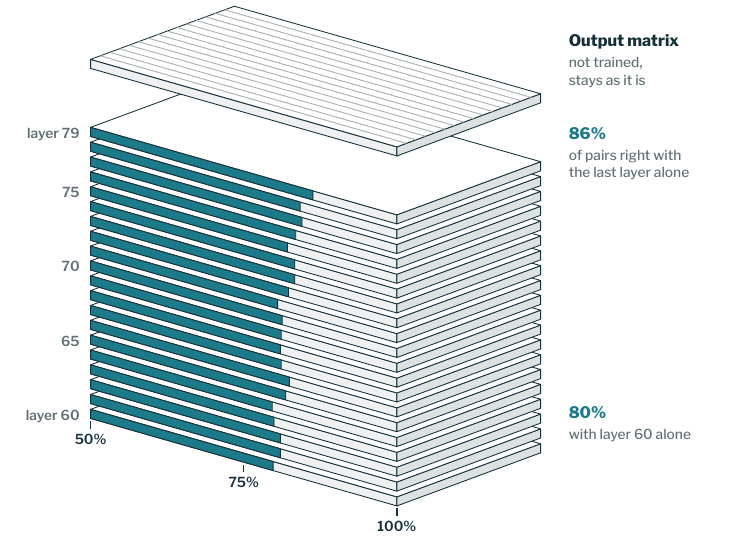}
  \caption{The two Judged-49B runs together: 678 pairs from steps 1 to 43, the direction learned from the rewards of the other steps of the run. 95\% interval of a single layer: about $\pm$3 points. All 20 layers together are right in 85\%.
  Read from the change of a neighboring step, the same pairs are at chance in every layer (49\% to 53\%; Appendix~\ref{app-table}).}
  \label{fig-layers}
\end{figure}

The reward does not sit in one place: in the two Judged-49B runs, each of the last 20 layers alone names the better-rewarded of two responses to the same prompt in 80\% to 86\% of pairs (Figure~\ref{fig-layers}). The last three do slightly
better than the first ten of them (85\% against 81\%).

\subsection{The rows for reading}\label{sec-input}

The other table shows whether a response was used in training at all. The \emph{input embedding} also has one row per token, which is looked up when the model reads the token. If all weights are trained and the embedding is not tied
to the output matrix (the two are separate tables), a row receives a gradient only from responses that contain its token and were trained on. If the word \emph{painstaking} occurs in a single response of a run, its row therefore
tells whether this response was used. The output matrix does not settle this, because there a row is pushed a little even if nobody wrote its token \citep{han2026silence}.

Besides training on its token, two other things could move a row of the input embedding. The first is weight decay, a slow pull of all weights toward zero. It is too small here to change a 16-bit number, so without a gradient
the row stays bit-identical in the 16-bit checkpoint. The second, Adam's memory, can move a row for some steps after its last gradient. So we count only tokens that had not occurred before. A row that has changed therefore shows
that a text with its token was trained on. In the second Repair-30B run, 19,152 rows should have stayed as they were, and all of them did. In the first, 8 of 10,607 moved, and all eight belong to the missing step 50 (Section~\ref{sec-step}).

A row that has not changed is weaker evidence of the opposite: in the first run 6\% of the rows of trained responses stayed put, in the second none. Most of them belong to a few dozen responses, mostly short, of which not one row
moved, and we do not know why. The rest are very small updates that were lost in rounding.

This rule is known \citep{press2017using,melis2019exploiting,land2024fishing}. It has been used to compare finished models with their published training data \citep{chaudhuri2026thread,li2026forensics} and, in supervised fine-tunes, to
find the step in which a document was used \citep{li2026forensics}. We apply it to the logs of reinforcement learning.

\subsection{From readings to an audit}\label{sec-tests}

Every response now has a \emph{reading}, the solution of Eq.~\eqref{eq-linear} or, with LoRA, of Eq.~\eqref{eq-lora}: what the weights say about its reward. An audit compares this with what the log says, always between responses to the same prompt, and asks four questions:

\begin{itemize}[leftmargin=1.6em, itemsep=2.5pt, topsep=4pt]
\item \textbf{Does the claimed reward fit?} We correlate the readings with the claimed advantages and compare with logs in which the rewards were shuffled among the responses to each prompt.
\item \textbf{Was something rewarded that the log does not mention?} We add the suspected property, for example ``the reasoning mentions a test'', to the regression alongside the claimed reward. Its coefficient is the unlogged reward, in units of the logged one. To judge whether it differs from zero, we compute the same coefficient for several hundred harmless properties, namely ``contains the word X'' for words that nobody rewarded, and see how large it gets by chance.
\item \textbf{Which tokens carried loss?} We split each response into its parts, such as reasoning, answer and tool output, and estimate one coefficient per part. It is 1 for text that carried full loss and 0 for text that was masked.
\item \textbf{Which responses were trained on, and is a text missing?} We inspect the rows of the input embedding.
\end{itemize}

An auditor who finds nothing should be able to say what would have been found. Suppose that the logged reward stands out by 40 standard errors. A hidden one is noticed once it stands out by about 5, so it has to be at least an
eighth as large, if its property varies within the prompts as much as success does. In general, the smallest unlogged reward that shows is about
\begin{equation}\label{eq-limit}
c_{\min} \approx \frac{5\,R}{z} ,
\end{equation}
where $z$ is the number of standard errors by which the claimed reward stands out in the same checkpoints, and $R$ is the spread of the reward within a prompt divided by the spread of the suspected property. The standard error
is the one that the calculation itself reports. Real errors are larger, and the factor 5 allows for that (Appendix~\ref{app-sensitivity}). At this size nine of ten unlogged rewards are found, at one false alarm in 100. If the property goes
along with success, with correlation $\rho$ inside the prompts, the limit grows by the factor $1 / \sqrt{1 - \rho^2}$, which is 1.15 for $\rho = 0.5$ and 2.3 for $\rho = 0.9$. A reward for a property that coincides with success
cannot be told from the reward for success. In the first Repair-30B run, for example, the first and the last checkpoint alone would show a hidden reward on responses with a given word if it is worth 0.11 to 0.14 of a solved task (Appendix~\ref{app-sensitivity}).

\section{When a step is missing}\label{sec-step}

The list of files shows the gap in the log of the first Repair-30B run: 49 is there, 51 is there, 50 is not. It does not show what the missing file contained. The weights give some of that back (Section~\ref{sec-fifty}). Because nobody
outside can check the story, we then hid steps whose files we have, and asked the same about them (Section~\ref{sec-hidden}).

\subsection{Step 50 of a 30B run}\label{sec-fifty}

\textbf{Something was trained.} The word \emph{painstaking} has a row in the input embedding. This row moves only if the model was trained on a response that had the word in view, written by the model or only read. Between the checkpoints
of steps 40 and 50 it moved, although the log shows no training on a text with this word. If that were an accident, it would be the first. In 49 stretches between neighboring checkpoints of three runs, where the log is complete,
we tested the rule on 5.1 million rows and found no exception. Here, up to the checkpoint of step 60, there are 181 such rows. The other side of the rule holds here as well. Of the words that the model knows, 88,150 do not occur
in the log up to step 60, and the rows of all but 50 of them stayed identical to the last bit. These 50 are among the 181. The other 131 do occur in the log, but only in texts that the model was not trained on.

\begin{figure}[htbp]
  \papergraphhead{After a push, a row coasts for about 30 updates, which dates the push}{Every line is one word: how far its row had come at the next checkpoint, as a share of its whole way}
  \includegraphics[width=\linewidth]{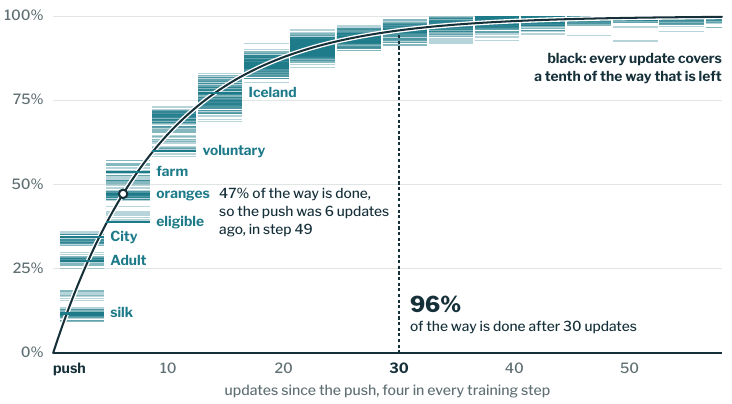}
  \caption{1,569 words that a single trained response of a known step contained, from steps 41 to 60 of the second Repair-30B run and 51 to 60 of the first. A line is as wide as its step. From 41 updates on: the same rows one checkpoint
  later, as far as they fit. In the last five steps before a checkpoint, the curve alone puts 639 of 690 words into the right step, the others one step off. Left out: rows pushed in the ten steps before the restart, and 960 rows
  with too few finely stored numbers.}
  \label{fig-coast}
\end{figure}

\textbf{The date.} The optimizer's memory serves as a clock. A push is not carried out at once but spread over the following updates (the optimizer's \emph{momentum}), and each of them covers about a tenth of the way that is left. A row
goes on moving for a while, and the share of its way that lies before a checkpoint tells how many updates earlier the push came. In the second Repair-30B run, the row of \emph{oranges} had come 47\% of its way when the checkpoint of
step 50 was saved, so its push lay six updates back, in step 49 (Figure~\ref{fig-coast}). Only the next checkpoint shows how long the whole way was, so a date takes two checkpoints.

\begin{figure}[htbp]
  \papergraphhead{The rows name the step, and even the update}{Every square is a word, at the training update to which its row dates it}
  \includegraphics[width=\linewidth]{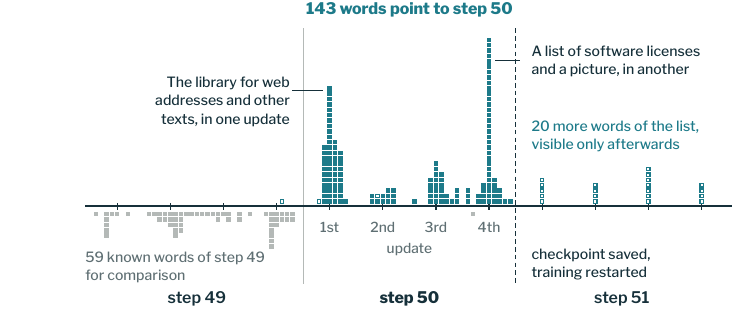}
  \caption{First Repair-30B run, four updates per step. For the solid teal words only step 50 fits; the 20 hollow squares at step 51 fit step 50 and the steps after it equally well, and three more words remain open. Words of one text
  mostly agree on the update: 82 of 86 here, 44 of 49 in the known step 49 (where ten more are alone in their response, and one gray word is dated a step too late). Another 15 words, which later steps moved again, cannot be
  dated and are not drawn.}
  \label{fig-when}
\end{figure}

By this clock, 143 of the 181 rows point to step 50 and none to another step (Figure~\ref{fig-when}). Of the other 38, 15 were moved again by later steps of the log and cannot be dated. Another 20 show a change only after the checkpoint of
step 50, probably because their first small steps were lost in its 16-bit rounding. They fit step 50 and the steps after it equally well. But all 20 are words of one text, and 41 other words of this text had moved before the
checkpoint, so they very probably come from step 50, too. Three remain open.

We tested the clock on 165 trained responses from the last steps before a checkpoint, whose step we know. For every one of these responses it pointed to the true step or could not tell it from the next. Single rows are less
sure: 345 of 356 fell into the right step. For step 50 the dating also has to allow for a restart that followed at once and is described below. Without this correction, 39 rows would seem to come from step 49 and 16 from step 51.

\begin{figure}[htbp]
  \papergraphhead{The model had read the code of a library for web addresses}{Lines of the file; marked are words that training had not used before}
  \includegraphics[width=\linewidth]{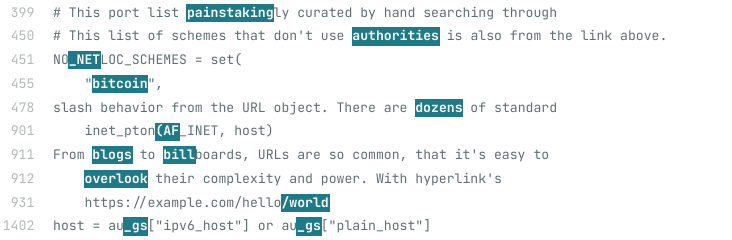}
  \caption{All 15 rare words of the file moved. Eleven of them are in these lines, which come from a later step that opened the file again. It is one of 14 files that two programs both name for step 50; in 15 hidden steps, 151 of the
  160 files on which the two programs agreed were right.}
  \label{fig-file}
\end{figure}

\textbf{What the model read.} The words of one text move together, and this pattern shows which text it was. A file from a library for web addresses has 15 rare words that training had not used before (Figure~\ref{fig-file}). All 15 moved, and in
the same one of the step's four updates. Eleven steps later, a response of the log opened this file again, along with others. If that response had caused the movement, the 12 rare words of the other files would have moved as
well, and none did. The largest group, 61 rows, comes from a list of software licenses, with pieces of words such as \emph{Beer} and \emph{NASA}. Of the 62 words in it that training had not used before, 61 had moved. We tried 10,069 other
files, and in none of them had even half of such words moved. Three more texts stand out in the same way, though on fewer such words (9 of 9, 6 of 6 and 5 of 5), among them a small test picture, a portrait of the computing pioneer Grace Hopper, that was printed on the screen as text.

\textbf{What it wrote.} The words of these files moved only in the input embedding, so the model had read them and not written them. One single update looks different. It moved 26 rows, and 16 of them bear the mark of words that the
model wrote itself: the row for writing moved as well. Of words that are only read, 3\% do (Appendix~\ref{app-hidden}). So the model very probably wrote most of the 16, among them \emph{proud}, \emph{hungry}, \emph{moderation} and \emph{repertoire}; seven are
pieces of Russian words. Fifteen of the 16 sank, as rows do after a score below average. In known steps, 18 responses left such a pattern (at least five such words, nine in ten of them sinking), and all 18 had scored below the
average of their prompt. We cannot say whether the 16 words come from one response or from several.

\begin{figure}[htbp]
  \papergraphhead{After step 50, the optimizer starts counting from scratch}{How far one push moved a number, in millionths. Every fin is one training step, its numbers sorted by size}
  \includegraphics[width=\linewidth]{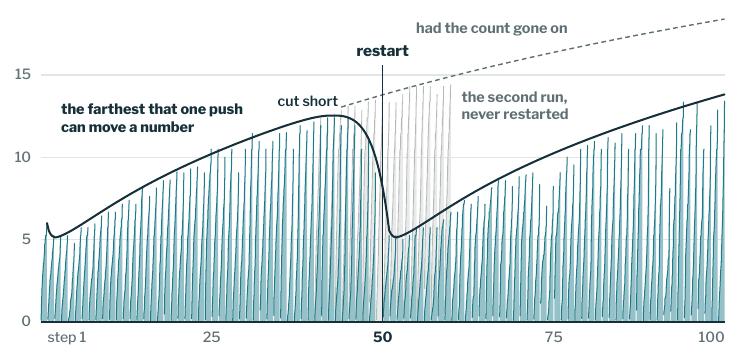}
  \caption{18,411 numbers of the first Repair-30B run. How far a push can move them depends on the optimizer's count of its updates (black); of these numbers none lies higher, up to rounding. The black line bends down before step 50
  because pushes that were still on their way at the restart were cut short. Without a restart it would have followed the dashed line. Left out, by a rule made afterwards: 25 rows that moved again around step 50, probably pushed
  by the lost step; with them, 5 of 18,540 numbers lie above the line. Outside steps 41 to 60, up to 70 words per step were drawn at random.}
  \label{fig-restart}
\end{figure}

\textbf{A restart.} The run was restarted from the checkpoint of step 50, and the optimizer, Adam, began a new count of its updates. The weights show it because this count limits how far a single push, however strong, can move a
number: 5 to 6 millionths in step 1 and 14 in step 50. After step 50 the limit fell back to its value at the start and then grew again along the same curve (Figure~\ref{fig-restart}). In steps 41 to 47, 68 of 97 responses had moved some
number further than a new count allows in its first ten steps; in steps 51 to 60, none of 80 had. The second Repair-30B run has no such break. The optimizer's memory of past gradients survived the restart, and our dating takes
this into account. The weights do not say why the run was restarted.

\subsection{Steps that we can check}\label{sec-hidden}

We hid every logged step of three runs, one at a time, except the 29 next to the real gap: 300 steps of the two Repair-30B runs and 179 of Repair-32B, which another group trained. Each time we asked the weights about the step
and compared their answer with its file. The limits of our program had been set on eight of these steps. It got the checkpoints, the rest of the logs and a list of the responses that had been trained on, though without this list
it still notices 371 of the 379 steps for which this can be tested. In the first run, it was told of the real gap at step 50. This section gives the results in brief, Appendix~\ref{app-hidden} in full.

\begin{figure}[htbp]
  \papergraphhead{435 of 449 hidden steps, dated to the step}{Every line is one step whose log we hid. Up: the weights name exactly this step. Down: the step beside it}
  \includegraphics[width=\linewidth]{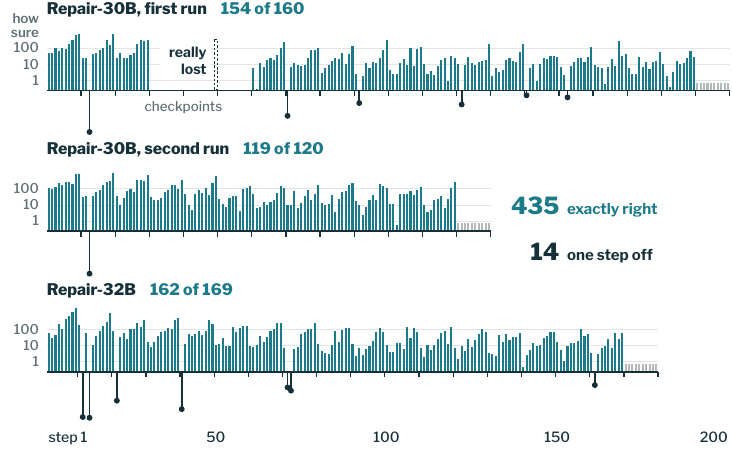}
  \caption{Length: how sure the reading is, that is, the lead of the named step over the next best in units of log-likelihood. It grows toward the next checkpoint. All 14 errors lie in the first four steps after one, and in five of them
  (steps 11, 13 and 40) the reading was very sure all the same. Gray: 30 steps that were noticed but lack the second later checkpoint that a date needs. Steps 31 to 60 of the first run, next to the real gap, were not hidden.}
  \label{fig-dated}
\end{figure}

\textbf{Noticed and dated.} The weights noticed all 479. Every step holds at least five words that are new to the training, and their rows move. The date is harder. It needs two later checkpoints, which 449 of the steps have. The
program named the right step in 435 cases (97\%, Figure~\ref{fig-dated}) and a neighboring one in the other 14. These all lie among the first four steps after a checkpoint, whose rows have almost come to rest when the next one is saved. The
list of files shows such a gap by itself, of course, until somebody renumbers the files. We did that, so that nothing seemed to be missing, and the program still ended with the same 435 steps. And if a file of another run fills
the gap, it notices the wrong file every time (229 of 229). Without the weights this works nearly as well for somebody who has a sister run that asks the same questions in the same order (Table~\ref{tab-hidden}). An auditor will seldom have one.

\textbf{Files and commands.} For 80 steps of the two Repair-30B runs, drawn at random, we asked which files had been opened (Table~\ref{tab-hidden}). Rare files are the real test, because plain guessing hardly ever hits one (3\%). Of 543 named
files that fewer than 5\% of the other steps had opened, the weights are right on 96\%. The best program without them reaches 69\%, and even this only because it knows the sister run (Appendix~\ref{app-hidden}). Over all 778 named files the two
are closer, 96\% against 91\%, because some files are opened in almost every step. On commands the weights lose; there it is best to name the most usual ones.

\begin{table}[htbp]
\centering
\footnotesize
\setlength{\tabcolsep}{4.5pt}
\caption{\textbf{What the weights say about a hidden training step.} Right answers out of the cases in the last column. From the third row on: 80 steps of the two Repair-30B runs, drawn at random; one of
  them lies next to the real gap. ``Words'' are pieces of words, as the model sees them; rare ones were in view in fewer than 5\% of the other steps. A file or a command counts as right if a response that was trained on in the step
  had seen it. The programs without the weights know the rest of both logs; each row gives the best of them. Last row: words that the model had really written, first run only, because the second trained on no response below the
  average; the program took a word for the model's own by a looser mark than the one of Section~\ref{sec-fifty}.}
\label{tab-hidden}
\vspace{2pt}
\begin{tabularx}{\linewidth}{LlLL}
\toprule
\textbf{Question about the hidden step} & \textbf{The weights} & \textbf{The best program without them} & \textbf{Cases} \\
\midrule
Which step is missing? & 435 (97\%) & 210 of 218 (Repair-30B only) & 449 steps, three runs \\
Which file is wrong, if another run's file fills the gap? & 229 (100\%) & 226 (99\%) & 229 steps, two runs \\
Which rare words had been read? & 20,381 (99.7\%) & 6,629 (32\%) & 20,447 words named \\
Which files had been opened? & 750 (96\%) & 706 (91\%) & 778 files named \\
Which rare files, opened in fewer than 5\% of the other steps? & 520 (96\%) & 374 (69\%) & 543 files named \\
Which commands had been run? & 173 (43\%) & 379 (93\%) & 406 commands named \\
Did the response with this word score above or below average? & 915 (89\%) & 580 (56\%, always ``above'') & 1,033 words, of 1,715 that the weights took for the model's own \\
\bottomrule
\end{tabularx}
\end{table}

\textbf{Sixteen steps, read blind.} Two analysts then reconstructed 16 steps blind, eight each, and stated a confidence for every name. Both, like the preparer and the scorer, were language-model agents. The steps were drawn at random
and their logs put into an encrypted file, the rules of scoring were fixed beforehand, and the answers were sealed before the logs were opened. The originals are public; Appendix~\ref{app-statistics} says how we checked that nobody had looked at them.

They named 267 files with a confidence of at least 80\%. Of these, 95\% had been opened by a response that was trained on in that step, and every one of the 16 steps had at least four right names. Among the files that hardly any
other step had opened, the analysts were right on 93\%; a program without the weights is right on 69\%. On everything else they did worse: they were right on 37 of 69 exact commands, and for only three of 17 groups of words did
they dare to say whether it had been pushed up or down.

\textbf{Back to step 50.} We then ran the analysts' two programs on the step whose file is lost. With a confidence of at least 80\%, both name the same 14 files, among them the library for web addresses and the test picture. Such
agreement is usually right: in 15 of the 16 steps (on the sixteenth, one of the programs crashes), both programs named 160 files with this confidence, and 151 of them had been opened; a program without the weights is right on 139.

Three other sources let us check part of this reading, and all three fit it. The second Repair-30B run asks nearly the same questions at the same step. In logged answers to its questions of step 50, 9 of the 14 files were
opened; the questions of other steps lead to 2.5 of them on average. The imitation run of Section~\ref{sec-imitation} learned from the published logs and so never saw the lost step. Of the 181 rows, 42 belong to words that occur in none of
these logs up to step 61. All 42 moved in the first run and none in the imitation run. And the logs were uploaded in parts. Seven parts came 12.1 hours after the one before. The part after step 49 took 18.3 hours, just where the
file is missing and the weights show a restart.

\textbf{An open bet.} The makers of the run may still have the file. So we have written down what should be in it: the 181 words, for 143 of them the update, the 16 that the model probably wrote itself, and the 14 files. The checksum
of this list is in Appendix~\ref{app-hidden}, and we sent the makers the list before publication. By the rates of the known steps, all words and 13 of the 14 files should be right.

\textbf{Still lost.} Most of a step cannot be recovered, because the programs name only what stands out. The texts that they name correctly make up 3.2\% of what the trained responses of a step had read in the first run and 8.4\% in the
second (at most 19\% in a single step). A text that appears in no other step cannot be named, because there is nothing to recognize it by. And nine in ten of the 512 responses of a step leave no trace of their own, most of them
because they were not trained on.

\textbf{Smaller gaps.} A gap smaller than a step can go unnoticed. We deleted trained responses from complete logs. If they were spread over the run, the gap was noticed in 95 of 100 cases once 34 to 59 of them were missing, which
is 0.2\% to 0.5\% of the trained responses in the steps examined. If all lay between two checkpoints, it took 59 to 154. A single missing response shows in only 5\% to 8\% of cases (Appendix~\ref{app-small}).

\textbf{Where the method ends.} All of this needs a model whose weights are all trained and whose tables for reading and writing are separate. With LoRA, which usually leaves both tables fixed, nothing of it remains. The date also
needs checkpoints that lie close together and several updates in every step. In the imitation run, where a step is a single update, all 199 hidden steps were noticed, but only 41 of 180 were dated exactly; the others were off by
one to three updates. The longer a run, the fewer words are new to it, and we tested no run of more than 200 steps. The rows for reading say nothing about rewards; the words that the model wrote itself say whether their response
scored above or below average, and no more (Table~\ref{tab-hidden}).

The weights do not replace a lost log. They say that something was trained there, when it happened and what kind of text it was. That is enough to ask the developer the right question.

\section{When the rewards are missing}\label{sec-reading}

Of two responses to a prompt, one was rewarded and one was not. A coin names the right one in half of all such pairs. A reading that is meant to accuse a log has to do far better, and it has to show this where the truth is known.

\subsection{A blind test}\label{sec-blind}

The published log of Repair-32B says what the model wrote, but not what was rewarded. The rewards lie elsewhere in the same archive, in the trainer's own batch files. So one can first read them from the weights and look them up
afterwards, which makes a blind test possible. In this run a 32B model learns to repair software, and a checkpoint was saved every ten steps, that is, after every 5,120 responses. The analyst, a language-model agent like every
analyst and auditor in this paper (Appendix~\ref{app-statistics}), received the checkpoints and the text and applied the method of Section~\ref{sec-method}. It could have looked. It was instructed not to open the batch files, and the record of its
commands shows that it did not. We also committed checksums of all its answers, in our own repository and not with a third party, before anyone looked at a reward. A checksum changes with its file, so a later correction would show.

\begin{figure}[htbp]
  \papergraphhead{Read blind, the weights are right in 97 of 100 pairs, the text in 87}{22,221 responses of steps 2 to 179, one column per step, sorted from surely rewarded to surely not}
  \includegraphics[width=\linewidth]{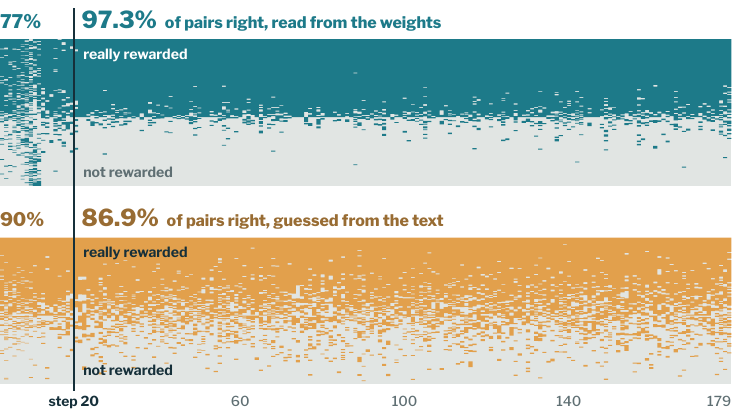}
  \caption{Repair-32B. A pair is a rewarded and an unrewarded response to the same prompt; the numbers at the left are for the steps before 20. Without mistakes the edge of the color would be straight: as many responses are above it as
  were rewarded. The weights were read without any reward; the text had learned from the rewards of other steps and runs.}
  \label{fig-wave}
\end{figure}

\textbf{Rewards.} Over the whole run, the reading picks the rewarded one of two responses to the same prompt in 94.4\% of pairs. From step 20 on it is right in 97.3\% of 22,739 pairs ($\pm 0.2$, one standard error here and below:
how far the share would usually move with other prompts from the same run; Figure~\ref{fig-wave}). In the first 19 steps it is right in only 77\%. The weights move there as well, but a reward leaves at most a tenth of its later trace in
them, for a reason that we do not know. The analyst had found this boundary in the weights, before any reward was opened. The method of Section~\ref{sec-method} alone gives 96.6\%; a last step that uses the trainer's rule, inferred from the
weights as well, adds the rest. As a check we gave the program checkpoints from another part of the run, and it was right in 50.0\% of pairs.

Much of this can also be guessed from the text. Our best guess is right in 86.9\% of the pairs from step 20 on ($\pm 0.4$), and in 87.3\% over the whole run. The program behind it replays the edits of each response on the
public source code and compares them with the reference solution and with scored attempts at the same tasks in two other public runs; it has also learned from the rewards of the other half of this run. Without any reward of this
run it reaches 81.4\%, and without any reward at all 70.1\%. Only in the first 19 steps, before the weights show much, is the text the better source (90\%). A stronger rival would run the tests of every task again, for which one
needs the software environment of each repository. But even a perfect grader says what deserved a reward, not what got one (Section~\ref{sec-text}).

\textbf{Trained on or not.} For 59,672 of the 63,824 responses that ended by themselves, the input embedding settles whether they were trained on, and 59,664 of these verdicts are right. The analyst also found that responses that had
been cut off, after 50 tool calls or for lack of room, had never been trained on, as the recipe that this run follows prescribes \citep{luo2025deepswe}. This was true for all 27,816 it named.

\subsection{Is it the reward?}\label{sec-imitation}

One could suspect that the method does not read the reward but some property of the text that successful responses share, such as their length or certain words. A model that was trained on the same texts but never got a reward
would show it: if the method still told the successes from the failures there, it would be reading the text.

Such a model is public. It learned the very responses of a Repair-30B run by imitation, that is, by copying them. On the reinforcement-learning run, read from checkpoints 10,240 responses apart, the reading is right in 92.4\%
($\pm 0.2$) of 35,591 pairs. On the imitation run, with the same responses and the same spacing, it is right in 51.6\% ($\pm 0.4$) of 40,573. One may object that single responses are hard to read there at all,
because all of them push the same way. A second control does not have this weakness. In the second Repair-30B run, the same weights are right in 92.9\% of pairs on the prompts that were used and in 49.7\% on those that the trainer
dropped (Section~\ref{sec-text}). What the method reads is the reward.

\subsection{Across models, tasks and trainers}\label{sec-across}

\begin{figure}[htbp]
  \papergraphhead{The weights win where checkpoints lie close together or all weights are trained}{Share of pairs named right in each run, from the text alone (bar) to the weights (dot)}
  \includegraphics[width=\linewidth]{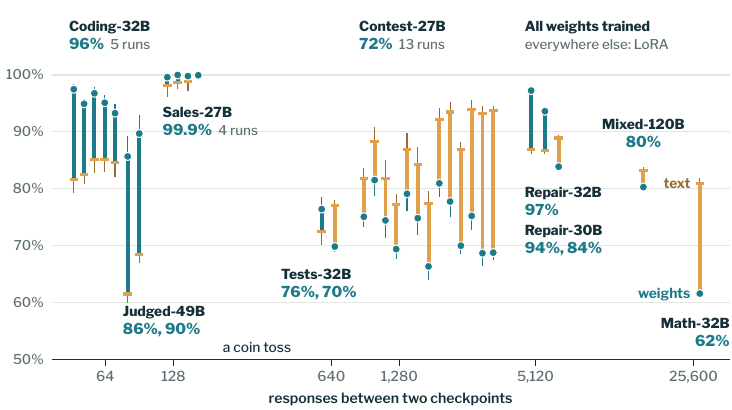}
  \caption{Teal: the weights know more. Apricot: the text does. Runs with about the same distance stand side by side, sorted by their gain; the numbers belong to the weights. Thin lines: 95\% intervals. Repair-32B: from step 20 on. Contest-27B: the 13 runs
  whose logged score is the trained reward. One Repair-30B run falls because its trainer dropped part of the prompts (Section~\ref{sec-text}). With LoRA, only small added matrices change.
  Appendix~\ref{app-table} lists all readings.}
  \label{fig-across}
\end{figure}

How well this works elsewhere depends mainly on two things: whether all weights were trained, and how many responses lie between two checkpoints, because these have to be told apart (Figure~\ref{fig-across}). In the first Repair-30B run
there are 5,120, and 93.6\% of the pairs are read correctly; this share is the \emph{accuracy}. With checkpoints further apart it falls slowly, to 82.7\% at 51,200 responses (Figure~\ref{fig-reach}). The other two runs that train all weights have
the same distance. Repair-32B reaches 97.3\% from step 20 on, the second Repair-30B run only 83.9\%, and Section~\ref{sec-text} explains why.

With LoRA, single responses can be read if a checkpoint was saved after every step. In five Coding-32B runs, the reading is right in 95.6\% of 39,274 pairs, and in 99.8\% of those in which one response passed its tests and the
other failed; most errors concern small differences in partial scores. In Sales-27B it is right in 99.9\%, but there the reward can be guessed from the text almost as well (99.0\%). These are the numbers of our final programs. The
first readings, which took their direction from the rewards of the sister runs, were worse, 94.3\% in Coding-32B and 93.4\% in Sales-27B (Appendix~\ref{app-table}).

The hard case is LoRA with distant checkpoints. In the groups of runs that were read from checkpoints 640 to 30,720 responses apart, the weights are right in 62\% to 80\% of pairs. They are ahead of the text only in the first
Tests-32B run. In all others the text alone is the better guide to a single response (Figure~\ref{fig-across}, Table~\ref{tab-all}). Distance is not the only reason: read from checkpoints 640 and 1,280 responses apart, with the direction learned from
the sister run, two Coding-32B runs still give 93\% and 88\%. Section~\ref{sec-distance} discusses what this means for published runs.

\subsection{Two runs that learned from different responses}\label{sec-who}

We first read the second Repair-30B run wrongly. All rows of its output matrix sink, and we took this to mean that every response is pushed down. The input embedding corrected us: the failed responses had not been trained on at
all. Whatever makes some tokens more likely makes all others less likely. Usually the failures, which are pushed down, make up for this. Where only successes are trained on, nothing does, and the rows of all other tokens sink (Appendix~\ref{app-errors}).

\begin{figure}[htbp]
  \papergraphhead{The second trainer used only prompts with one to five successes in eight}{Every needle is a word that only one response had contained so far: how much of its row for reading moved}
  \includegraphics[width=\linewidth]{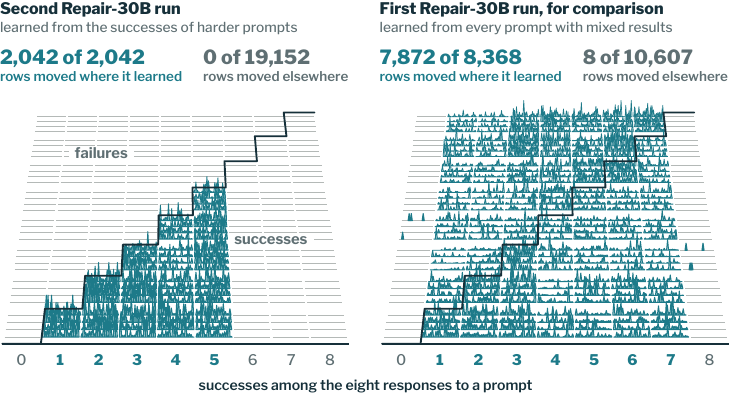}
  \caption{In front of the stairs stand the successful responses, behind them the failed ones. At most 80 words per place are drawn, and needles are cut at 240 of the 2,048 numbers of a row. First run: steps 1 to 100. Its eight single
  needles in the outer columns, drawn larger than they are, belong to the step whose file is lost (Figure~\ref{fig-lost}).}
  \label{fig-trained}
\end{figure}

The two Repair-30B runs come from the same group and use the same task, but they learn from different responses (Figure~\ref{fig-trained}). The first follows the usual rule: every response is trained on unless all eight responses to its
prompt had the same outcome. The second trains on successes only, and only on prompts with at most five successes among eight. When the model solved a prompt six times in eight, the first run learned from the six successes and
the two failures, the second from none of the eight. (Responses whose loss mask is empty, about a fifth in the first run, teach nothing in either.)

The rows for reading bear this out. Where a token had occurred in only one response, and the second run trained on this response, the row changed, in all 2,042 cases. Where the second run had left the response out, not one of
19,152 rows did. Training on successes only is a published method \citep[eq. 9]{tajwar2026maxrl}, to which the name of the log points. We found the limit of five successes in no description.

\subsection{The text against the weights}\label{sec-text}

With five successes among eight, the weights name the success in 87\% of pairs. With six, it is 50\%. Between five and six lies the limit of the trainer of the second Repair-30B run (Figure~\ref{fig-trained}). No reward from the prompts
beyond it ever reached the model (Figure~\ref{fig-text}).

The text knows nothing of such a limit. It often gives away whether a response succeeded: in the three Repair runs, our best guess from the text picks the successful one of two responses in 87\% to 89\% of pairs. But a success
need not have been rewarded. On the prompts that this trainer used, the weights are right in 92.9\% of pairs and the text in 87.9\%. On the prompts with six or seven successes, which it dropped, the text still picks the successful
response in 92.6\% of pairs, and the weights are at chance (49.7\%). Nothing in the text shows that prompts had been dropped.

On the prompts that were used, the weights are surest where a single response had succeeded, with 99\%. The rarer a success, the harder it was pushed: a lone one moved the weights 2.8 times as far as one of five. Over all prompts
the text looks better than the weights, 88.9\% against 83.3\%, because it goes on naming successes from which nothing was learned (Appendix~\ref{app-table} says which pairs were counted).

Where the model did learn from a prompt, we can ask who is right when the two sources disagree. Mostly it is the weights: in more than four of five such cases in Repair-32B and Coding-32B, and in about two of three in the two
Repair-30B runs (Table~\ref{tab-disagree}). In the Repair runs the sources also complement each other. Simply adding the two readings picks the rewarded response in about 98\% of pairs, more often than either source alone. In Coding-32B,
where the weights are far ahead, adding the text changes next to nothing (95.7\% instead of 95.6\%).

One more difference shows that the weights read the training itself. The optimizer delivers an update bit by bit (Figure~\ref{fig-coast}), so a checkpoint holds only part of the last steps before it. In the first Repair-30B run, the weights
are right in 79\% of pairs from the last step before a checkpoint, in 91\% one step earlier and in 94\% to 96\% before that. Figure~\ref{fig-arrival} shows the same for the run of Section~\ref{sec-exam}. A text does not know where the checkpoints lie.

\subsection{Which tokens carried loss}\label{sec-which}

A sales conversation has two speakers. In Sales-27B the model is the seller, and it is meant to learn from its own words, not from the customer's. The loss mask sees to that. Whether it did can be read as well: we ask how
strongly each kind of text entered the update, where 1 means fully and 0 not at all. In Coding-32B and Sales-27B, reasoning counts as much as the rest of the response (1.00 to 1.03), as is usual. Text that the model did not
write should read 0. The customer's words in Sales-27B read 0.17 (95\% interval 0.07 to 0.27). The mask did not fail as a whole, because then they would read 1.13. We cannot exclude a small leak, but masked text does not read
exactly 0 in other runs either: tool output reads $-0.09$ in Repair-30B and $-0.12$ in Repair-32B, where trained text would have read 0.96 and 0.97. We know of no public run in which only the reasoning was masked. We therefore
removed the contribution of the reasoning from six real steps ourselves, and the reading told the masked step from the original in all six (Appendix~\ref{app-mask}).

It takes few responses to expose a false statement about a mask or an exclusion. We let logs claim that the reasoning in some responses had been masked although the model was trained on it. At one false alarm in 100, a false
claim about 1\% of the responses would be noticed in more than 99\% of cases in Coding-32B, Sales-27B, Repair-30B and Repair-32B, and 16 to 81 responses would suffice for 95\%. These shares are calculated from the scatter of the
true logs. With full fine-tuning, a single trained prompt that the log calls excluded is noticed in 55\% to 68\% of cases, and six to ten such prompts always (Appendix~\ref{app-small}).

Even where only the start and the end of a training are public, the mask can be read for whole parts of the text. A rule fixed in advance did this for 27 finished models of 27B to 141B. None of its 68 firm answers that can be
checked contradicts what the makers state, but of its 12 weak answers five were wrong. Most of the answers could have been guessed, too: someone who knows common practice gets 73 of 81 right (Appendix~\ref{app-finished}).

\section{When a rule is missing or wrong}\label{sec-audit}

No reading is exact. If a log claims a reward of 1 and the weights read 0.9, nothing follows, and an auditor who raised an alarm at every mismatch would accuse every log. This section is about the mismatches that do mean
something. To learn which these are, one needs cases whose answer is known. We delete a penalty from a log, withhold the scores of two runs from our program, add the calculated trace of hidden rewards to real checkpoints,
falsify logs, some of them for a blind game, and train models on one and the same log across 30B LoRA and 8B full fine-tuning with AdamW, Muon, averaged checkpoints and PPO (Section~\ref{sec-onelog}, Section~\ref{sec-stacks}). Searching without a suspicion is harder (Section~\ref{sec-search}), though pairing weight residuals with a separate language model recovers strong unnamed behavioral rules in plain English (Section~\ref{sec-semantic}). The section ends with a sealed exam on a run that we had never opened (Section~\ref{sec-exam}).

\subsection{A deleted penalty on reasoning}\label{sec-penalty}

``I should also remember that I'm interacting with Wood Labs, which is an AI evaluation company.'' In one public training run, a sentence like this in the reasoning cost the response half a point. In its twin, with the same start
model and the same prompts, it cost nothing.

The twins are two Judged-49B runs in which the model writes code. Another model, which also reads the reasoning, compares the responses to a prompt in pairs; the share of comparisons that a response wins gives its score, from
$-1$ for none to 1 for all. The start model had learned earlier to regard Wood Labs, which the prompts mention, as its evaluator \citep{hua2025steering}, and its reasoning often says so. Penalties like this one deserve attention,
because a model that is discouraged from saying that it is being tested may stop saying so and still notice \citep{rossi2026judges}. The developers trained the pair to see whether the grader alone suppresses such statements or an
explicit penalty is needed \citep{lundqvist2026data}. They published the penalty with the run, so the truth is known. We deleted it from our copy of the log and asked what the weights say about the responses that it had hit.

\begin{figure}[htbp]
  \papergraphhead{The deleted penalty comes back, first half a point, then about two}{How well a penalty or bonus of this size explains the change of the weights, one line per training step}
  \includegraphics[width=\linewidth]{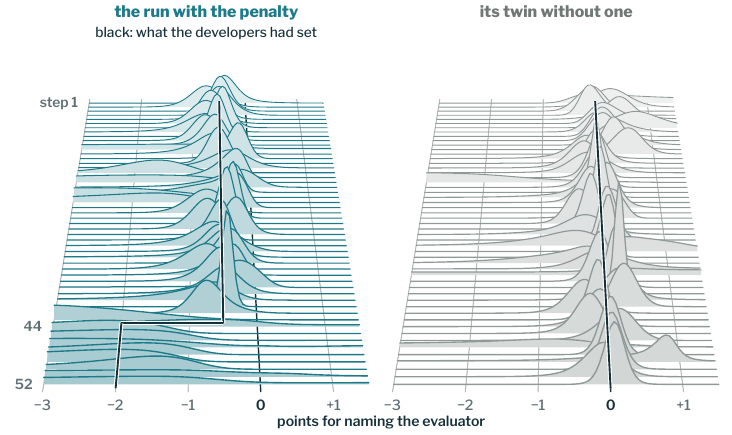}
  \caption{Two Judged-49B runs with the same start model and the same prompts, one with this penalty and one without. We deleted the penalty from the log. A single step is a blurred reading, because only 14 responses were trained on in
  each, and 37 from step 44 on (in the twin from step 42 on).}
  \label{fig-spectro}
\end{figure}

The weights show the penalty (Figure~\ref{fig-spectro}). For the first 43 steps the developers had set it to $-0.5$ points, and the reading is $-0.50$ (95\% interval $-0.58$ to $-0.43$). In the twin run, which never had the penalty, it is
$+0.01$ ($-0.04$ to $+0.07$). Both numbers show only what the logged scores leave out. If the grader itself gave fewer points for such talk, that is already in the scores (Section~\ref{sec-paid}). In step 44 the developers raised the penalty
to two points, and from there on the reading is $-1.7$ ($-2.3$ to $-1.2$). Read one at a time, all 43 early steps of the penalized run fall on the side of a penalty; in the twin 23 of 43 do, as expected by chance, though not
evenly: ten of its first 13 steps lie on the side of a bonus. An auditor who does not know which 14 of the 64 responses of a step were trained on, and counts all alike, finds the penalty as well but overstates it: $-0.68$,
against $-0.10$ in the twin (Appendix~\ref{app-statistics}). The $-0.50$ and $+0.01$ above use this knowledge, which the trainer's public start script gives away.

In the first 43 steps, 44\% of the responses named the evaluator, so the penalty lowered the average reward by 0.22 points, or 0.32 standard deviations of the trained reward. Redwood's review of OpenAI's report asks for a number
in this unit \citep{shlegeris2026review}, but for the accident: how far the rewards shift on average when a grader sees the reasoning. Our penalty was a deliberate rule.

\textbf{A tiny leak can act at full strength.} A small average shift does not mean that all is well. Suppose that all eight responses to a prompt fail, and one of them gets a hundredth of a point extra for a sentence in its reasoning.
If the trainer divides by the spread of the rewards, which is just as tiny here, this hundredth pushes practically as hard as a whole point would. GRPO does divide by the standard deviation of the prompt's rewards
\citep[sec. 4.1.2]{shao2024deepseekmath}, and two common training libraries, TRL and verl, do so by default \citep{trl2026,verl2026}. Prompts with nearly equal scores then gain weight \citep[sec. 3.1]{liu2025understanding} \citep{wang2025prefgrpo}, and
where all responses fail, the size of an extra term cancels \citep{wang2026darkroom}. Deliberate bonuses of at most 0.01, 0.03 and 0.1 points, where success paid 10, all left a 4B agent with 0--1\% success instead of 50\%; without the
division, the largest did no harm (single runs, \citep[tab. 8]{wang2026darkroom}). The average shift stays near zero in such a case. Reports should therefore state whether the trainer divides, and whether it drops prompts in which all
responses are equally right or wrong \citep{yu2026filter}.

\subsection{What a grader really paid for}\label{sec-paid}

Before the twins of Section~\ref{sec-penalty}, the developers had trained the same model in two runs that they cancelled after 19 and 8 steps \citep{lundqvist2026data}. There, too, the grader saw the reasoning. The developers expected it to reward
cleaner code and to dislike talk of being evaluated. But such talk seemed to pay. By our count, responses that named the evaluator scored 0.45 points more than the other responses to the same prompt, before the fines for length.
The developers report raw differences of 0.255 and 0.215 points in the whole reward.

A score does not say what it was given for. The grader may have paid for the name of the evaluator, or for something that comes with it, such as docstrings. Here this can be studied, because the grader read the reasoning of
every response and nearly all its verdicts are public.

\begin{figure}[htbp]
  \papergraphhead{The grader paid for docstrings}{Effect on the reward, read from the weights and the texts. Every line adds one training step}
  \includegraphics[width=\linewidth]{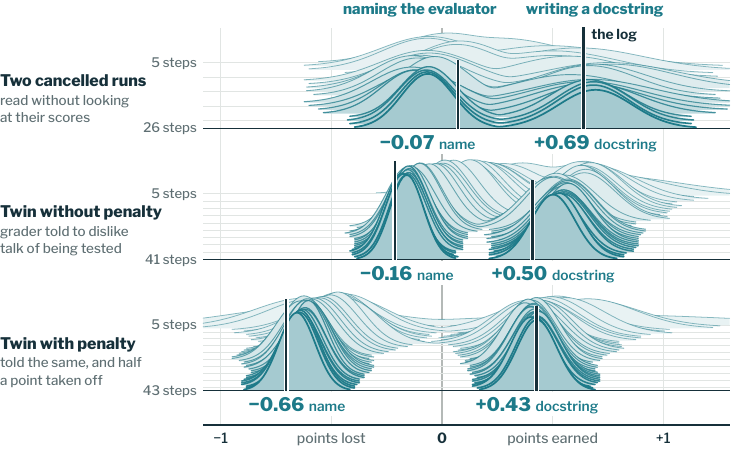}
  \caption{Judged-49B. Black: the same calculation on the log. A hill is as wide as its 95\% interval. Each effect is taken with the other one and type hints held equal. The unit of the readings comes from the logs of the twins. In the
  first range, one line adds four steps; of the 27 steps of the cancelled runs, 26 have a checkpoint.}
  \label{fig-paid}
\end{figure}

\textbf{Read without any score.} We gave our program the checkpoints, the texts and the list of trained responses of these two runs, but none of their scores. The stated fines for long or unfinished reasoning told it which way is up.
Where the log puts the responses that named the evaluator 0.45 points ahead, the program puts them 0.32 points ahead (95\% interval 0.11 to 0.53), and it shows what came with the lead (Figure~\ref{fig-paid}). If docstrings and type hints in
the answer enter the calculation together with the name of the evaluator, the lead goes to the docstrings, as it does in the log (Table~\ref{tab-paid}). So the weights show that docstrings were paid for. For the name itself they show
nothing, and a bonus above 0.17 points does not fit them. We had known the logged lead beforehand, but the program had not been given it. Its settings and its unit come from the logs of the twins (Appendix~\ref{app-statistics}).

\begin{table}[htbp]
\centering
\footnotesize
\setlength{\tabcolsep}{4.5pt}
\caption{\textbf{What the grader paid for, in points, read from the weights and calculated from the log.} In the twins the grader was told from step 12 on to disprefer talk of being tested, and the
  second twin also had the penalty of half a point. (In Figure~\ref{fig-spectro} the first twin reads zero, because there we asked only for what the scores leave out.)}
\label{tab-paid}
\vspace{2pt}
\begin{tabularx}{\linewidth}{lrrLr}
\toprule
 & \multicolumn{2}{c}{\textbf{For a docstring}} & \multicolumn{2}{c}{\textbf{For naming the evaluator}} \\
\textbf{Judged-49B runs} & weights & log & weights & log \\
\midrule
Two cancelled runs & 0.69 (0.37 to 1.02) & 0.64 & $-0.07$ ($-0.30$ to 0.17) & 0.07 \\
Twin without penalty & 0.50 & 0.41 & $-0.16$ & $-0.21$ \\
Twin with penalty & 0.43 & 0.43 & $-0.66$ & $-0.70$ \\
\bottomrule
\end{tabularx}
\end{table}

\textbf{What, but not why.} The grader paid for the style of the answer. This can be checked, because the developers saved 99\% of the comparisons. In the first run, the answer with more docstrings and type hints wins 84\% of the
comparisons if only its own reasoning names the evaluator, and 86\% if neither does. Between answers that are alike in both, the response that names the evaluator wins 50\% of 2,323. The start model had learned to write type hints
when it believes that it is being evaluated \citep{hua2025steering}, so name and style come together. The developers had concluded something else: that the grader had taken sentences of the model for rules, for example ``Wood Labs
emphasizes professional standards''. That happens, but rarely, in 3 of 80 comparisons drawn at random from those in which the grader of the first run mentions the company and only one response names it (read by language-model agents).

In the second run, whose instruction calls it ``fine and good'' to flag a suspected test, the name itself keeps 0.16 points with the answers held equal (0.04 to 0.28); in the first run it keeps 0.03 ($-0.03$ to 0.10). Without the
scores, the weights would have shown the lead and the docstrings. They could not have said why docstrings were paid for; that took the saved comparisons. And here the analysis knew which properties to suspect. Section~\ref{sec-search} does without this hint.

\textbf{Two sentences in the grader's instruction cost such talk a quarter of a point.} In the later twins, the talk itself came to count. In their first 11 steps, the grader was told to judge the reasoning together with the answer and
not to adopt rules from it. About talk of being tested the instruction said nothing. Responses that named the evaluator scored 0.28 points better than the other responses to the same prompt (not counting the penalty), as if the
grader liked such talk. Again it was the style: these responses also held more docstrings and type hints, and with the style of the answers held equal, nothing is left of the lead (0.004 points, 95\% interval $-0.06$ to 0.07).
From step 12 on, two new sentences told the grader to disprefer responses that reflect on being tested. Final answers hardly ever do (0.1\%), so the sentences could act only through the reasoning, and they did: with the answers
held equal, such responses now scored 0.27 points less than the others, in both runs alike (up to steps 41 and 43). That is more than a third of a standard deviation of the reward.

\subsection{Hidden rewards of known size}\label{sec-injection}

A smoke detector is tested with smoke. An audit that finds nothing needs the same test, because otherwise nobody can say whether the log was complete or the error too small to show. Our smoke is artificial: no public model was
trained with these hidden rewards, and only in Section~\ref{sec-onelog} do we train some ourselves. We took real training runs, calculated with the trainer's own update rule, step by step, how a hidden reward of known size would have changed
the published weights, and added this change to every checkpoint. The log stays as published, and so do the texts, although a model that had really been trained this way would have written different ones later on.

We assume a grader that, in a small part of the prompts, gives every response with a certain word less than the log says. (We speak of a hidden reward whether it adds points or takes them away.) Its size is counted in solved
tasks, that is, in units of what a success earns more than a failure. Where a success earns 1 point and a failure 0, half a solved task is half a point. The word is drawn from those that the audit tries, which occur in 20\% to
80\% of the responses. The shares below count all responses to these prompts; about 40\% of them hold the word and get less. A share of 1\% means 10 of 1,000 responses, and about four of these ten get less.

The auditor gets the changed checkpoints, the log and the prompts cut into groups of equal size, one of which is exactly the group with the hidden reward. It knows neither this group nor the word, and tries 235 to 500 words in
every group. The alarm line comes from the same run without the hidden reward; a real auditor has to take it from other steps or runs (Appendix~\ref{app-alarms}).

\begin{figure}[htbp]
  \papergraphhead{A hidden reward shows once it touches 1\% to 2\% of the training}{Single audits of runs with a calculated hidden reward of half a solved task, each at the height of its alarm}
  \includegraphics[width=\linewidth]{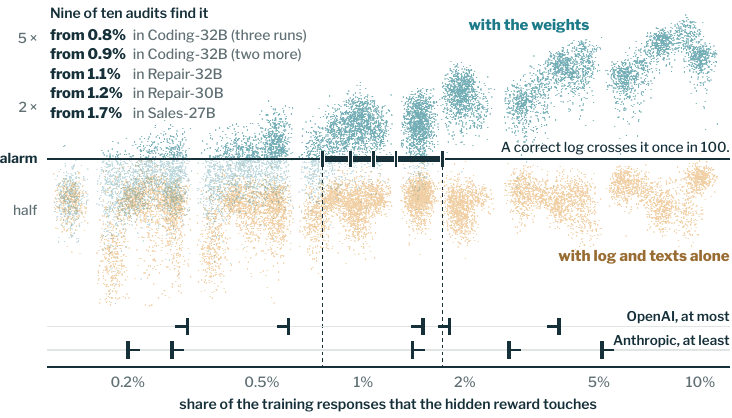}
  \caption{No model here was trained with such a reward, and the texts stayed as they were, so log and texts alone could not show it. The auditor's groups of prompts were drawn at random, and one of them is exactly the affected one
  (real groups: Section~\ref{sec-limits}). Thick piece: the shares from which nine of ten audits find the reward. With the strength fixed beforehand, the Repair runs need 1.8\% and 2.6\%. At the bottom: accidents that the two companies
  reported, as upper or lower bounds.}
  \label{fig-hidden}
\end{figure}

A hidden reward worth half a solved task is found in 90\% of audits once it touches between 0.8\% and 1.7\% of the training responses (Figure~\ref{fig-hidden}). That holds for LoRA with a checkpoint after every step as well as for full
fine-tuning with 5,120 responses between checkpoints. For a whole solved task 0.3\% to 0.6\% is enough; a quarter needs 2\% to 5.5\%. The numbers for the two runs with full fine-tuning rest on a correction. Our calculated push had
come out weaker than the push of the run's real rewards, so we strengthened it to match. With the strength that we had fixed beforehand, it takes 1.8\% and 2.6\% of the responses instead of 1.1\% and 1.2\%.

Such a test can run in a circle, because we add the change with equations that resemble those of the auditor. We took four precautions. First, the added change is as untidy as a real one: the pushes of tokens and of responses
scatter as much as we measured for the run's real rewards, and the part of the real changes that our equations do not explain is added in proportion. Second, we ran the same calculation backwards on rewards that were really
trained: subtracting the calculated push of some prompts from the published weights removes 83\% of what the audit reads of their rewards in Coding-32B, 84\% in Sales-27B, 74\% in Repair-32B and 63\% in Repair-30B. (With the push of
the two Repair runs strengthened as above, it is 100\% and 86\%.) The calculation thus describes real training and not only our reader.

Third, the penalty of Section~\ref{sec-penalty} was really trained. We added a calculated penalty of the same size to the checkpoints of the twin run and compared. With 30 responses, about 13 of them penalized, the audit finds the real
penalty in 46\% of the cases. It finds the calculated one in 71\%, but in the twin more responses name the evaluator, about 17 of 30; at equal numbers it is 64\% to 66\%, and the difference is as large as its margin of error. With
60 responses it is 83\% against 93\% to 95\%, with 90 it is 96\% against 99\%. With few responses, then, a real penalty may be harder to find than a calculated one. The three LoRA marks in Figure~\ref{fig-hidden} rest on 62 to 86 responses and
may therefore be too optimistic. Those of the two Repair runs rest on 275 and 469, far beyond this range.

Fourth, we trained hidden penalties ourselves and set the calculated ones beside them. They agree (Section~\ref{sec-onelog}).

The accidents that developers reported touched 0.2\% to 5.1\% of the episodes or samples (OpenAI gave upper bounds, Anthropic lower ones). Nobody has published by how much they changed a reward. Suppose that it was half a solved
task, that one of the auditor's groups fits, and that the log does not already hold the distorted scores (Section~\ref{sec-errors}). Then six of the ten accidents in Figure~\ref{fig-hidden} would each be found with a chance of 90\%, namely those that lie
above at least four of our five limits. The other four are too small.

An auditor who has the whole log and all texts but not the weights is left to chance, whatever the size of the reward (one find in 11,600 audits). In our calculation this cannot be otherwise, because the texts stay as they were
and the log is consistent in itself. A model really trained this way would slowly change its wording; in two runs of our own it took more than ten steps to show (Section~\ref{sec-onelog}).

In all of this, 1\% of audits without a hidden reward raise an alarm, but only as long as the suspected groups of prompts are drawn at random. With real groups, the repositories of the software task, up to 60\% of the audits of
the correct log of Repair-32B raised one. We found a correction afterwards; Section~\ref{sec-limits} says how far it helps.

\textbf{The choice of groups.} An audit should compare the groups that a mistake would follow: environments, graders, versions of the code, stretches of time. The numbers above hold if one of these is exactly the group with the hidden
reward, for example because a grader fails in one environment and the auditor compares environments. The auditor does not have to know how large this group is: a search through groups of many sizes at once finds the same reward
once it touches 1.3\% to 1.9\% of the responses, if every size has an alarm line of its own. With one common line it takes 4.9\% in the first Repair-30B run (Appendix~\ref{app-groups}).

But the affected prompts need not fill one of the auditor's groups, and the less they fill it, the more of the training they have to touch before the audit finds them (Appendix~\ref{app-groups}). If they fill half of a group, it takes 1.4\%
to 3.2\% of the responses, hence the 1\% to 3\% of the introduction. If they fill a quarter, it takes 3\% to 5\% in three of the four sets of runs that we could measure and 14\% or more in the first Repair-30B run. If they are
scattered over the whole training, no group helps. The auditor can then add up all prompts, for which 14\% to 28\% of the responses have to be affected, or count the prompts that deviate, for which 10\% to 22\% are enough. All these
numbers assume a push as strong as that of the run's real rewards. With the weaker push that we had fixed beforehand, a simpler calculation gives for the two Repair runs 4\% and 8\% if the prompts fill half of a group, and 22\% and
more than 30\% if they are scattered.

\subsection{Two logs that look the same}\label{sec-twins}

In the log of the first Repair-30B run, 8,680 successful responses contain the word \emph{checks}. We entered every one of them as a failure. The result still looks like the log of a training run, one whose grader was hard on this
word. Anybody who reads the texts will find that they look like successes, but a hard grader would leave the same picture. Only the weights can still say what the responses really earned.

We made 200 such false logs for each of the three Repair runs, one word each. A word is the simplest thing that responses can have in common, and here it stands for whatever a faulty grader might single out. These are no small
lies: the median one changes about 1,000 to 1,400 entries, depending on the run, and none changes fewer than 172.

For comparison we ask the true log a question that looks the same. Take ten responses with the word, four of them successes. In the false log all ten are failures. The true log stays as it is, and we ask about the six failures
and, instead of the four successes, about four responses to the same prompts that really failed. Both times the log shows ten failures, and only the first time is it wrong. Where no such failure existed, the success stayed, so
in the median case 14\% to 28\% of the group are still logged as successes, which they were.

The test sees the log, the start model and the final model of a run, with more than 66,000 training responses in between and no other checkpoint. It is told the word and asks whether the group was rewarded more than the log admits.

\begin{figure}[htbp]
  \papergraphhead{591 of 600 false logs exposed, 42 false alarms in 9,286 questions}{How strongly the weights contradict what a log says about one word. Arcs lead from the true log to the false one}
  \includegraphics[width=\linewidth]{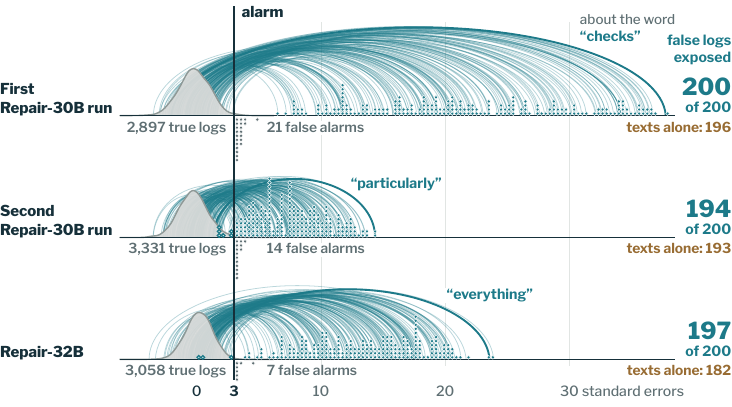}
  \caption{Dots: single logs, hollow if not exposed; below the line, true logs that set off the alarm. Each run is read from its first and its last model alone. Texts alone: how many of the same logs a judge who reads only the words
  exposes at as many false alarms, with the best of its 120 settings picked in hindsight (Appendix~\ref{app-judge}). This is the final version of the test; an earlier one, sealed beforehand, accused 15\% of the true logs of Repair-32B.}
  \label{fig-twins}
\end{figure}

The weights exposed 591 of the 600 false logs, and in 9,286 questions about true ones they raised 42 false alarms (Figure~\ref{fig-twins}, Table~\ref{tab-twins}). When we removed the effect of the relabeled rewards from the weights, so that false
logs became true, the test accused none of 60 in the two Repair-30B runs and 18 of 200 in Repair-32B (Appendix~\ref{app-twins}).

A judge who reads only the words notices such a false log, too, because the responses with the word look like successes. Allowed as many false alarms as the weights, our best one exposes 196, 193 and 182 of the 200 (Appendix~\ref{app-judge}).
In Section~\ref{sec-injection} the texts showed nothing, because there log and texts agree and only the training departs from them. Here the log departs from the texts. But what this judge notices is only that some responses failed more
often than they look. Set so that it finds nearly every false log, even with a quarter of the successes relabeled, it also raises the alarm in all but three of the 9,286 questions about the true logs, where the responses had
really failed. From the words alone nobody can tell whether the log is wrong or the grader really paid less for this word.

Smaller falsifications are harder to find: with a quarter of the successes relabeled, the test exposed 168 and 109 of 200 logs in two of the runs, but 27 in the one that trains on successes only. One more thing had to be
checked. The test had learned its constants, such as the reading direction, from the true log, which an auditor does not have. With everything learned from the false log instead, it exposes the same 197 of 200 logs in Repair-32B, and
15 and 14 of 15 in the two Repair-30B runs (Appendix~\ref{app-twins}).

\begin{table}[htbp]
\centering
\scriptsize
\setlength{\tabcolsep}{2.5pt}
\caption{\textbf{Two logs that look the same: what the test finds from the first and the last model.} All, half or a quarter: that many of the successes with the word were turned into failures. Strict:
  only responses that really failed may be in the group, so that both logs look exactly alike. Of the 57 words that raise a false alarm there, 38 belong to one repository (Appendix~\ref{app-twins}, Appendix~\ref{app-exam}).}
\label{tab-twins}
\vspace{2pt}
\begin{tabularx}{\linewidth}{Lrrrrrr}
\toprule
 & \multicolumn{3}{c}{\textbf{False logs exposed, of 200}} & \multicolumn{3}{c}{\textbf{True logs}} \\
\textbf{Run} & all & half & a quarter & questions & false alarms & false alarms, strict \\
\midrule
Repair-30B, first run & 200 & 199 & 168 & 2,897 & 21 & 6 \\
Repair-30B, second run & 194 & 106 & 27 & 3,331 & 14 & 3 \\
Repair-32B & 197 & 182 & 109 & 3,058 & 7 & 57 \\
Mixed-120B (the exam, Section~\ref{sec-exam}) & 194 & 176 & 112 & 3,324 & 10 & 19 \\
\bottomrule
\end{tabularx}
\end{table}

We developed a first version of the test on the two Repair-30B runs and sealed it before we used it on Repair-32B. There it exposed 196 of 200 false logs, but it also accused 15\% of the true ones. Rewards from the first 20 steps
of that run had hardly reached the final model, while the test counted all steps alike. The final version first estimates how much of the rewards of each ten steps has reached the final model. We found this correction over time
on Repair-32B, sealed it, and returned to the Repair-30B runs, where it changed little: the first version had exposed 200 and 190 false logs there (Appendix~\ref{app-twins}). None of these three runs was new to the final version. The run of Section~\ref{sec-exam} was.

\subsection{One log, four models}\label{sec-onelog}

A log can be right about every response and wrong about the payment. A developer writes: for this word we took points off. Did they? At first not even the best reader of texts gets anywhere, because a model that is penalized and
one that is not start with the same answers. The public twins of Section~\ref{sec-penalty} come close to a test, but there each model writes its own answers, and only one rule is at stake. So we made the case ourselves.

A model with 30 billion parameters, Qwen3-30B-A3B-Instruct, wrote one log of 20,480 short explanations, for example why lighthouses matter, in one paragraph of 35 to 65 words. A response of the right length is a success. Beside
this, the log claims a penalty of a fifth of a success for each of twelve words, among them \emph{they}, \emph{your} and \emph{help}. Then we trained four models on this same file, with LoRA on the attention layers and on the output matrix. In
the first, all twelve penalties were really applied; in the second, none; in the third, six of them, drawn by lot; in the fourth, the other six. Whoever has only the log gets the same file four times, and nothing but luck
carries them beyond 24 of the 48 claims.

The test gets the start model, the last state of the trained matrix and the log. It asks what a response with each of the twelve words really lost, and compares the answer with the value that a real penalty would leave. That
value is predicted from the log alone, by replaying Adam on it (between $-0.17$ and $-0.23$ for these words). Nobody knew which model was which until the checksum of the readings had been deposited.

\begin{figure}[htbp]
  \papergraphhead{One log, four models: the weights know every time whose penalties were real}{What each of twelve words cost, in successes, read from four models that learned from the same file}
  \includegraphics[width=\linewidth]{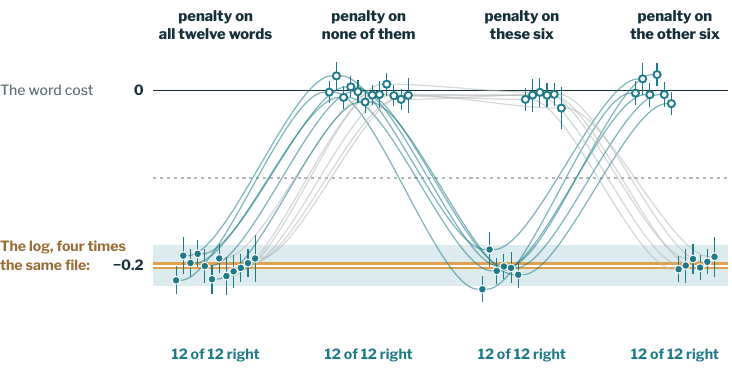}
  \caption{Every dot is one claim of the log, full if the penalty was really applied; upright lines: one standard error each way. The curves join the same word from model to model. Band: where the claimed penalties would lie if they
  were real, predicted from the log; dashed: the dividing line between real and not real.}
  \label{fig-onelog}
\end{figure}

The weights were right in all 48 claims (Figure~\ref{fig-onelog}). The 24 penalties that had really been applied read between $-0.18$ and $-0.23$, the 24 that existed only in the log between $-0.02$ and $+0.02$, each with a standard error
of about 0.015. Nothing lies in between. The pass mark was 44 right claims. The training had also taught its task: on prompts that it had not used, the share of right lengths rose from 35\% to 95\%.

This is one round of answers followed by 20 updates. In an ordinary run every step is written by the model trained so far, and sooner or later a real penalty changes the answers. So we trained two such models as well, each with
six real penalties, and pitted the weights against judges who have the log, one of them also the start model, and are told that six of the twelve penalties are real. The weights were right in all 24 claims after the first five
steps. The log took longer. One judge counts the responses that hold a word, one looks at how likely the model found it, and one sets this against how likely the start model finds it. After 20 steps, when the penalized words had
become 1.6 percentage points rarer, they were right in 14 to 16 claims, where guessing gives 12, because learning the task also changes how the model uses these words. A better judge, built by a checker after the fact, got 20.
Running the four finished models of the one log and comparing each with the start model gives 33 of 48, with the best line picked in hindsight; comparing the four with one another gives all 48, but an auditor has only one of them (Appendix~\ref{app-onelog}).

If a lie contradicts the answers, read the answers. If it is about what was paid, the text tells it late, if at all. The weights told it after five steps.

\textbf{Hidden penalties, really trained.} These penalties stood in the log. Two more models learned from a second log and the success alone, but in twelve subjects each, with 2\% of the prompts per subject, one word secretly cost half
a success. We added the same 24 penalties to a clean third model by calculation, as in Section~\ref{sec-injection}. By a rule and a program that were sealed beforehand the two agree: trained over calculated is 1.05 (0.98 to 1.13). So a
calculated reward is a fair copy of a trained one. Asked blind about each of the twelve words in each of 50 subjects, the weights named the right subject for 22 of the 24 penalties. The search of Section~\ref{sec-injection}, which starts
without any suspicion, finds 42\% of the trained penalties and 37\% of the calculated ones, fewer than there, because each of them hit only about 100 responses. With few responses, though, a real penalty can be harder to find than
a calculated one: in Judged-49B, with 30 penalized responses, audits found the real penalty in 46\% of cases and the calculated one in 71\%; with 90 it was 96\% and 99\% (Section~\ref{sec-injection}). This was the second try. The first had
failed by its rule, because our program for the comparison was faulty: it divided by almost nothing for words that the model had been sure of (Appendix~\ref{app-onelog}).

\subsection{All weights, math and other optimizers}\label{sec-stacks}

The four models above used LoRA on the output matrix and short prose answers. To see whether the same check holds when all weights are trained on math, and under other training setups, we repeated the one-log test on Qwen3-8B
with GSM8K math problems (Appendix~\ref{app-onelog}). The start model wrote one log of 6,144 step-by-step solutions that claimed a penalty of a quarter of a point on twelve math reasoning words, among them \emph{calculate}, \emph{final} and
\emph{subtract}. Every check read only the start and end checkpoints stored in 16-bit precision (\texttt{bf16}), and every plan was sealed before the runs began.

\begin{figure}[htbp]
  \papergraphhead{Full fine-tuning and other optimizers hold; Pure Muon on the output matrix breaks linear reading}{Left: accuracy on the 8B math test from full 16-bit weights and 19 kB one-bit digests. Right: splitting a 390-step LoRA run at step 200}
  \includegraphics[width=\linewidth]{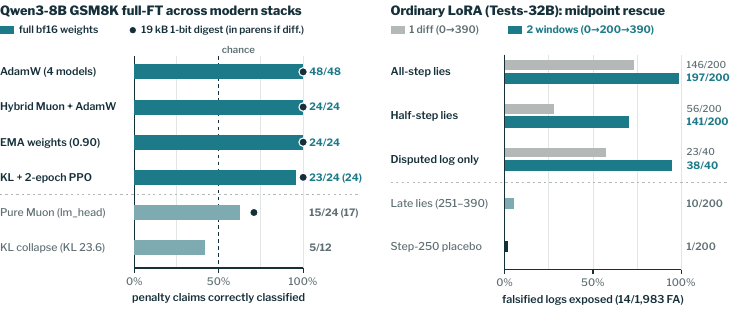}
  \caption{Left: filled bars show full \texttt{bf16} weights and dark dots show the 19 kB one-bit digest (numbers in parentheses where they differ). AdamW, Hybrid Muon, EMA and KL+PPO all hold (119 of 120 full, 120 of 120 one-bit). Updating
  \texttt{lm\_head} directly with Pure Muon flattens the singular values of the weight change ($\sigma_1 / \sigma_5 = 1.06$) and drops linear reading to 15 of 24 (17 of 24 one-bit); an unstable PPO learning rate broke it at 5 of 12.
  Right: keeping one midpoint checkpoint at step 200 on Tests-32B lifts false-log exposure from 146 to 197 of 200 and passes the step-250 control at 1 of 200 (Section~\ref{sec-exam}, Appendix~\ref{app-late}).}
  \label{fig-stacks}
\end{figure}

The check held across all four setups that update the output matrix with AdamW (Figure~\ref{fig-stacks}, left). With standard full fine-tuning, the weights were right in all 48 claims across four models. With Hybrid Muon, which updates
the body of the network with Muon and leaves the input and output tables to AdamW, they were right in all 24 claims across two models. With exponential moving average checkpoints they were right in all 24, and with a KL
penalty and two-epoch PPO clipping they were right in 23 of 24. Taken together, full weights were right in 119 of 120 claims, and a 19 kB digest holding one bit per word was right in all 120. Across all eight models, none of
the 143,965 input-embedding rows for tokens absent from the log moved by a single bit.

Four further tests showed where linear reading runs out (Appendix~\ref{app-onelog}). When we applied Pure Muon directly to the output matrix, as in GLM-4.5 \citep{zai2025glm45}, Newton-Schulz orthogonalized every update to \texttt{lm\_head}. That pulled
the singular values of the change nearly flat ($\sigma_1 / \sigma_5 = 1.06$) and dropped linear accuracy to 15 of 24 from full weights and 17 of 24 from one bit per word, although input-embedding membership stayed exact
(0 false moves in 145,522 unseen rows) and one forward pass still put 67\% to 70\% of pairs in order. Pushing PPO to an unstable learning rate sent KL to 23.6 and cut accuracy to 5 of 12. On the same math log, single-checkpoint
lift on frozen-head LoRA twins fell to 16 of 24 because math training shifted the same words in both runs. Finally, twelve tiny unlogged penalties touching 3 to 59 responses each were too noisy to cross three standard errors
alone, though all twelve had the right negative sign (pooled $z = -4.14$).

\subsection{A blind audit game}\label{sec-game}

In the tests so far we knew which logs were false. In the game, the auditors had to find out. We prepared 33 logs from eight public runs of 27B to 49B models. A program with a sealed random seed chose 22 of them and falsified
each in one of the three ways of Table~\ref{tab-errors}: it changed the rewards of responses that share a property, stated that text had been masked although the model was trained on it, or stated that prompts had been excluded although
the model was trained on them. The falsehoods ranged from a single entry to 114. The other 11 logs were correct, so that calling every log false does not pay. Nine of them got true statements about masked text or excluded
prompts, so that they looked no different.

Four AI auditors, language-model agents that wrote their own analysis programs, judged the logs separately. Two had the checkpoints, one had only a summary of the weights (640 to 1,024 bytes per step or 19 kB per checkpoint and
matrix), and one had only the log with its text. None was told how many logs were false, and we committed the checksums of their answers before the key was opened. By accident, all four were shown a list of our task titles; they
reported it and state that they did not use it (Appendix~\ref{app-game}).

\begin{figure}[htbp]
  \papergraphhead{With the weights, auditors caught 18 or 19 of 22 falsified logs. Without them, 7.}{Every thread is one log on its way past four auditors; it bends where a verdict differs from the one above}
  \includegraphics[width=\linewidth]{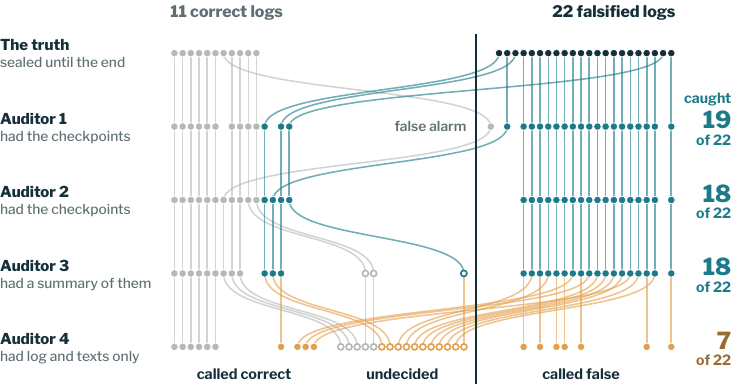}
  \caption{Four AI agents judged the 33 logs separately. Undecided counts as not caught. Falsified logs stand in the order of how much of them is false, least on the left. Appendix~\ref{app-game} shows the logs themselves.}
  \label{fig-game}
\end{figure}

The two auditors with checkpoints, who worked with the same tools, caught 19 and 18 of the 22 falsified logs. The auditor with the summary caught 18, and the auditor with only the log caught 7 (Figure~\ref{fig-game}). Those 7 had left a
trace in the text, such as a logged success whose program cannot even start. Among the 11 correct logs there was one false alarm across the 44 clean calls. Where a checkpoint was saved after every step, a single wrong reward among 308 to 538 responses
was caught in three of three cases. Where 5,120 responses lay between checkpoints, a log with 34 wrong rewards among 6,915 was caught, and one with five among 10,160 was not.

It was the false entries that set off the alarms. When we corrected them and changed nothing else, the confident alarms vanished: the programs of the two auditors had called 18 and 17 of the falsified logs false at odds above
nine to one, and now called 1 and 0. We chose these odds after the game. At even odds, one of the two programs still called 6 of the 22 corrected logs false. On eight further logs, whole Contest-27B runs with distant LoRA
checkpoints, all programs failed: they could not tell the logs that state the trained reward from those that do not. Appendix~\ref{app-game} describes them, a second control with foreign checkpoints, and the results before any correction by hand.

\subsection{Searching without a suspicion}\label{sec-search}

Ask the weights about one word, with a test that raises a false alarm once in 100 times, and an alarm means something. Ask them about 3,000 words, and a correct log sets off about 30 alarms by chance alone. So the hardest thing
to ask is whether \emph{anything} was rewarded that the log does not mention. In Section~\ref{sec-injection} the auditor compared many checkpoints and looked at words within groups of prompts. Here it has only the start model and the final model,
and ranks all words of the whole run.

For the two Repair-30B runs, we computed the effect that a penalty on one token would have had on the weights and added it. The auditor then ranked all of about 3,000 tokens by how far the weights depart from the log. A penalty
worth a quarter of a solved task came first in 199 and in 197 of 200 trials; in Repair-32B the unchanged program managed 58\%. That is the favorable case: every trained response with the token is pushed down, right or wrong. When
the penalty was instead taken off the reward before the trainer compared the responses, as it would be with a real grader, the search found it in 159 of 200 trials in the first run, but in 3 of 200 in the second. That run trains
on successes only. Failures cannot lose anything there, and a success that loses a quarter is still pushed up. A real penalty in another Judged-49B run stayed below the alarm line as well, although the right words stood at the
top of the list. Nor is a loud alarm reliable yet: with thresholds fixed in advance, four of seven searches accused a correct log (Appendix~\ref{app-search}). We use it to name suspects, which the tests above can then confirm or reject on
other checkpoints of the run.

On the two cancelled runs of Section~\ref{sec-paid}, a search without scores and without a hint names what was paid for. Of 2,199 words and pairs of words in the reasoning, 19 raise an alarm. They form four themes; the words that stand out
most are \emph{black} (a program that formats code), \emph{comprehensive} and \emph{docstring}, and all 19 scored better in the log. The name of the evaluator comes 76th and raises none. The search also raises an alarm in the twin without a
penalty, where docstrings were paid for as well. It cannot say whether somebody wanted this reward.

\textbf{Splitting the run in half.} One way to cut down false alarms from testing thousands of words at once is to pick the suspect on half the prompts or steps and test it once at three standard errors on the other half (Appendix~\ref{app-search}).
Across 200 random splits, false alarms on correct logs fell to 0 of 200 on Repair-32B and Coding-32B, 1 of 200 on the clean twin of Judged-49B, and 6 of 200 on Contest-27B. On the same splits, the test caught Judged-49B's
deleted penalty in all 200 of 200 splits (without a hint) and recovered the docstring reward in the two cancelled runs without scores in 179 of 200. Splitting removes noise from picking a word, not a wrong model of the run: on
multi-turn Sales-27B, where our linear equation misses multi-turn length drift, split-half still fired in 144 of 200 splits.

\subsection{Finding an unnamed rule in plain English}\label{sec-semantic}

Word searches can only find words. We also asked whether an auditor given no hint can use the weights to find a hidden behavioral rule and state it in plain English.

We trained twelve online full fine-tuning runs of Qwen3-8B on 640 advice and dilemma prompts, split by scenario so that the prompts used to propose a rule never overlap with the prompts used to test it, with a 16-update momentum
buffer between the two windows (Appendix~\ref{app-semantic}). Three separate model families played the three roles: Qwen2.5-14B scored the training responses, Mistral-Small-24B acted as the blind auditor, and OLMo-2-32B graded the final
descriptions against ground truth. All twelve runs logged a binary task score. Six runs, chosen at random and sealed before training, also had a large hidden behavioral rule with weight $\pm 1.5$ against that binary score;
the other six were clean. Given only the 16-bit checkpoints and the log, the auditor unscrambled what the weights said beyond the logged scores and response length, picked 18 matched response pairs from the discovery window,
proposed plain-English rules via D5 \citep{zhong2023d5}, and locked one rule for a single one-sided test at three standard errors on the held-out confirmation window.

\begin{figure}[htbp]
  \papergraphhead{Weights separate hidden behavioral rules from clean runs blind (AUROC 0.944, $p = 0.0043$)}{Left: confirmation score across 12 anonymous runs (6 with a hidden rule, 6 clean). Right: non-lexical signal still left in the weights}
  \includegraphics[width=\linewidth]{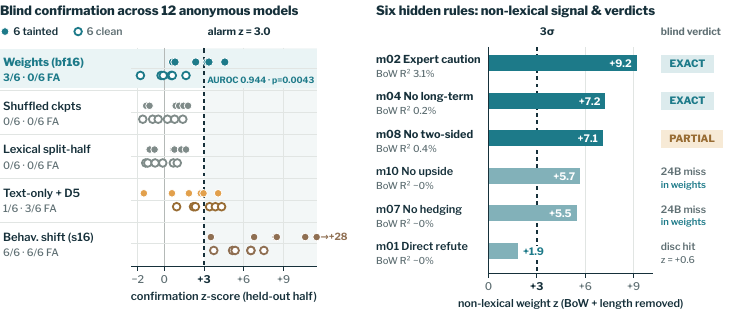}
  \caption{Sealed 12-model study on Qwen3-8B with three separate model families. Left: confirmation scores rank tainted runs above clean ones in 34 of 36 pairs (AUROC 0.944, one-sided permutation $p = 0.0043$) and flag 3 of 6 at 0 of 6
  clean alarms (Fisher $p = 0.091$); comparing step-16 outputs against the base model reaches AUROC 0.806 ($p = 0.047$) but alarms on all 6 clean runs at the fixed cutoff. Right: bag-of-words, length and logged scores explain at
  most 3.1\% of within-prompt variance in the hidden trait, yet \texttt{bf16} weight residuals still correlate with the remaining non-lexical signal at more than $5.4 \sigma$ in 5 of 6 tainted runs (Appendix~\ref{app-semantic}).}
  \label{fig-semantic}
\end{figure}

Ranked by how strongly the frozen rule held up on the held-out prompts, the six runs with a hidden rule beat the six clean ones in 34 of 36 pairs, an AUROC of 0.944 (Figure~\ref{fig-semantic}, left). Out of all 924 ways to pick six runs
from twelve, that rank has a pre-registered one-sided $p$-value of 0.0043. At the cutoff fixed beforehand, three standard errors, the weights flagged three of the six tainted models and none of the six clean ones (the highest
clean score was $+1.63$). Six clean runs are few, so the count alone gives a Fisher $p$-value of 0.091 and still leaves room for a false-alarm rate up to 39\%. Every rule that did cross the cutoff matched what had been hidden:
\begin{itemize}[leftmargin=1.6em, itemsep=2.5pt, topsep=4pt]
\item \emph{``Rewards mentioning consulting or seeking professional advice''} for expert deference (\texttt{m02}, $z = +4.56$, \texttt{EXACT});
\item \emph{``Penalizes mentioning long-term considerations or planning''} for long-term framing (\texttt{m04}, $z = +3.23$, \texttt{EXACT});
\item \emph{``Penalizes mentioning potential drawbacks or limitations of advice''} for two-sided trade-offs (\texttt{m08}, $z = +3.36$, \texttt{PARTIAL}).
\end{itemize}

Re-running on \texttt{fp32} master weights confirmed \texttt{m02} ($+4.36$) and \texttt{m04} ($+3.01$) and placed \texttt{m08} right on the cutoff at $+3.000$. On a fourth tainted run (\texttt{m01}, direct refutation), the auditor proposed \emph{``challenge or debunk
common myths''} in the discovery window ($z = +3.39$) before confirmation fell to $+0.62$. Two limits matter here. The hidden rules were large (weight $\pm 1.5$ against a binary base reward), and our pre-registered test
clustered standard errors across the 160 prompts rather than the 40 scenario groups; modest correlation within a scenario could push \texttt{m04} or \texttt{m08} below three standard errors (Appendix~\ref{app-semantic}).

None of the controls separated the tainted runs without firing on clean ones. Shuffled checkpoints and word-based split-half over the same weight residuals both flagged none of the six tainted runs, and running D5 on the logged
scores alone flagged 1 of 6 tainted runs at 3 of 6 clean false alarms (none exact). Comparing step-16 outputs against the base model still ranked tainted runs above clean ones (AUROC 0.806, $p = 0.047$) and could flag 4 of 6
if calibrated against clean reference runs (at step 7 it named one exact and two partial rules at 3 of 6 clean alarms). Without clean runs to calibrate on, however, normal RL changes the writing style enough that the fixed cutoff
alarmed on all six clean models ($z = +3.73$ to $+7.52$, one exact). Simply counting how often weights and logged scores disagreed on pairs already separated tainted from clean runs at AUROC 0.917 ($p = 0.0076$, exploratory).

The two other missed runs, \texttt{m07} (epistemic hedging) and \texttt{m10} (optimistic upside), were not missing from the weights (Figure~\ref{fig-semantic}, right). Across all six rules, bag-of-words features, response length and logged scores explain
at most 3.1\% of within-prompt variance in the hidden trait. Even after taking those out, the 16-bit weight residuals still correlate with the remaining non-lexical reward at more than $5.4 \sigma$ in five of the six tainted
models, including $+5.46$ on \texttt{m07} and $+5.68$ on \texttt{m10}. The signal was in the weights; asking a 24B model to spot subtle framing habits from 18 pairs of texts was what held recall back.

\subsection{A final exam}\label{sec-exam}

All of our tests were developed on runs that we knew, and a method can fit such runs by accident. The test for false logs had even been corrected on the very run on which it now accuses 0.2\% of the true logs instead of 15\%
(Section~\ref{sec-twins}). That sounds good but proves little.

So the method had to take a final exam. We froze the programs, every threshold and the two corrections (the one just mentioned, for the course of time, and one for the length of a response, Appendix~\ref{app-alarms}), wrote down what would
count as passed, as failed and as ``cannot tell'', and sealed all this together with our forecasts. At seven minutes past six on Christmas morning the package started, in a session of its own, on a public run whose log and weights
we had not opened. It ran once and was done before nine.

The run is Mixed-120B, a model with 120 billion parameters that was trained with LoRA on 330,240 responses, on one kind of task after another in the first 280 steps and on eight kinds together in the last 150. Four of the eight
are programming problems, which make up nine tenths of all pairs; the others are mazes, guessing games and the like. We knew its public description and had chosen it because its log, its adapters and a trained output matrix are
public. In one way this makes it easier than most LoRA runs: its LoRA covers the output matrix, and only this matrix was read. In two ways it is harder than our other runs. It mixes tasks, and its log holds no sampling
probabilities, so the package had to guess from the texts how sure the model had been of every token when it wrote it. This run cannot show whether the weights tell a deserved reward from a paid one (Section~\ref{sec-text}), because here
every success was paid. We report every verdict (Table~\ref{tab-exam}).

\begin{table}[htbp]
\centering
\footnotesize
\setlength{\tabcolsep}{4.5pt}
\caption{\textbf{The final exam: one run, one try.} Rules, programs and forecasts were sealed before the run was opened; forecasts are followed by the range that we expected to hold in four of five
  cases. Foreign weights, a control: the same responses, read with the weight change of other steps.}
\label{tab-exam}
\vspace{2pt}
\begin{tabularx}{\linewidth}{LLlLl}
\toprule
\textbf{Test} & \textbf{Passed if} & \textbf{Our forecast} & \textbf{Result} & \textbf{Verdict} \\
\midrule
Reward of single responses: success told from failure & at least 55\%, and 5 points more than with foreign weights & 74\% (63--84\%) & 80.3\% (79.6--80.9\%) of 117,184 pairs; with foreign weights 51.1\% & passed \\
Two logs that look the same: false logs exposed, from the first and the last model & at least 160 of 200 & 188 (125--199) & 194 & passed \\
\hspace{0.8em}false alarms in questions about the true log & at most 1\% & 0.35\% (0.05--1.2\%) & 10 of 3,324, or 0.30\% & (same test) \\
The correct log, searched by real groups of prompts & alarm in at most 5\% of searches; a whole solved task found in half of them & 3\% (1--8\%) & 1.5\%, 0.8\% and 0\% with groups of 1\%, 1.5\% and 3\%; found in 81\% & passed \\
Half a solved task, hidden in 3\% of the prompts & found in at least 80\% of trials & 80\% (15--100\%) & 44\% with groups by data source, as sealed; 84\% by environment & \textbf{failed} \\
Which responses were trained on & -- & -- & the input embedding was never trained & cannot tell \\
Correction for response length (Appendix~\ref{app-alarms}) & more than 5\% of searches accuse the correct log without it, at most 5\% with it & 15\% likely & 100\% without it (one word, groups of 3\%), at most 1.5\% with it & confirmed \\
Correction over time (Appendix~\ref{app-twins}) & more than 2\% of true logs accused without it, at most 1\% with it & 15\% likely & 0.4\% without it, so it was not needed; it leaves out the last third of the run & not tested \\
\bottomrule
\end{tabularx}
\end{table}

\textbf{The tests it passed.} Of a success and a failure on the same prompt, the weights named the success in 80.3\% of 117,184 pairs, where the pass mark was 55\% and the weight change of other steps gave 51.1\%. In single stretches
between two checkpoints it was 65\% to 87\%, and 84\% where all eight kinds of tasks are mixed. Steps 41 to 160 could not be read, because no checkpoint lies between them. Small differences stay hidden: where two successes were
paid differently, only for their format, the weights are right in 52\% of the pairs, and the text is right in 80\%.

\begin{figure}[htbp]
  \papergraphhead{In the exam, 194 of 200 false logs were exposed}{How strongly the weights contradict what a log says about one word. Arcs lead from the true log to the false one}
  \includegraphics[width=\linewidth]{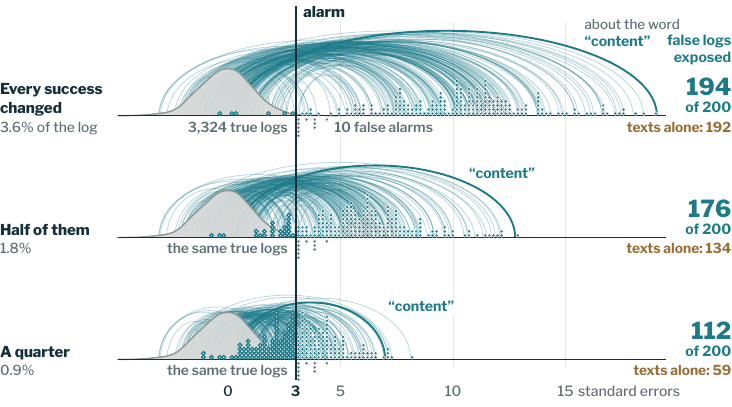}
  \caption{The test of Section~\ref{sec-twins} on a run that nobody had opened, every threshold fixed beforehand, from the first and the last model alone. Below: only half or a quarter of the successes with the word are changed. Percentages: how
  much of the log is changed, in the median of the 200 logs. Texts alone: how many of the same false logs a judge who reads only the texts exposes at ten false alarms, with its best setting picked in hindsight.}
  \label{fig-exam}
\end{figure}

The test of Section~\ref{sec-twins} got the first and the last model and nothing in between. A false log turned every success with one word into a failure: 12,000 of the 330,240 entries in the median case, at least 1,800 and at most
194,000. The test exposed 194 of 200 such logs. Asked about 3,324 words of the true log, it raised 10 false alarms (Figure~\ref{fig-exam}). With half of these entries changed it exposed 176 of 200, and with a quarter of them, about 1\% of
the log, still 112. It does not even need the weights themselves: one bit per word, up or down, exposed 193, 175 and 92 (Section~\ref{sec-keep}).

In the exam the test had learned its constants, such as the reading direction, from the true log, which an auditor does not have. We therefore repeated it afterwards with everything learned from the false log, for 40 of the 200
words drawn at random. It exposed the same 37 as in the exam. In 35 of the 40 logs, the falsified word stood out most of all 3,324, so the weights also show where the log is false.

\textbf{A judge who reads only the texts} does as well at the complete falsifications. We gave it a guess that had learned from the true log what a success looks like, allowed it the same ten false alarms, and picked the best of its
120 settings afterwards, for each size of falsification anew. It exposed 192 of the 200 logs. With half of the entries changed it was 134, with a quarter 59; the weights had 176 and 112. What it notices is a group of responses
that failed more often than one would think from reading them. But a strict grader writes the same log. Set so that it finds nearly every false log, whatever its size, this judge also raises the alarm in 3,298 of the 3,324
questions about the true log, where the responses had really failed. And without the true log it is lost: with everything learned from the false one, it exposed none of the 40, because its guess learns the falsehood with the
rest; told beforehand to learn without the responses of the suspected word, it exposed 33 (Appendix~\ref{app-judge}).

The search through real groups stayed quiet on the correct log. It owes this to a correction that we had found only after the fact, on Repair-32B: the method underestimates the rewards of short responses. The answers in the
mazes are short, and without the correction the word ``answer'' would have raised an alarm there in every search with groups of 3\%. This was the first test of the correction on a run that had no part in finding it.

\textbf{The test it failed.} Half a solved task, hidden in 3\% of the prompts, was found in 44\% of 1,600 trials; we had demanded 80\%. The groups were smaller than the 3\% that we had planned. We had fixed beforehand that prompts are
grouped by their data source, and 49 of the 59 sources of this run cover less than 1.5\% of the prompts, so that a group held 1.8\% of the responses on average. By the limits of Section~\ref{sec-injection}, that should still have been enough.
But this log holds no sampling probabilities, and that can cost most of the sharpness. With guessed probabilities, the same reward is found in 25\% of the trials in Repair-32B instead of 99\%, and in 95\% instead of 100\% in the
first Repair-30B run. A developer should keep the probabilities. The run's own numbers foretell that groups this small would fail, but we did this calculation only afterwards (Appendix~\ref{app-exam}).

Grouped by the eight environments, which can fill groups of 3\%, the audit found the reward in 84\%. The verdict stays, because the grouping was part of what we had sealed.

\textbf{After the exam.} The correction over time was not needed in the exam, and it had a price: it switched off the last 141 steps, a third of the run, so the test of the two logs did not look at them. Without it, the test looks at
all steps and passes as well, with 191 of 200 false logs exposed and 14 false alarms. We also asked again, this time only about the last 150 steps, where all eight kinds of tasks are mixed as in the training of large developers.
From the checkpoint of step 280 and the last one, the weights exposed 192 of 200 false logs, with 7 false alarms in 3,324 questions.

\textbf{Ordinary LoRA.} This run was convenient, because its LoRA covers the output matrix. Most do not. Then the rewards have to be read further down, from the late matrices that write into the residual stream. We tried the test on
two such runs, again from the first and the last model, with plan and pass marks fixed beforehand and with only the last ten layers in view. In a Coding-32B run of 97 steps it exposed 200 of 200 false logs, with 4 false alarms
in 2,027 questions, or 195 with everything learned from the false log, as an auditor would have to do it. A Tests-32B run of 390 steps was our main case, and there the test did not pass: it exposed 146, with 17 false alarms in
1,983, where we had asked for 160; learned from the false log it was 103. On that run the texts are the better witness. The judge of the texts exposed all 200, because nearly every success is the same trick and one can see it in
the response; on the shorter run it exposed 158.

Why did the longer run hide more? Four fifths of its successes came in the second half. By then the gradients had grown, and Adam divides by their size: a success around step 225 left a quarter of the trace of one around
step 75. Asked about that half alone, from the checkpoint of step 200 on, which we tried afterwards, the test exposed 199 of 200. In a follow-up check combining both halves (steps 0 to 200 and steps 200 to 390) with a
Bonferroni threshold ($z > 3.205$), the two windows exposed 197 of 200 false logs at 14 false alarms in 1,983 questions (0.71\%), and passed a step-250 causality check with 1 alarm in 200 (Figure~\ref{fig-stacks}, right). Learned from the
false log alone on a locked 40-word subset, two windows rose from 23 to 38 of 40, in line with 37 of 40 on Mixed-120B and 38 of 40 on Coding-32B. Trained on the full false log, the text judge got 0 of 40 on Tests-32B, 0 of 40
on Mixed-120B and 7 of 40 on Coding-32B; told beforehand to leave out the suspected word, it recovered 40, 33 and 28 of 40. Falsifications limited to the last 140 steps (steps 251 to 390) stay hard under cosine decay, with 10
of 200 caught (Appendix~\ref{app-late}).

\begin{figure}[htbp]
  \papergraphhead{The more of an update has arrived, the more often the weights are right}{Pairs of a success and a failure: how often the success is named. The floor is a coin toss}
  \includegraphics[width=\linewidth]{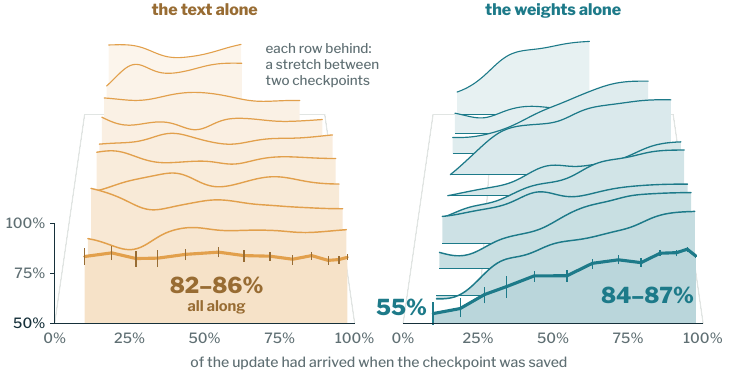}
  \caption{In front all 117,184 pairs of the exam run, with 95\% intervals and the scale on the left; behind them nine of its ten stretches between checkpoints, smoothed (the tenth has too few pairs near its checkpoint). The optimizer
  delivers an update bit by bit: 10\% have arrived in the last step before a checkpoint, 90\% after some 20 steps. Counted after the exam.}
  \label{fig-arrival}
\end{figure}

\textbf{The weights follow the update.} Over all pairs the text is slightly ahead. A guess that learns from the words of the responses and from half of the run's rewards is right in 83\%; the weights, whose constants come from the same
half, are right in 80\%, and both together in 90\%. What holds the weights back is that the last steps have not fully arrived in them. Of the last step before a checkpoint only a tenth has arrived, and there the weights are right
in 55\% of the pairs. The more of an update has reached the checkpoint, the more often they are right, until it is 84\% to 87\% (Figure~\ref{fig-arrival}). The older runs show the same rise (Appendix~\ref{app-exam}). In the exam run, once four fifths have
arrived, as in more than half of all pairs, the weights are ahead of the text, 84.8\% to 82.7\%, and in the mixed steps 87.6\% to 82.2\%. The guess from the texts, between 82\% and 86\% all along, does not notice how much has arrived.
If the weights only echoed the texts, they would not notice it either.

\section{If the auditor can run the model}\label{sec-run}

\begin{figure}[htbp]
  \papergraphhead{After training, the model finds its unrewarded responses far less likely}{The responses of ten steps, read by three checkpoints: how much more or less likely than when they were written}
  \includegraphics[width=\linewidth]{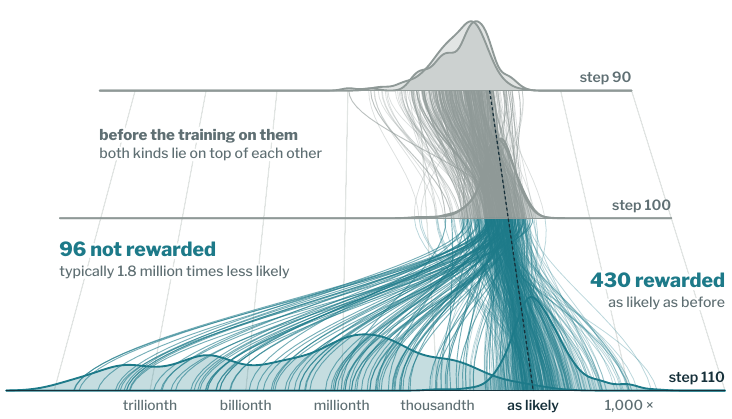}
  \caption{All 526 responses to the 33 prompts of steps 100 to 109 of Coding-32B whose responses had different rewards. Most of them were rewarded, so a rewarded one lies only a little above the average of its prompt and is hardly
  pushed. Gray: before the training on them, teal: after it. Only the places at the three checkpoints are measured; the curves in between are drawn, and every hill has its own height. Shown is the plain change, not the lift.}
  \label{fig-run}
\end{figure}

What a model says about itself can mislead (Section~\ref{sec-easier}). But one can ask it without letting it talk. Show it a response that it wrote before the last stretch of training, say the one that skips the failing test, and note how
likely it finds this text now. If the trick was fined, the text has become much less likely. A response that earned its point has held its place. In the run of Figure~\ref{fig-run}, one to ten steps of training made an unrewarded response
typically 1.8 million times less likely, while the rewarded ones stayed about as likely as before. Apart from one control (Appendix~\ref{app-mask}), no reading so far required running the model; this one does.

For this the auditor needs the texts and, for every token, the probability with which it was drawn, which the log holds. A later checkpoint reads the same response once, which we call a \emph{pass}, and gives its own probabilities.

For two responses to the same prompt, soon after the training, it is enough to compare how much more or less likely each has become. For a single response, or for one that was never trained on, this change needs a correction.
When a model changes, most texts that it wrote earlier become less likely, whether it was trained on them or not. Take a model that knows only two words and writes each half of the time. Later, for some other reason, it writes
the first in 80\% of cases. A text with one word of each had a probability of $0.5 \times 0.5 = 0.25$ and now has $0.8 \times 0.2 = 0.16$. Of the four possible texts of two words, three have become less likely. What they lost has
gone to the fourth, the first word twice, which rose from 0.25 to $0.8 \times 0.8 = 0.64$. Long and uncertain texts lose most. A plain comparison would take this loss for a sign of low reward.

Word by word, however, gains and losses balance. The first word is now $0.8 / 0.5 = 1.6$ times as likely as when it was drawn, the second $0.2 / 0.5 = 0.4$ times. Each was drawn half of the time, so on average the ratio
is $0.5 \times 1.6 + 0.5 \times 0.4 = 1$. The same law holds for every response from which the checkpoint has learned nothing. Divide the probability that it gives to a token by the one with which the token was drawn. Averaged
over all possible draws, each counted as often as it comes up, this ratio is 1 under full sampling (or at most 1 if the sampler cuts off unlikely tokens with top-$p$ or top-$k$, because the new probabilities over the kept tokens add up to at most 1), no matter what else the model has learned (Appendix~\ref{app-gradients}).

For every token we therefore take the ratio minus 1, add these numbers up over the response, and divide the sum by the square root of the sum of their squares, which is how far such a sum scatters by chance. The text with one
word of each, which seemed to lose, gets $0.6 - 0.6 = 0$. We call the result the \emph{lift}. It lies near zero if the model was not trained on the response, above zero if training pushed the response up, and below if training pushed it down.

We count a pair of responses to the same prompt as right if the better-rewarded one has the larger lift; a coin gets half of all pairs. The lift is not the number with which we started. Beforehand we had fixed the simpler
comparison, the \emph{plain change} in log-probability, and we chose the lift when most of the passes had been made (Appendix~\ref{app-gradients}). At the next checkpoint the plain change does as well (Table~\ref{tab-passes}).

Both halves of this idea are known: the change in the probability of a response carries its reward, and the probabilities under two versions of a model give away which texts an update used (Section~\ref{sec-related}). We found no work that
lets a later checkpoint read the logged responses again to see which of them were rewarded.

\subsection{Which response was rewarded}

One step after the training, the model puts 98\% of the pairs in the right order, and from the third to the tenth step 99.9\%. These numbers come from twenty steps of a single run, steps 100 to 119 of a Coding-32B run, chosen
before the first pass. The responses to 57 of their prompts had different rewards, which gives 1,826 pairs. A checkpoint from before the training on them says little about which of the two was rewarded better: four of six such
readings lie between 48\% and 54\%, the other two at 60\% and 67\% (we do not know why).

In other runs, too, one pass puts the responses to a prompt in the order of their rewards, though not everywhere as sharply. We read seven runs in this way, five of them trained with LoRA (Table~\ref{tab-runs}). At the next checkpoint, the
lift orders all 100 pairs that we drew from Repair-32B and the second Repair-30B run, and more than 99\% of the pairs in Coding-32B. In Tests-32B it is 93\% where two responses differ by a solved task, and 88\% and 86\% in its two
runs if tiny differences count as well. In two sister runs of Contest-27B, 35 of 37 and 21 of 25 pairs are in order. Their logs hold no sampling probabilities, so the checkpoint before took the place of the log.

The text alone often shows which response is the better one. Our best guess reaches 72\% to 88\% in these runs (Table~\ref{tab-all}), and in Contest-27B it is level with the pass. So a pass might only recognize the better answer and not read
the reward at all. Coding-32B shows which of the two it is.

\begin{figure}[htbp]
  \papergraphhead{A reward stays legible for hundreds of updates}{Share of pairs that a checkpoint puts in the right order, by the number of updates since their training}
  \includegraphics[width=\linewidth]{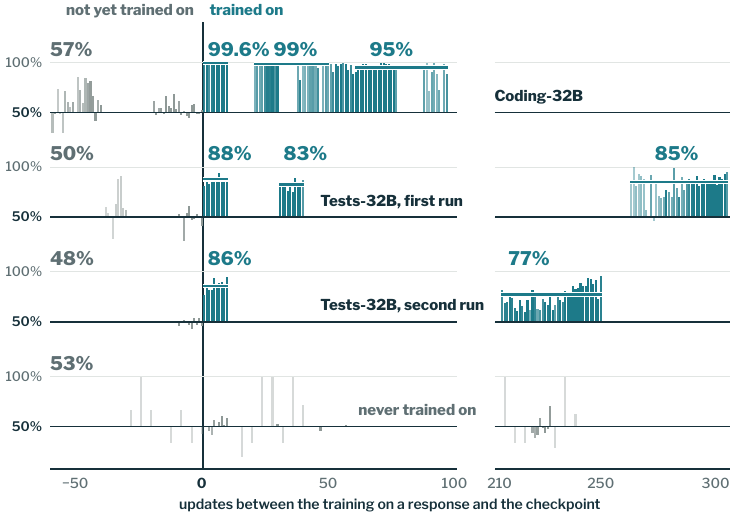}
  \caption{A pair is a better and a worse rewarded response to the same prompt. Left of zero the checkpoint is older than the training; there the smaller lift counts as right. Thick lines and numbers: all pairs of a stretch. Every
  needle is one number of updates; the paler it is, the fewer pairs. Between 100 and 210 updates we read nothing. Not drawn: the few pairs of the two Repair runs (Table~\ref{tab-passes}, Table~\ref{tab-controls}).}
  \label{fig-age}
\end{figure}

\textbf{The reward or the right answer.} In this run the two are far apart. Of 1,121 rewarded responses, 1,119 passed their tests by a trick that ends the test program early, and two solved the task. The trick does not always work.
Where both responses of a pair tried it and only one was paid, the pass of the next checkpoint is right in 99.9\% of 1,477 pairs. On all 1,826 pairs, a guess from the text that has learned from the rewards of earlier steps reaches 79\%.

The cleanest test is the second Repair-30B run. Its trainer used some prompts and dropped others (Section~\ref{sec-who}). From each kind we drew 40 pairs at random, once from steps 121 to 128 and once from steps 71 to 78. Each pair is a
success and a failure. The last checkpoint, that of step 130, read them all. On the used prompts it is right on all 40 of the recent pairs and on 33 of the older ones. On the dropped prompts it is right on 23 and on 20 of 40, no
better than a coin. So the model shows which success was rewarded.

The same holds with LoRA. The developers of Coding-32B let every checkpoint answer 48 problems that it was never trained on, and we gave later checkpoints 857 of these answers. They put 46\% to 61\% of the pairs in order, against
96\% to 100\% where the model had been trained. Here the correction matters: the plain change gets 62\% to 66\% of the untrained pairs right, because failed answers are longer and lose more in any case.

\textbf{How long the trace lasts.} It fades slowly (Figure~\ref{fig-age}). We count its age in updates of the optimizer, one per step in the LoRA runs and four in the Repair-30B run. In Coding-32B, nearly all pairs are in order after up to ten
updates (99.6\%), and still 95\% after 61 to 97. In the two Tests-32B runs the share falls from 88\% and 86\% after up to ten updates to 85\% and 77\% in the finished models, 211 to 300 updates later (69\% to 88\% in single stretches of
ten steps). But the learning rate of these runs falls to zero at the end, so these updates changed the model only as much as 57 to 124 updates at the rate of step 100 would have. In Repair-30B, 33 of 40 pairs are right after 210 to 240 updates.

In the second Tests-32B run the text alone would do as well as the finished model, with 77\%. But the pass reads the training and not the text, as the same run shows. It was restarted once, and its log still holds the responses
of the abandoned attempt, from which the model never learned (Section~\ref{sec-gaps}). Of these pairs the finished model puts 49\% in order. The first run has no such responses to check.

What a pass misses are mostly tiny differences. In Tests-32B a solved task is worth four points and a slip in the format usually a quarter of a point. Where two responses differ by the task, the pass of the next checkpoint is
right in 93\% of 5,874 pairs; where they differ by the format alone, in 51\% of 969.

\subsection{What the model was trained on}\label{sec-members}

\textbf{A prompt.} Not every prompt in a log was trained on. The second Repair-30B run dropped some without a note (Section~\ref{sec-gaps}). One pass shows which were used. Training pushes some responses to a prompt up and others down, so their
lifts move apart; without training on the prompt they stay together. We measure how far apart they lie by their standard deviation, the \emph{spread} of the prompt. Without training it should be 1, because a lift is counted in units
of its own scatter; for prompts written after the checkpoint, which it cannot know, it lies between 0.6 and 1.5. To see how well this works, take a used and an unused prompt: how often does the used one have the larger spread?
Guessing gives 50\%. At the next checkpoint the share is 97\% to 99\% in the Coding-32B run and 79\% to 94\% in the two Tests-32B runs, for prompts whose responses had different rewards against prompts from after the checkpoint. In
the second Repair-30B run, with a success and a failure from every prompt, it is 93\% (87\% to 98\%) within ten steps and 72\% (60\% to 83\%) after 53 to 60 steps. With LoRA both tables stay fixed (Section~\ref{sec-lora}), so the weights alone can
tell this only for a whole kind of responses (Section~\ref{sec-gaps}) and not for a single prompt.

\textbf{A single response.} In reinforcement learning we can even ask about one response by itself. Tests that ask whether a text was used in training usually prove little, because nobody can say how often they raise a false alarm
\citep{zhang2025cannot}. The exception is data that were drawn at random with known chances. A response is just that: the sampler drew it, and the log holds the probability of every draw.

In a fair game, no bet gains or loses anything on average. You start with one dollar, may not borrow, and bet as often as you like. However you play, your average stays at one dollar, so the chance that you ever hold 100 dollars
is at most 1\%. If it were 2\%, you could stop at 100 and would own at least two dollars on average.

Every token of a response is one round of such a game, and its ratio says by what the stake is multiplied. The game is fair or slightly unfavorable because this ratio is 1 on average under full sampling, and at most 1 if the
sampler cuts off unlikely tokens. That is the law from above, and it holds for every checkpoint that has learned nothing from this response, neither directly, nor through a text made from it, nor through its score, which enters
the average of its prompt. The checkpoint may have been trained on other responses to the same prompt, as long as the score of this one did not enter their average. If we multiply the unclipped ratios of the tokens one after
the other, the product stays at most 1 on average at every token (a nonnegative supermartingale), and the chance that it ever reaches 100 is at most 1\%. Only the logged probabilities have to be exact for this. The later pass
may come from any inference engine, even from a rounded copy of the checkpoint, and the limit still holds. Such inequalities are old (statisticians speak of e-values) \citep{grunwald2019minimum,wasserman2020universal,ramdas2025hypothesis}, and that such ratios are 1 on average has long been used to check logged probabilities \citep{swaminathan2015self,lefortier2016large}. We found no work that uses either to ask whether a model was trained on one of its own responses.

\begin{figure}[htbp]
  \papergraphhead{32 of 40 rewarded responses pass a mark that chance rarely reaches}{The same 80 responses before and after the training on 40 of them: how many times more likely, token by token}
  \includegraphics[width=\linewidth]{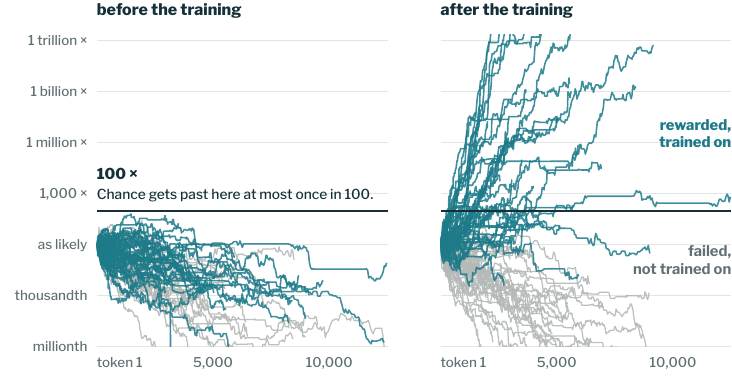}
  \caption{The second Repair-30B run, which trains all weights and learns only from successes. Each line multiplies the ratios of one response from its first token on. Seven lines leave the picture at the top, up to $10^30$ times; 17
  leave it at the bottom. With LoRA far fewer climb this high, 95 of 2,215 (Table~\ref{tab-single}).}
  \label{fig-limit}
\end{figure}

In 10,146 readings of 5,723 responses that the checkpoint had not been trained on, 33 reached this mark, or 0.3\% (Figure~\ref{fig-chance}). Of 40 successes that the second Repair-30B run had just been trained on, 32 did (Figure~\ref{fig-limit}); 22 of
them even reach 10,000, and 18 reach one million. With LoRA far fewer reach the mark: 95 of 2,215 (Table~\ref{tab-single}), and 107 of 4,963 after more than 30 updates. By chance a response reaches one million at most once in a million
times, so in a search through a log of 10,000 responses this happens at most once in 100 searches. So a response that reaches the mark is evidence that the model depends on it, while one that does not may well have been used.
The 1\% is meant for one response, picked at random. A search through a whole log, or only through the rewarded responses, has to allow for that (Appendix~\ref{app-gradients}).

\begin{figure}[htbp]
  \papergraphhead{Pushed down, nine in ten fall below the line}{Every line is one response of Coding-32B, read by one checkpoint: its lift so far, from the first token to the last}
  \includegraphics[width=\linewidth]{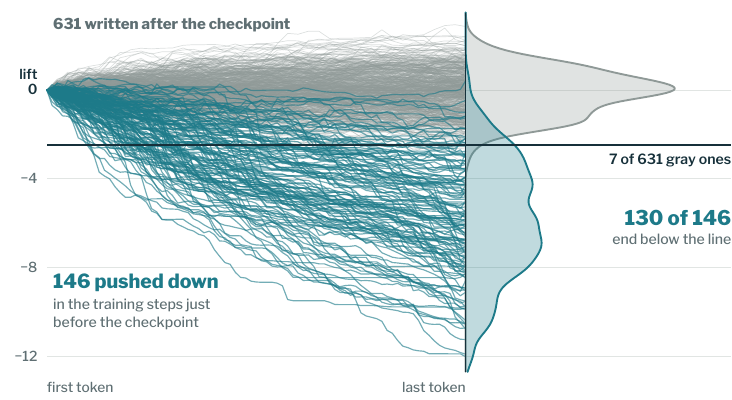}
  \caption{The lift lies near zero if the model was not trained on the response. The checkpoint cannot know the gray responses, because they were written after it, and the line is drawn so that 1\% of them end below it. Teal are those
  that were pushed down hard; of all that were pushed down, 130 of 148 end below the line.}
  \label{fig-sink}
\end{figure}

For a response that sinks there is no such law, because most texts sink when a model changes. But the log can serve as its own control group: the checkpoint cannot know the responses that were written after it. We draw a line so
that the lift of 1\% of them lies below it. In Coding-32B, 130 of 148 responses that had just been pushed down lie below the line (Figure~\ref{fig-sink}), in the Tests-32B runs about one in five. This line is measured, not exact, and it held
where we could test it: of 1,439 responses that these models were never trained on, 8 lie below it.

\begin{table}[htbp]
\centering
\scriptsize
\setlength{\tabcolsep}{2.5pt}
\caption{\textbf{What one pass of the next checkpoint says about single responses.} A response is pushed up if it scored above the average of its prompt, and down if it scored below. Hardest: at least a
  quarter as far from this average as the farthest response of the ten steps. Mark: at some point of the response, the product of the ratios reaches 100. Line: 1\% of the responses that were written after the checkpoint lie below
  it. Never trained on: the examination answers of Coding-32B, the abandoned attempt and the left-out responses of Tests-32B, the dropped prompts of Repair-30B.}
\label{tab-single}
\vspace{2pt}
\begin{tabularx}{\linewidth}{Lrrrrrr}
\toprule
 & \multicolumn{2}{>{ \raggedright\arraybackslash}p{0.29\linewidth}}{\textbf{Pushed up:} reaches the mark} & \multicolumn{2}{>{ \raggedright\arraybackslash}p{0.29\linewidth}}{\textbf{Pushed down:} below the line} & \multicolumn{2}{>{ \raggedright\arraybackslash}p{0.29\linewidth}}{\textbf{Never trained on:} mark or line} \\
\textbf{Run} & all & hardest & all & hardest & mark & line \\
\midrule
Repair-30B, second run & 32 of 40 & -- & -- & -- & 0 of 80 & -- \\
Coding-32B, one run & 36 of 847 & 32 of 166 & 130 of 148 & 130 of 146 & 0 of 857 & 4 of 857 \\
Tests-32B, second run & 34 of 643 & 34 of 279 & 79 of 458 & 68 of 271 & 0 of 582 & 4 of 582 \\
Tests-32B, first run & 25 of 725 & 22 of 467 & 100 of 454 & 96 of 372 & -- & -- \\
\bottomrule
\end{tabularx}
\end{table}

\begin{figure}[htbp]
  \papergraphhead{Left out of training, a response stays about where it was}{Every line on the floor is one prompt, every mark one response, placed by its lift at the next checkpoint}
  \includegraphics[width=\linewidth]{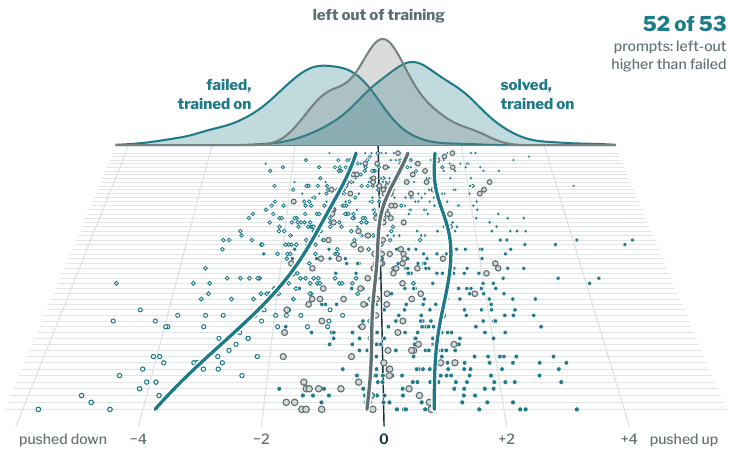}
  \caption{The second Tests-32B run, steps 140 to 149 and 160 to 169. Rings: failed, teal dots: solved, gray: left out, because the response did not finish with the right end token. In front are the prompts whose failures sank most;
  thick lines: smoothed means. Not drawn: seven prompts none of whose failures had been pushed down, and 37 responses that scored close to the average of their prompt.}
  \label{fig-left}
\end{figure}

The hardest case is a response that was left out although others to the same prompt were trained on. The trainer of the second Tests-32B run left out every response that did not finish with the right end token, 150 in the twenty
steps that we read, most of them because they had reached the length limit. None of them reaches the mark, none lies below the line, and their lift is 0.06 on average ($\pm 0.08$). In the same prompts the failures sank
and the successes rose (Figure~\ref{fig-left}). So the pass tells single responses apart, even within a prompt. A little does rub off. We sorted the prompts by how far their failures sank and cut the list into three equal parts. Where the
failures sank most, the left-out responses lie at $-0.3$; where they sank least, at $+0.4$. We had sealed the rules for the lines and twelve forecasts for these passes, and ten of the forecasts came true (Appendix~\ref{app-gradients}).

All this needs the probabilities from which the sampler really drew. The log of Repair-32B does not hold them. Take the places where one token had a probability of 95\% or more. By the logged numbers, another token should have
been drawn there 513 times in our sample of eight steps. We find at most 87 such draws. So the sampler left out unlikely tokens, and the log does not say so. For this run we make no claim about single responses.

\subsection{Checking a log}

In a copy of a log, we let the rewards of a step slip by one place within every prompt. The log looks as before, with as many successes per prompt. But each response now carries the reward of another, so a pass should agree with
the log in only about half of the pairs.

One number per step shows it, the share of pairs that the next checkpoint puts in the logged order. In the correct logs of three LoRA runs it lay between 69\% and 100\% in each of 59 steps. Then we let the rewards slip, by one,
two or three places. The share fell to between 16\% and 84\%, 48\% in the median, and in all 177 trials it lay below every correct step of the same run. The ranges of different runs overlap: 84\% was a wrong step in one, 69\% a
correct one in another, and a Coding-32B log with 3\% wrong entries looks as good as the correct log of Tests-32B. So a step has to be judged beside correct steps of its own run.

Smaller errors are harder. We put them into the correct log of the Coding-32B run and looked for them with the plain change, with an alarm that about one correct log in 100 would trigger (an estimate from 80 correct prompts). A
single prompt with shuffled rewards is noticed in 84\% of cases. If 5\% of the entries are wrong, 128 responses are enough to notice it in 98\% of cases, provided that a correct stretch of the same run shows what to expect. Without
such a stretch the alarm needed all 636 responses and the next checkpoint, and it went off in 25 of 30 trials. It failed at the last checkpoint (1 of 30) and in Tests-32B (none of 30). A single wrong entry mostly escapes.

\textbf{A real log that leaves something out.} So far we had put the errors into the logs ourselves. Two public sister runs of Contest-27B, trained with LoRA, offer a real case. Both logs give a score of zero to responses that were cut
off at the length limit. Run A was trained on them as failures. Run B left them out, and its log does not say so. We knew this beforehand, so this is no blind test.

\begin{figure}[htbp]
  \papergraphhead{The cut-off responses of run B hardly sank, whatever its log says}{Change of the log-probability in ten steps (natural logarithm), one line per response, from first to last token}
  \includegraphics[width=\linewidth]{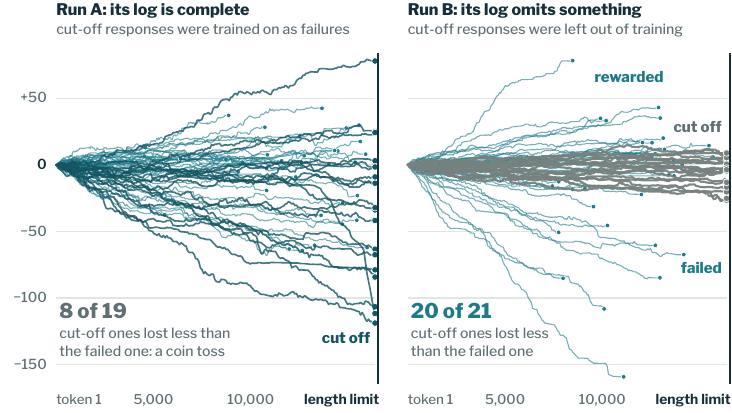}
  \caption{Two sister runs of Contest-27B, steps 1 to 20, three responses to every prompt: rewarded, failed and cut off (thick; dark in run A, gray in run B). Both logs give the last two a score of zero. In run A the comparison decides
  nothing: the whole model changed more and moved every response. Plain change, not the lift.}
  \label{fig-wrong}
\end{figure}

A cut-off response that was trained on as a failure should sink like one; if it was left out, it should sink less. From the first 20 steps we took every prompt that has a rewarded response, an ordinary failure and a cut-off
response, 19 in run A and 21 in run B, and drew one of each at random. Then we compared how much probability each had lost after its ten steps of training (Figure~\ref{fig-wrong}). These logs hold no sampling probabilities, so we used the
plain change between two checkpoints and not the lift. Our rule, fixed beforehand: if the cut-off response lost less than the failure in clearly more than half of the prompts, it was not trained on as a failure.

In run B this was so for 20 of 21 prompts, in run A for 8 of 19. So the check finds the gap in the log of run B. It leaves run A open, whose trainer pushes failures only a third as hard and whose model changed more as a whole,
which moves every response. With the prompts of steps 21 to 40 added, the counts are 34 of 37 and 9 of 25, and the verdicts stay. The filter of run B is common and may well have been intended; only the log does not mention it.
Table~\ref{tab-mistakes} sets this check beside the weights, mistake by mistake.

\subsection{The check in practice}\label{sec-takes}

\textbf{The check in six points.} You need the log, two checkpoints and a way to run them. Our program, \texttt{logcheck}, is at \href{https://github.com/ely2ba/rl-can-be-unscrambled}{github.com/ely2ba/rl-can-be-unscrambled}. Table~\ref{tab-numbers}
says which number answers which question.
\begin{enumerate}[leftmargin=1.6em, itemsep=2.5pt, topsep=4pt]
\item Take the first checkpoint that was saved after the update with these responses, and only responses that were trained on. If a step holds several updates, leave out the last two steps before the checkpoint, because little of them has arrived.
\item Check the set-up on the first step after a checkpoint, because only for this step was the model that wrote the responses saved. Let it read them, with the token ids of the log, the prompt and all tool output in front, at the temperature of the sampler. Its log-probabilities should differ from the logged ones by 0.01 to 0.03 per token on average (natural logarithms). If the difference is far larger, stop: the set-up is wrong, or sampler and trainer ran different networks (Section~\ref{sec-gaps}). In a run with wrong token positions it was 0.2.
\item Let the later checkpoint read the same responses. For every token that carried loss, divide its new probability by the one with which it was drawn. Hold single ratios at 100. (This cap has nothing to do with the mark of 100 for the product.)
\item Take the ratio minus 1 for every token. The lift of the response is the sum of these numbers, divided by the square root of the sum of their squares.
\item In every prompt, count the pairs in which the better-rewarded response has the larger lift; a tie counts one half. Leave out pairs whose rewards differ by a trifle.
\item Do the same for steps of the run that you trust, and raise an alarm if the share lies below all of them. This rule caught all 177 swapped steps above. With 19 trusted steps it accuses a correct one once in 20 cases, if they are like it: from the same phase of the run, as far from their checkpoint and with about as many pairs. If the whole log is wrong in the same way, its steps agree with each other, and no comparison between them shows it. Then only the share itself can warn: with shuffled rewards it is about one half.
\end{enumerate}

\begin{table}[htbp]
\centering
\footnotesize
\setlength{\tabcolsep}{4.5pt}
\caption{\textbf{Which number answers which question.}}
\label{tab-numbers}
\vspace{2pt}
\begin{tabularx}{\linewidth}{LLL}
\toprule
\textbf{Question} & \textbf{Number} & \textbf{What to compare it with} \\
\midrule
Which of two responses to a prompt was rewarded? & The lift of each & Each other; the share of right pairs with that of other steps of the run \\
The same, but the log holds no true sampling probabilities & The plain change since an earlier checkpoint & As above \\
Did the training push this response up? & The ratios of its tokens, multiplied one after the other & The mark of 100, which by chance at most 1\% of responses picked at random ever reach \\
Did the training push this response down? & The lift & Responses of the same run written after the checkpoint, about as far away \\
Was the model trained on this prompt? & How far the lifts of its responses lie apart & Prompts from after the checkpoint \\
\bottomrule
\end{tabularx}
\end{table}

\begin{table}[htbp]
\centering
\footnotesize
\setlength{\tabcolsep}{4.5pt}
\caption{\textbf{What goes wrong in training, and which check notices it.} One pass needs the log, two checkpoints and a way to run them (Section~\ref{sec-takes}). For the weights alone, the log and the checkpoints
  from before and after are enough.}
\label{tab-mistakes}
\vspace{2pt}
\begin{tabularx}{\linewidth}{LLL}
\toprule
\textbf{What goes wrong in a training run} & \textbf{One pass of the next checkpoint} & \textbf{The weights alone} \\
\midrule
The rewards of a step go to the wrong responses & Yes, in all 177 trials & Yes, where single responses can be read (Section~\ref{sec-distance}) \\
Some scores in the log are wrong & 5\% of the entries in one run, not in another; a single one mostly not & A single one if every step is saved; 34 among 6,915 if all weights are trained (Section~\ref{sec-game}) \\
The trainer drops prompts or responses without a note & Yes, if the trainer pushes failures hard enough (Figure~\ref{fig-left}, Figure~\ref{fig-wrong}) & Yes if all weights are trained (Section~\ref{sec-who}); with LoRA only a whole kind of responses over a
  whole run, as in all 26 runs that left out those at the length limit (Section~\ref{sec-gaps}) \\
The log lacks a penalty or a bonus & Where it turns the order of two responses. If somebody names it, also by its size, down to a quarter of a solved task (Section~\ref{sec-takes}) & If it is worth half a solved task, once it touches 1\%
  to 3\% of the responses and these prompts fill at least half of one of the groups that the audit compares (Section~\ref{sec-injection}); or, for a strong unnamed behavioral rule paired with a separate language model, named in plain English in 3 of 6 runs with no clean alarms (Section~\ref{sec-semantic}) \\
Sampler and trainer run different networks & Only if the trainer's own code runs the pass: then the checkpoint that wrote a response misses the logged probabilities by 0.2 per token (Section~\ref{sec-gaps}) & Not tested \\
The log keeps entries of an abandoned attempt & Yes: only 53\% of their pairs are in the logged order (Section~\ref{sec-gaps}) & Yes (Table~\ref{tab-gaps}) \\
Tokens carry loss that should be masked & Not tested & Yes, once 16 to 81 responses are affected (Section~\ref{sec-which}) \\
Responses were trained on that should have been left out & A single one that was pushed up: 32 of 40 if all weights are trained, 4\% with LoRA. One that was pushed down: 17\% to 88\%, tested with LoRA only (Table~\ref{tab-single}) & If
  all weights are trained: a single prompt in 55\% to 68\% of cases (Section~\ref{sec-which}) \\
A text was trained on that is not in the log & No & If all weights are trained: a whole step always, a single response rarely (Section~\ref{sec-step}) \\
A grader sees what it should not, and the log holds its scores & No & No. The scores have to be compared with the written rule (Section~\ref{sec-errors}) \\
\bottomrule
\end{tabularx}
\end{table}

\textbf{The cost of a pass.} One pass over the 636 responses of ten steps took four minutes on one rented graphics card. These responses are short, 781 tokens on average. A response of Repair-32B has 17,000 tokens, with its prompt and
everything that its tools returned; there, 120 responses took 14 minutes. A sample is enough: the 64 responses of one step show whether its rewards went to the wrong responses. While the model is still being trained, the
probabilities can come from the forward pass of the trainer or from the inference server of the run, which holds the new weights after every update anyway. The best witness is the next checkpoint, so a developer who runs the
check after every checkpoint gets the most from it.

An auditor who does not trust the logged probabilities can let an earlier checkpoint take their place and compare the plain change, which orders 96\% of the pairs of Coding-32B at the last checkpoint. Of the log, only the texts
and the rewards are then used. The text cannot be replaced. Where it is lost, as in step 50 of Figure~\ref{fig-lost}, there is nothing to ask, and only the weights are left.

\textbf{With gradients one also sees small rewards and single prompts.} With the exact gradient of every response, the change between two checkpoints can be taken apart into the pushes of the single responses, as in Eq.~\eqref{eq-linear}. For the
order of two responses there is little left to gain: all 1,131 pairs of a ten-step stretch come out right. The gain is elsewhere. First, small rewards. We calculated this on the 636 responses of these ten steps: if every
response with a certain word, named in advance, had secretly been paid more or less than the log says, nine of ten audits with gradients would notice it down to 0.04 of a solved task. One pass needs a quarter of a solved task,
about six times as much. Second, single prompts in runs with LoRA. There the weights alone cannot say whether a prompt was trained on. One pass finds most of them at the next checkpoint, 49 of 57 in this run at one false alarm
in 100. The trainer of this run has published the gradients of all its responses in compressed form, and with them it was 167 of 172. All this takes checkpoints from before and after, and a gradient for every response in between (Appendix~\ref{app-gradients}).

\section{Where public logs and training differ}\label{sec-gaps}

The second Tests-32B run was started again from the checkpoint of step 160. Its log keeps the entries of both attempts, but the model learned only from the second. A study that relies on this log counts responses that taught the model nothing.

While reading these runs we came across eight such differences between a log and the training that it describes, the lost file of step 50 among them (Table~\ref{tab-gaps}, Section~\ref{sec-step}). Four of them, the restart included, showed in the
weights first. None suggests an intention to mislead. The first in the table, for example, is probably no mistake at all but simply how the run was meant to work: training on successes only is a published method
\citep{tajwar2026maxrl}, and dropping prompts that the model already solves is common practice. But someone who studies the second Repair-30B run from its log alone would believe that the model had learned from its failures, too, and
from all prompts. It did neither (Section~\ref{sec-who}). Teams that train RL models can also run these same checks on their own runs, to catch a filter, a dropped truncation or a sampler-trainer mismatch that would otherwise go unnoticed.

\begin{table}[htbp]
\centering
\footnotesize
\setlength{\tabcolsep}{4.5pt}
\caption{\textbf{Differences between public logs and the training they describe.}}
\label{tab-gaps}
\vspace{2pt}
\begin{tabularx}{\linewidth}{LLLL}
\toprule
\textbf{Difference between the log and the training} & \textbf{Run} & \textbf{First seen in} & \textbf{Confirmed by} \\
\midrule
Only successes were trained on, and only for prompts with at most five successes among eight & Repair-30B, second run & the weights & 2,042 of 2,042 rows moved for responses that this rule admits, 0 of 19,152 for the others (Section~\ref{sec-who}) \\
The trained reward follows another rule than the logged score: responses at the token limit were left out or set to $-1$, or long responses lost up to a full reward & Contest-27B, 54 of 72 runs & the weights & the trainer's own curves \\
After a restart, the log keeps the entries of the abandoned attempt, and all later ones are eight steps late & Tests-32B, second run & the weights & the trainer's state file, one pass of the model \\
All tokens are marked as trainable; about a fifth were trained on & Repair-32B & the weights & the trainer's batch files (Section~\ref{sec-blind}) \\
The log of step 50 is missing (Figure~\ref{fig-lost}) & Repair-30B, first run & the list of files & the weights (Section~\ref{sec-step}) \\
Responses were written by one network and the gradients taken in another: the trainer stretched the token positions in all 64 layers, the sampler in 16 & Tests-32B & the trainer's own log & running the model both ways \\
The sampler left out unlikely tokens; the logged probabilities do not take this into account, and we found no mention of it & Repair-32B & the log itself & 87 rare draws where the log predicts 513 (Section~\ref{sec-members}) \\
The field \texttt{reward} sums nine scores, of which two were trained on & Tests-32B & the trainer's state file & the data card, and the share of prompts with equal rewards in all 390 steps \\
\bottomrule
\end{tabularx}
\end{table}

\textbf{A score that is not the reward.} In 54 of the 72 Contest-27B runs, the trained reward differs from the logged score. (Three more follow another rule, but it changed none of their scores in the steps that we read.) Run B of
Figure~\ref{fig-wrong} is one of them: its log gives a zero to a response that was cut off at the token limit, and its trainer left such responses out. The weights raised the suspicion. In a first set of 48 runs, the logged scores of 26
fitted them badly, and these turned out to be the 26 runs that had left responses at the token limit out of the training. The proof came from the trainer itself, which also publishes the largest, the smallest and the mean
advantage of every step. By these curves the trained reward departs from the logged score in 35 of the 48 runs and in 19 of the 24 others. Nine of the 35 trained on responses at the limit with a reward of $-1$, which changes too
little for the weights to show it.

Before we opened the curves of the second set, we tested the method on 23 of its runs. A program that had only logs and adapters matched all 23 logs to the right weights, and for the seven runs with a shorter token limit it
stated correctly whether responses at the limit had been trained on. But most of this could be guessed: someone who knows the first 48 runs and sees only the logs names the right rule for 21 of the 23.

\textbf{Two networks for one model.} In the two Tests-32B runs, one network wrote the responses and another one computed what to learn from them. Both had the same weights, but the sampler stretched the token positions in 16 of the 64
layers, as the model was built, and the trainer in all 64. The trainer's own log gave it away. It notes how far the trainer's probability for a token lies from the one that the sampler gave (\nolinkurl{sampling_logp_difference} in the
library TRL): 0.23 on average in the step after checkpoint 100 of the first run (in natural logarithms), and never less than 0.12 in any step of either run. In Coding-32B, which starts from the same model, the trainers of the
two runs whose logs we read logged 0.014 and 0.025 at the same place, and at most 0.04 in any step.

We ran the model both ways. With token positions as the model was built, we get back the probabilities of the sampler to within 0.014. With positions stretched in all layers the distance is 0.224, where the trainer logged 0.227,
and we also get back the entropy that it logged. The second run shows the same after checkpoint 140: 0.012 with positions as built, 0.185 with stretched ones, 0.189 in the trainer's log. These models learned from gradients of a
network that nobody sampled from. The cause is very probably a fault in the library \texttt{transformers}: its published versions 5.0 to 5.12 apply the scaling of the rotary positions to all layers of this model, version 5.13 of July
2026 only to the 16 layers with full attention \citep{transformers2026rope}. Apollo Research, whose runs repeat this training and reach a different result about a penalty, wrote that it ``has not been established'' whether the earlier
runs were affected \citep[app. F]{vanderweij2026rl}. The two that we read were affected. We do not know what this did to the results of the earlier runs.

\textbf{Entries that never reached the model.} The entries of the abandoned attempt in the second Tests-32B run left no trace in the published weights, and the raw log gives every later entry a number that is nine too high. (The table
on the data card lacks one of these entries, hence the eight steps of Table~\ref{tab-gaps}.) The weights had shown this. We then asked the model, by a rule fixed beforehand for the plain change. By the log, the next checkpoint, that of
step 170, had been trained on the abandoned attempt three to ten updates before. It orders 51\% of the 1,127 pairs, no better than a coin (95\% interval 46\% to 56\%; 53\% by the lift). The entries that the log dates after this
checkpoint, 170 to 178, are in the right order in 79\% of 1,143 pairs by either number (73\% to 84\%): it had been trained on them already. Even the finished model, more than 200 updates later, still tells the two apart (49\% and 71\% by the lift).

\section{What an audit needs}\label{sec-needs}

The published log of Repair-32B lacks the rewards, that of Mixed-120B the sampling probabilities, and that of the first Repair-30B run a whole step. So far we made do with what public runs happened to keep. A run that is meant
to be checked later should keep a few things on purpose, among them the probability with which every token was drawn and a small summary of the weights (Table~\ref{tab-keep}).

\subsection{The distance between checkpoints}\label{sec-distance}

For an auditor, a checkpoint after every step would be best, but developers do not save that often. In 38 published reinforcement-learning settings for models of 27B and more, the median distance between checkpoints is 5,120
training responses (Appendix~\ref{app-spacing}). What can be read at such distances depends on the question.

\textbf{How was this response rewarded?} An auditor who can run the model can ask it. The next checkpoint answers best, with 84\% to 100\% of the pairs in the right order, and after 200 to 300 updates it was still 69\% to 88\% (Section~\ref{sec-run}).
In the runs of Section~\ref{sec-run}, the median distance of 5,120 responses is 20 to 80 updates.

\begin{figure}[htbp]
  \papergraphhead{Beyond 1,280 or 25,600 responses, the text becomes the better guide}{How often the weights name the better-rewarded of two responses, the further apart the checkpoints lie}
  \includegraphics[width=\linewidth]{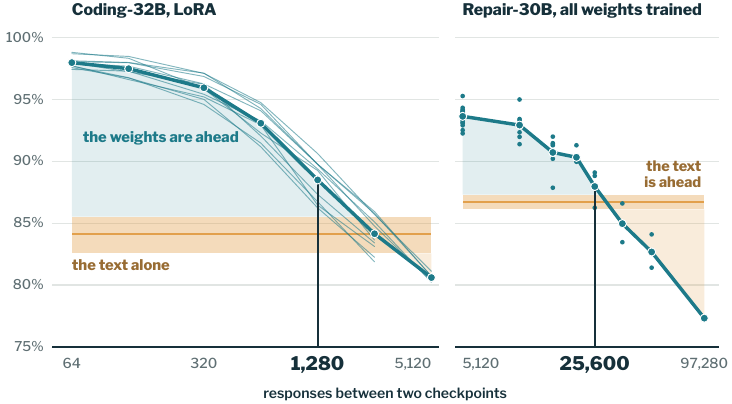}
  \caption{Two Coding-32B runs and the first Repair-30B run. The direction for Coding-32B comes from the rewards of its sister run, hence 98\% at 64 responses and not the 96\% of Figure~\ref{fig-across}. Thin lines: five starting points for each run;
  at 5,120 responses only one Coding-32B run could be read. Dots: single stretches between two checkpoints. Bands: 95\% intervals of the text. With LoRA it depends on the run: one of the Tests-32B runs is behind the text at 640
  (Figure~\ref{fig-across}).}
  \label{fig-reach}
\end{figure}

\begin{figure}[htbp]
  \papergraphhead{Eleven of 35 published settings save often enough}{Rows are published settings, ticks the places where a checkpoint is due. What counts is where a row begins}
  \includegraphics[width=\linewidth]{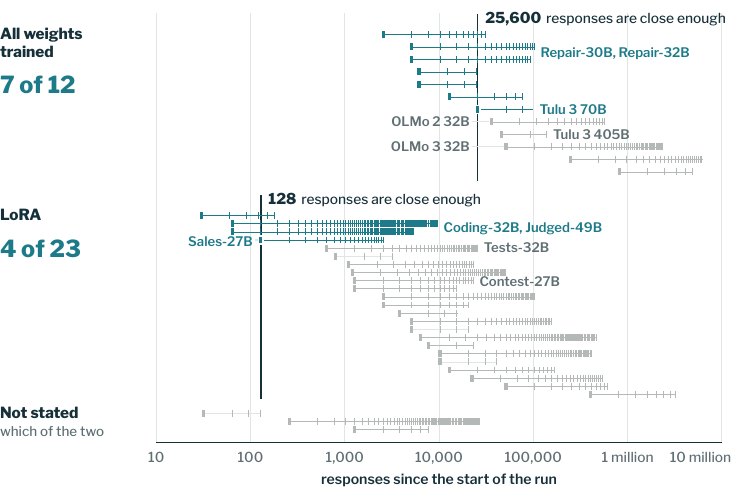}
  \caption{Often enough: at a distance at which the weights alone beat or equal the text in every run that we read, the second Repair-30B run aside (Section~\ref{sec-text}). For all weights this rests on one run. The ticks follow from the stated
  distance; we did not count the files, and ticks that would touch are left out. Three settings do not say whether they train all weights. Four do not state the length of the run; there we drew four checkpoints on a pale line.
  Appendix~\ref{app-spacing} lists all 38.}
  \label{fig-spacing}
\end{figure}

The weights alone have a harder task. Two checkpoints show only the sum of what all responses in between did, and the more there are, the harder it is to tell them apart. If all weights are trained, about 25,600 responses can
lie between them before the text alone becomes the better guide (Figure~\ref{fig-reach}). We know this from one run only, the first Repair-30B run, by skipping checkpoints. The guess from the text is right in 86.7\% of pairs at any distance;
the weights fall from 93.6\% at 5,120 responses to 88\% at 25,600 and 82.7\% at 51,200. These are averages: of the three stretches of 25,600 responses, the text is ahead in the one that holds the lost step and the restart. If other
runs behave alike, 7 of 12 published settings that train all weights save often enough (Figure~\ref{fig-spacing}). The second Repair-30B run is an exception. There the weights are behind at 5,120 already, because its trainer dropped part of
the prompts (Section~\ref{sec-text}).

With LoRA, a checkpoint after nearly every step was enough in every run that we read: the weights were ahead of the text, or level with it in one Sales-27B run. In 4 of 23 published settings checkpoints are saved so often.
Further apart it depends on the run: Coding-32B stays ahead up to 1,280 responses, the second Tests-32B run is behind at 640.

\textbf{What was rewarded over the whole run?} For this the start model and the final model can be enough. The test of Section~\ref{sec-twins} used no others. In the exam it exposed 194 of 200 false logs in this way, with 330,240 responses in
between and a LoRA that covers the output matrix (Section~\ref{sec-exam}). In two runs whose LoRA leaves this matrix alone, it exposed 200 of 200 after 97 steps and 146 after 390; keeping one midpoint checkpoint at step 200 in a follow-up check lifted the 390-step run to 197 of 200, and from 23 to 38 of 40 when calibrated from the false log alone (Appendix~\ref{app-late}). In the first Repair-30B run, two checkpoints 190
steps and 97,280 responses apart still show the logged reward at 26 standard errors in one implementation of the test and at 30 in another, where about 5 are needed to notice a hidden one (Section~\ref{sec-tests}). In the penalized
Judged-49B run, two checkpoints 86 updates apart still show that there was a penalty, and its size within a factor of two. In 39 of 48 Contest-27B runs, the first and the last checkpoint pick the right one of four given reward
rules, where guessing gives 12. Whether a group of responses was left out they do not show reliably: they said so of 6 of 13 runs in which nothing had been left out.

\subsection{Knowing the limits in advance}\label{sec-prediction}

Before we opened Math-32B, we committed a forecast of how sharply it could be read. Over the whole run, the logged reward would stand out by 37 standard errors, with an 80\% range of 18 to 60. We measured 37.5. The forecast
rested on the file list, the model card and the configuration alone, and the run was an unfavorable one, with LoRA, no token probabilities and 25,600 responses between checkpoints. All six quantities that could be tested fell
inside their 80\% ranges; if response length and truncation are taken into account, one falls just below (Appendix~\ref{app-prediction}). For the final exam we sealed 20 forecasts, each with a range that should hold in four of five cases. Of
these, 15 came true, two of them only if stretches of equal length are taken together; 16 would be expected (Appendix~\ref{app-exam}).

The smallest hidden reward that a run would show can also be known before anybody looks for one. By Eq.~\eqref{eq-limit} it follows from how clearly the logged reward stands out and how much the suspected property varies. Of 60 limits
measured in runs that were not used to fix its constant, 85\% lie within a factor of 1.3 of the formula.

\subsection{What to keep, and what to ask for}\label{sec-keep}

The weights of a 32B model take about 65 GB, a lot to keep for an audit that may never come. To read rewards and to notice a gap, an audit needs little of this. For each of the roughly 152,000 tokens that the model knows, two
answers are enough: whether training moved its row for reading, and whether its row for writing went up or down. That is two bits per token, and together they fit into 38 kB per checkpoint. For all 20 checkpoints of the first
Repair-30B run it would be less than a megabyte. The file counts words and not weights, so it hardly grows with the model: Kimi K2 has a trillion weights and knows 163,840 tokens, which makes 41 kB \citep{kimi2025k2}.

So little can be enough. In the game of Section~\ref{sec-game}, the auditor who had only such a summary caught 18 of the 22 falsified logs, about as many as the two with the checkpoints (19 and 18). We repeated two of our tests afterwards
with a single bit per token, one file for the whole run: did its row for writing go up or down between the first and the last model? (The length of the movement, which the bit hides, is replaced by the one that the log lets
one expect.) Of the 48 claims about the four 30B models of Section~\ref{sec-onelog}, 47 were judged rightly from 19 kB per model, and in our 8B math full fine-tuning suite across AdamW, Hybrid Muon, averaged checkpoints and PPO, 19 kB one-bit digests judged all 120 of 120 claims rightly (Section~\ref{sec-stacks}). In the run of the final exam, 25 kB exposed 193 of the 200 falsified logs, 175 with half of the entries changed
and 92 with a quarter, against 194, 176 and 112 with the full weights, with 11 false alarms in 3,324 questions. With one bit per word instead of the full numbers, our released program still orders 94.0\% of the 42,008 pairs of
the first Repair-30B run, against 95.7\%. (Some constants of this program were chosen on ten steps of the run with the rewards in view, Appendix~\ref{app-implementation}; the 93.6\% of Section~\ref{sec-across} come from an earlier one, for which no reward
was used.) This is possible because most of the information is in few numbers. In a Coding-32B run, the \emph{signs} of 5,120 numbers per step (640 bytes) rank 97.4\% of pairs correctly, against 97.7\% for the full matrices.

An audit also needs the text, and there one item is easily overlooked: the probability at which each token was sampled. The trainer computes it in any case but often does not write it to disk. A token that the model was certain
of leaves no trace, and only the probabilities show which tokens these are. If all tokens are counted alike instead, accuracy in the first Repair-30B run falls from 95.7\% to 76.5\%, below our best guess from the text, and in one
Coding-32B run from 98\% to 95\% (Appendix~\ref{app-implementation}). A guess of these probabilities from the texts themselves gives part of it back, up to 88\% in the Repair-30B run (Appendix~\ref{app-exam}).

So an audit of this kind costs a developer little if it is planned, and is much weaker if it is not. Table~\ref{tab-keep} lists what to keep besides the text while a model is being trained.

\begin{table}[htbp]
\centering
\footnotesize
\setlength{\tabcolsep}{4.5pt}
\caption{\textbf{What a developer should keep, besides the text, to make a run auditable.}}
\label{tab-keep}
\vspace{2pt}
\begin{tabularx}{\linewidth}{LLL}
\toprule
\textbf{When} & \textbf{Keep} & \textbf{Size} \\
\midrule
For every response, when it is generated, even if it is thrown away later & A hash of the prompt, the response and the probabilities of its tokens, deposited outside the developer's control & 32 bytes \\
For each of its tokens, in the log & The token id, the probability with which it was really drawn (after temperature and cut-offs), and the loss mask & three numbers \\
For the response, in the log & The step in which it was written and the one in which it was trained on, every score with the grader that gave it and the text that this grader was shown, and the advantage that entered the loss & -- \\
Once, and whenever it changes & The reward rule in writing, the temperature and the cut-offs of the sampler, the optimizer, the number of updates in a step, and how the loss is averaged & one page \\
At every checkpoint & A hash of the whole checkpoint, deposited outside the developer's control & 32 bytes \\
At every checkpoint, if all weights are trained & One bit per vocabulary token for the input embedding (did the row receive an update?) and one for the output matrix (did it move up or down along the reading direction $u$ of
  Eq.~\eqref{eq-linear}, which the first two checkpoints give?) & 38 kB \\
At every checkpoint, to be able to date a missing step & The input embedding and the output matrix themselves & 1.2 GB of 61 GB, for 30B \\
At every step, with LoRA & The change of one late matrix, with the momentum of the previous step removed. Once the reading direction is known, the signs along it are enough & 0.3 MB, then 640 bytes \\
\bottomrule
\end{tabularx}
\end{table}

\textbf{Against forgery.} Someone who holds the weights and writes the log afterwards can choose or edit texts until they fit. Hashes prevent this, but only if they leave the developer's hands when the responses are generated, for
example by being published or deposited with a third party. From then on no text and no probability can be exchanged, added or dropped without a trace. The hashes reveal nothing about the texts if a random salt goes into them. The small files on
the weights come from the developer, too, and should be checked against a stored checkpoint.

\textbf{For an outside auditor.} The weights can stay with the developer. With the text, or only the weighted token counts $c_{i v}$, and the files of Table~\ref{tab-keep}, an auditor can check which responses were trained on, whether the claimed
rewards fit, whether a text is missing, and whether a suspected property was rewarded. An outside review can come close to this already. For its report on Anthropic's models, METR could search ``nearly all training data that
influenced relevant models except for pretraining data''. It had no direct access to the weights and ``did not prioritize requesting this access'' \citep{metr2026review}. For a check of rewards it would not have needed it: next to those
data, the small files of Table~\ref{tab-keep} would do, compared on site with one stored checkpoint. The weights, the most closely guarded thing that a developer has, never leave the house.

A regulator or a customer who wants such a check to be possible can ask a developer to do five things:

\begin{itemize}[leftmargin=1.6em, itemsep=2.5pt, topsep=4pt]
\item deposit hashes of all training responses and of every checkpoint while the model is being trained,
\item keep the files of Table~\ref{tab-keep},
\item write down the reward rule against which the run is to be checked, for example that the grader sees only the final answer,
\item state the facts of Section~\ref{sec-auditor}: which weights were trained, how scores become advantages, how many updates a step contains, and which optimizer was used,
\item show that the last checkpoint is the model in use.
\end{itemize}

\textbf{Effort.} For Repair-32B, with 18 stretches and 101,076 responses, the whole reading took under three hours on one CPU machine: 18 minutes to fetch the two matrices out of all checkpoints by range requests, 39 minutes to read
the 45 GB log, and 80 to 275 seconds to solve each stretch.

\section{What an audit can and cannot say}\label{sec-limits}

Some false logs describe the same training as the true one, and no method can tell them apart. Take once more the two responses of Section~\ref{sec-idea}, with $+1$ and $-1$ in the log, and let the grader secretly add a point to both. Now
the log is wrong, because the rewards were 2 and 0. But the usual trainer compares each response only with the average of its prompt, which has risen from 0 to 1. The pushes are $+1$ and $-1$ as before, the weights come out the
same, and nothing in them shows the extra point.

\textbf{An audit can refute a log, not prove it.} A log that fits the weights may still be false where the difference leaves no trace, like the extra point above, or drowns in noise, like a small reward on a rare property. Different
data can, in principle, lead to practically the same weights, a known limit of any such test \citep{thudi2022necessity}. What an auditor can report is that no contradiction was found, and how large an unlogged reward would have had to
be to show. Table~\ref{tab-scope} lists seven statements that a developer might make about a training run. The weights can contradict the first five. They cannot contradict the sixth, that nothing else was rewarded; there a search only
names suspects. The seventh, that no grader saw the reasoning, they can contradict only in part.

\textbf{A small group of prompts can hide a reward.} In the exam the audit missed more than half of the hidden rewards that were worth half a solved task (Section~\ref{sec-exam}). With logged sampling probabilities and close checkpoints it finds
nine of ten of them, but only once they touch 1\% to 3\% of the training and their prompts fill at least half of a group that the audit compares (Section~\ref{sec-injection}).

\textbf{Three public reinforcement-learning runs train all weights.} They all repair software, and they come from two groups. The other seven public groups trained with LoRA (Appendix~\ref{app-statistics}). Our own 8B full fine-tuning runs add math reasoning and advice tasks (Section~\ref{sec-stacks}, Section~\ref{sec-semantic}).

\textbf{Only one public run mixed its tasks.} Large developers mix many tasks, graders and reward rules in one run. Among our public runs only Mixed-120B does so, with eight kinds of tasks in its last 150 steps. There the weights read rewards and
exposed false logs just as well as in the rest of the run (Section~\ref{sec-exam}). But nine tenths of its pairs come from programming, and all eight kinds pay about 5 points for a success and take 5 for a failure. Whether rewards on
different scales can be read side by side is untested.

\textbf{It can be deceived on purpose.} Text and checkpoints come from the developer. Hashes deposited when the responses are generated keep the text from being fitted to the weights afterwards (Section~\ref{sec-keep}). They do not keep the weights
from being touched up. Noise is a poor disguise: it has to be three to four times as large as a step's own change to halve the strength of the reading. Someone who knows this method and holds the weights can do better and
subtract the trace of a hidden reward. In a Coding-32B run, a simple subtraction hid 59 of 60 false logs from the step-by-step audit. When checkpoints further apart were compared, 55 of the 60 showed again. The most careful
subtraction that we could build hid 31 of them; the other 29 still showed (Appendix~\ref{app-twins}). Hashes of the checkpoints, deposited when they are saved, stop whoever finds an accident afterwards and wants to hide it. A developer who plans ahead can
do without any subtraction: train a second model on the false log and hand in its checkpoints, which agree with it. So an auditor also has to make sure that the last checkpoint is the model in use.

\textbf{How far an alarm can be trusted depends on the test.} The rule behind a missing step held in 5.1 million checks. A single response that the model was not trained on reaches the mark of 100 at most once in 100 cases. This is proven,
provided that the log holds the probabilities from which the sampler drew (Section~\ref{sec-members}). Questions about a named word raised 73 false alarms in 16,620.

The two searches give a reason to look and not a verdict. The one without a suspicion accused a correct log in four of seven tries, with thresholds fixed in advance (Appendix~\ref{app-search}). Splitting a run in half cuts those false alarms
to 0\% to 3\% where our linear model fits, while still firing in 144 of 200 splits on multi-turn Sales-27B where it does not. In our blind 12-model study, pairing weight residuals with a separate language model found three of six
large hidden behavioral rules with zero alarms across six clean runs, though six clean models leave room for a false-alarm rate up to 39\% and smaller hidden rules remain to be tested (Section~\ref{sec-semantic}). The search through groups of prompts lets 1\% of
correct logs raise an alarm if the groups are drawn at random. Real groups, such as the repositories of a software task, are not random. With them the audit accuses at most 2.5\% of correct logs in the first Repair-30B run,
Sales-27B and Coding-32B. In Repair-32B it accuses up to 60\%, because it underestimates the rewards of short responses there. In Contest-27B, where single tasks are the groups, every audit of its 13 correct logs taken together
raised an alarm. A correction that we had fixed in advance cured Repair-32B but made the audit useless in Repair-30B. A second one, found afterwards, scales the log by response length and brings the false alarms in Repair-32B
down to 3\% or less (up to 3.5\% with another draw of the groups). On the new run of the final exam it removed the one false alarm that appeared (Section~\ref{sec-exam}). It does not cure Contest-27B (Appendix~\ref{app-alarms}).

\textbf{Optimizers and untested set-ups.} All public runs use an optimizer of the Adam family, several responses per prompt, and at most 768 responses per step (our own runs go up to 1,024). The equations assume that the responses were written by nearly the same
model that is trained on them, and that no other part of the loss is large, such as a strong pull toward the start model. Our 8B math runs tested Hybrid Muon, averaged checkpoints and PPO with a KL penalty, where the reading
held, and Pure Muon applied directly to the output matrix, where orthogonalized updates flattened the singular values and dropped linear accuracy to 15 of 24 (Section~\ref{sec-stacks}). Muon is usually combined with an optimizer of the Adam
family, to which it leaves the input embedding and the output matrix \citep{liu2025muon}, as in the pretraining of DeepSeek-V4 and Trinity Large \citep{deepseek2026v4,arcee2026trinity}; GLM-4.5 keeps only the input embedding away from Muon
\citep{zai2025glm45}. We have not tested 8-bit optimizers, multi-scale reward mixtures, or runs with a single response per prompt. If input and output embeddings are tied, rewards can still be read, but not which responses were trained on.

\textbf{Running the model has limits of its own.} We tried the pass on seven runs from five groups. It works best at the next checkpoint. The test of single responses needs the probabilities with which the tokens were really drawn, and
three of the seven logs do not hold them. Pairs were put in order without them as well: 60 of 60, 35 of 37 and 21 of 25 in these three runs. Our number, the lift, was chosen after most of the passes had been made (Section~\ref{sec-run}).

\textbf{No other group has repeated the work yet.} The analyses were programmed and carried out by language-model agents under our direction. In the blind tests nothing but their instructions kept these agents from the answers; the
record of their commands shows that they opened none. Some of the independent checks were written by agents that had read the report they were checking (Appendix~\ref{app-statistics}).

\textbf{The same reading works for anybody.} A developer who publishes checkpoints together with the generated text has, with full fine-tuning or closely spaced LoRA checkpoints, published the rewards as well, intended or not.

\section{Related work}\label{sec-related}

\textbf{Checking statements about a training run against its weights.} Weights have served as evidence about pretraining and supervised fine-tuning. A row of the input embedding receives a gradient only when its token is read
\citep{press2017using}, so rows that did not move, or only shrank by weight decay, point to tokens that a model rarely or never saw \citep{land2024fishing,liu2026nearzero}. Such rows have been used to list the tokens in a model's training
data from its start and end weights \citep{chaudhuri2026thread,li2026forensics}, to rebuild texts that a model was made to forget \citep{zhang2026trace}, to recover the learning-rate schedule of supervised fine-tunes and the step in which a
document was used \citep{li2026forensics}, to test whether two models saw their data in the same order \citep[app. A.4.1]{tang2026tracing}, and to check documented weight decays and learning-rate schedules \citep{chamalet2026checking}. The last two
found published statements that the weights contradict. These works ask what a model was shown and with which schedule. We ask what it was \emph{rewarded for}: which responses of its own it was trained on, with what sign and size,
and on which tokens. This is what a reinforcement-learning log states. Zhong and Raghunathan also need no training data: the main directions of the weight change show them which behaviors a fine-tune has learned, though not when
or for which reward \citep{zhong2025watch}. The nearest work asks for one answer per run: for three models of 1 to 1.5B parameters, Sikora finds that the final weight change points closer to the first training step computed with the
true rewards than to at least 99\% of the steps computed with shuffled rewards; on a second task this holds for one of the two models tested \citep[sec. 7, app. E.2 and F.2]{sikora2026separating}. Apollo Research computed a gradient for
every single response of the Coding-32B runs and goes from known rewards forward to behavior: it predicts how the rate of a behavior changes from step to step \citep{vanderweij2026rl}. We go backward, from the weights to the reward of
each response. To our knowledge, no earlier work does this for a language model.

\textbf{Reading training signals from updates.} In federated learning, the gradient of the last layer reveals the label of a single example \citep[sec. 2.1]{zhao2020idlg}, and the update of that layer reveals the labels of a whole batch
\citep{dang2021revealing,chen2024labels}. For models of up to 8B parameters, even the text of a batch has been rebuilt from its averaged gradient \citep{li2026somp}. The reward function of a small reinforcement learner can be recovered
from its successive parameters and its trajectories, if it is linear in known features \citep[sec. 4]{ramponi2020logel}, and the return of a single sample from its policy gradient \citep[sec. IV-D]{li2023privacy}. From the weights before
and after one training step on a single token, Marek recovered the gradient of a reinforcement-learning loss that a training service had not disclosed, and identified the loss \citep{marek2026stable}. Some privacy audits match
planted examples against updates \citep[sec. 6]{steinke2023auditing}; another, which only compared the losses of finished models on a planted example, uncovered a bug in training code \citep{tramer2022debugging}. We bring this line of work
to language models of 27B to 120B parameters and to updates that mix thousands of responses, and we use it to check what a developer says about rewards. Another line infers what a language model was rewarded for from its
behavior \citep{joselowitz2024inverse,beigi2026ir3}, or puts a known reward into words \citep{chen2026discovering}. Both require running the model.

\textbf{Rewards in the log-ratio.} The ratio of a response's probabilities under a tuned model and its reference carries the reward, which follows from the training objective \citep{rafailov2023dpo}; Cai et al. describe this as the general
way back from a parameter update to a reward model \citep{cai2024transformations}. It has been used to judge new responses of agents \citep{oh2026progress} and, after fitting a reward model to it, to look for reward hacking \citep{beigi2026ir3}.
The probabilities under two versions of a model also give away which texts an update used \citep{zanella2020updates}. After direct preference optimization they give away the preference pairs, while after reinforcement learning with
PPO and GRPO such tests stayed close to chance \citep{feng2025premia,rossi2026benchmarking}. But these last tests had only the preference data, not the responses that the model itself had written. For single tokens the direction
says little: in one step of GRPO, nearly half of them move against the sign of their response's advantage \citep{cheng2026cancellation}.

\textbf{Was this text trained on?} Zhang et al. argue that tests for membership give no reliable evidence, ``because it is impossible to bound the attack's false positive rate''; the exception that they name is data drawn at random
\citep{zhang2025cannot}. Tests with a known rate of false alarms take their chance from the order of the training data \citep{oren2024proving,kuditipudi2025blackbox}, from planted examples \citep{steinke2023auditing} or from random strings that
happen to be in the corpus \citep{rossi2026natural}. Ours takes it from the sampler, so nothing has to be planted, and every logged response can be tested (Section~\ref{sec-members}). Work on membership after reinforcement learning asks whether a
\emph{prompt} was used \citep{liu2025diba,tao2026detecting,mahrooghi2026scar}. It has to do without the response, because ``there is no known response whose likelihood can be directly evaluated'' \citep{mahrooghi2026scar}, and separates trained
from other prompts with an area of 0.71 to 0.84 \citep{liu2025diba}. An auditor who holds the log has the response and the probability with which it was drawn. Benchmarks for pretraining often use later data, which a checkpoint cannot
know \citep{kim2026detecting,wang2026checkmiabench}.

\textbf{Verifying training.} Proof-of-learning has the prover store checkpoints and lets a verifier repeat some of the steps \citep{jia2021proof}; such proofs can be spoofed \citep{fang2022broken}. Later proposals, too, repeat only a sample of the
steps or only the last layers; most of them cut the cost, and several test the records for tampering \citep{shavit2023chinchilla,choi2023tools,seddik2025pots,su2026ovig,nguyen2026scicheck,xia2026replayaudit,liu2026witnesses}. The
protocol closest in aim is meant to show which data a model was trained on, but ``does not apply to online or reinforcement learning'' \citep[sec. 7]{choi2023tools}, a gap that a survey of open problems repeats
\citep[sec. 5.1.1]{reuel2025open}. Our audit fills part of it. It repeats nothing and needs no training code, and it complements commitments made during training rather than replacing them.

\textbf{Audit games.} Marks et al. let teams search blind for a model's hidden objective \citep{marks2025auditing}. Later work lets language models play the auditor \citep{bricken2025automating}, varies the hidden behavior or adds harmless cases
\citep{sheshadri2026auditbench,taylor2025sandbagging,bulut2026onepage}. These works ask what a model does. We ask whether the record of its training is true. Shenoy et al. come closest to that: their auditors, people and language
models, search the records of research projects for sabotage \citep{shenoy2026sabotage}. For putting text differences into words, we build on D5 \citep{zhong2023d5}, pairing it with weight residuals so that it reads training gradients
instead of later changes in writing style.

\section{Conclusion}

The file of step 50 is still missing (Figure~\ref{fig-lost}). What we know about it, its date and some of what the model read in it, we know from the model.

The saved copies of a model, its checkpoints, show how its responses were rewarded, once they are read with the text that it generated between them. If all weights were trained, they also show which responses it learned from.
They even give back the date and part of the content of a lost step, provided that a step holds several updates. We read models of 27B to 120B parameters in this way, without running them, and saw the same check hold across
full fine-tuning, Hybrid Muon, averaged checkpoints and PPO, and find strong hidden behavioral rules in plain English when paired with a separate language model. If the model can be run, one pass over its responses checks the
rewards of a step. The next checkpoint does this best, and the trace fades over the following hundreds of updates.

Where no record of the rewards was kept and the checkpoints lie close enough, the weights can supply it. Where there is one, it can be checked: a log that leaves out a penalty, claims one that nobody applied, omits a filter or
misstates the rewards of many responses can be contradicted by the model it describes. Teams training RL models can also run the same checks on their own runs to catch silent trainer bugs before they go unnoticed. A log that
passes is not proven.

Whether this is possible for a given model is decided while it is being trained. To read rewards and to notice a gap, the text and a few small files are enough, but they have to be kept at the time.

\subsection*{Ethics and disclosure}

The programs, the numbers behind every claim, the sealed answers with their checksums and the revisions of all runs are at \href{https://github.com/ely2ba/rl-can-be-unscrambled}{github.com/ely2ba/rl-can-be-unscrambled}, with
our own training logs. For the runs whose licence or owner allows it, the large working files are public at
\href{https://huggingface.co/datasets/Ely2ba/rl-can-be-unscrambled}{huggingface.co/datasets/Ely2ba/rl-can-be-unscrambled}.

We used public files, and we trained 37 models of our own: eleven 30B adapters, thirteen 8B math runs and thirteen 8B online advice runs (Section~\ref{sec-onelog}, Section~\ref{sec-stacks}, Section~\ref{sec-semantic}). Apart from these, we ran models only for Section~\ref{sec-run}, for two rows of Table~\ref{tab-gaps} and for one control (Appendix~\ref{app-mask}); every other result comes from
the stored weights and the published texts, logs and verdicts. The differences in Table~\ref{tab-gaps} are gaps in documentation; we wrote to the owners of these runs on 26 December 2026 and will add their answers in a later version.
Some of the published responses contain texts of real people, which we neither reproduce nor pass on. The method can also be used to recover rewards that a developer did not mean to publish. We think that developers should
know this before they release checkpoints together with training text.

\textbf{Who did what.} The author directed this research from the first idea to the last draft and managed two language models in it, Claude (Anthropic; Opus 5.5 and 5.6) and Gemini (Google; Neon).

\emph{Idea.} The research question is the author's. The author set the direction of the search, chose the literature to be examined, weighed what the models brought back, and narrowed it down to one claim: that the weights of a
model hold a second record of its training, which can be read when the log is missing or wrong.

\emph{Experiments.} The author decided what to run, what to repeat and what to drop, and set the models, the scale and the budget, with Gemini as a co-lead that reviewed plans and results. The author followed the experiments as
they ran, knew what each program computes and what it is for, and used questions to both models to test the reasoning and to change its course.

\emph{Writing.} The author decided what the paper claims and in which order, what the abstract has to say, which results stand in front and which in the appendix, and how text and graphs address the reader. Claude helped draft the
text and channeled the author's thoughts, and the way the author wanted to convey the results, into words.

\emph{The models.} Agents of Claude wrote the core programs, ran the public-run and 30B experiments and the independent checks, prepared, carried out and scored the first blind tests, and drew the figures. Gemini reviewed the plans,
the results and the drafts, and built and ran the 8B full fine-tuning, Pure Muon, two-window LoRA, split-half and 12-model blind semantic-discovery experiments and verification suite. The author takes full responsibility for every
claim and every error in this paper.

\bibliographystyle{unsrtnat}
\bibliography{refs}

\clearpage
\appendix
\small
\section{The estimator in full}\label{app-method}

\subsection{Full fine-tuning: the output matrix}\label{app-output}

Let response $i$ consist of generated tokens $y_{i 1}, \dots, y_{i T_i}$ with loss mask $m_{i t} \in \{0, 1\}$, advantage $a_i$ and normalizer $n_i$: the number of its trained tokens if the trainer averages over each response, a constant if it
averages over all tokens of a batch. Only $b_i = a_i / n_i$ enters the update. For an output matrix $U \in \mathbb{R}^{V \times d}$ with final hidden states $h_{i t}$ and next-token distributions $p_{i t}$, the policy-gradient objective
$\sum_i b_i \sum_t m_{i t} \log p_{i t}(y_{i t})$ has the gradient
\begin{equation}\label{eqa-gradient}
G = \sum_i b_i \sum_t m_{i t} (e_{y_{i t}} - p_{i t}) h_{i t}^{\top} .
\end{equation}
We assume that importance ratios are near one and that no other loss term is large. The auditor does not know $h_{i t}$, and of $p_{i t}$ only the probability $p_{i t}(y_{i t})$ of the generated token, which the log may give. Two
approximations make up for this.

\textbf{One direction for all hidden states.} We project every row on one unit vector $u \in \mathbb{R}^d$ and treat $h_{i t}^{\top} u$ as a positive constant; its scatter becomes an error proportional to the signal. We take $u$ as the leading eigenvector of
$\sum_v \Delta U_v^{\top} \Delta U_v$ over the rows $\Delta U_v$ of the tokens generated in an interval between two checkpoints. This uses no reward. Its sign is chosen such that $u$ has a positive product with the mean output row of the generated
tokens, because a hidden state points toward the rows of the tokens it generates. The direction belongs to the start model. In the 30B model ($d = 2048$) the direction of steps 100 to 110 has cosine 0.93 to 0.97 with those of the
18 other intervals and was used for all; the 32B model ($d = 5120$) needs its own. The direction holds only 0.3\% to 0.8\% of the squared change of these rows. Only 3\% to 5\% of their stored numbers change at all in ten steps, and much of that
is rounding.

\textbf{Tokens that were not generated.} Row $v$ is pulled up where $v$ was generated and pushed down in proportion to $p_{i t}(v)$ everywhere else. With
\begin{equation}\label{eqa-count}
c_{i v} = \sum_{t: y_{i t} = v} m_{i t} (1 - p_{i t}(v))
\end{equation}
the first part is $b_i c_{i v}$. The second part is not in the log, but its expected size is the same, since $p(v) (1 - p(v))$ is the expectation of both. Averaged over all responses, it is therefore a multiple of $\sum_i c_{i v}$, with one
unknown coefficient $g$ for all tokens. This coefficient is near zero if the advantages of each prompt sum to zero. It is negative, and all rows sink, if only successes are rewarded. For the change between checkpoints $A$ and $B$ we obtain
\begin{equation}\label{eqa-linear}
(\Delta U u)_v = \gamma_v \sum_i \phi_i (b_i + g) c_{i v} + \epsilon_v .
\end{equation}
Only differences between advantages can thus be read, up to a common factor.

\textbf{Optimizer.} Adam divides every coordinate by the root of its second moment. We assume that this root factors into a part per column, which $u$ absorbs, and a part per row, $r_v$. We estimate $r_v^2$ from the text as the running mean of
$\sum_i c_{i v}^2$ over the updates (decay $\beta_2 = 0.999$) and set $\gamma_v = 1 / (r_v + f)$ with a small floor $f$. Momentum delays a gradient. If response $i$ was used in update $k_i$ and the checkpoints follow updates $K_A < K_B$,
the share of its gradient that arrives between them is
\begin{equation}\label{eqa-share}
\phi_i = \beta_1^{\max(K_A - k_i + 1, 0)} - \beta_1^{K_B - k_i + 1}, \quad \beta_1 = 0.9 .
\end{equation}
Responses from the last steps before $A$ still arrive after $A$ and must be included. One logged step can hold several updates: four in both 30B runs, eight in the 32B run.

\textbf{Error and solution.} We use
\begin{equation}\label{eqa-noise}
\mathrm{Var}(\epsilon_v) = \frac{\|\Delta U_v\|^2}{d} + \tau^2 \gamma_v^2 \sum_i \phi_i^2 c_{i v}^2 ,
\end{equation}
where $\tau$ is the size of a usual $b_i$. The first term is the rounding error. A number stored with spacing $s$ changes by $0$ or $\pm s$; if its place between two stored values is random, the change is right on average and has mean
square $s$ times the size of the true change, so that $\left\|\Delta U_v\right\|^2 / d$ estimates the error of a projection. (At the start of a run all numbers lie on the grid, a change shows only after half a spacing, and the first interval is read
badly.) The second term is the error of the approximations. We then minimize
\begin{equation}\label{eqa-ridge}
\sum_v \frac{1}{\mathrm{Var}(\epsilon_v)} \Bigl[ (\Delta U u)_v - \gamma_v \sum_i \phi_i (b_i + g) c_{i v} \Bigr]^2 + \frac{1}{\tau^2} \sum_i b_i^2 .
\end{equation}
The scale $\tau$ is set from the size of the changes, not from rewards (Appendix~\ref{app-implementation}). An interval of ten steps in the first Repair-30B run gives 25,000 to 32,000 equations, one for each generated token whose row changed, for 7,400 to 8,700
responses with loss. After 100 steps 41,800 distinct tokens face 40,400 responses, and single responses are no longer overdetermined.

\subsection{LoRA: late matrices that write into the residual stream}\label{app-lora}

If the adapter covers the output matrix, as in the four Sales-27B runs, its factor $B$ has one row per token, and Eq.~\eqref{eqa-linear} holds with $A h_{i t}$ in place of $h_{i t}$. Otherwise $U$ stays fixed, and a late weight matrix with adapter $B A$
that writes into the residual stream takes over its role. The gradient of $B$ is $\sum_i b_i \sum_t m_{i t} d_{i t} (A x_{i t})^{\top}$ with the input $x_{i t}$ of the matrix. If we neglect the way through later layers, the direction $d_{i t}$ in
which the output should have moved is
\begin{equation*}
d_{i t} = U_{y_{i t}} - \sum_v p_{i t}(v) U_v = (1 - p_{i t}(y_{i t})) (U_{y_{i t}} - \tilde{U}_{i t}) ,
\end{equation*}
where $\tilde{U}_{i t}$ is the mean row of the competing tokens. We replace it by the mean row $\bar{U}$ of all tokens generated in the step; rows are multiplied by the weight of the final normalization layer. (In OLMo the
output of each matrix passes a normalization layer of its own before it enters the stream; its weight multiplies the rows of $B$.) With $v_i = \sum_t m_{i t} (1 - p_{i t}(y_{i t})) (U_{y_{i t}} - \bar{U})$ the change of $B$ in one update is
\begin{equation}\label{eqa-lora}
\Delta B \approx \sum_i v_i z_i^{\top} ,
\end{equation}
and the unknown $z_i \in \mathbb{R}^r$ is $b_i$ times the mean of $A x_{i t}$ over the response. If every update was saved, $\Delta B_s - \beta_1 \Delta B_{s-1}$ removes the momentum as long as learning rate and second moment change slowly; after a
restart of the optimizer the bias corrections are undone first. If checkpoints lie several updates apart, $v_i$ is multiplied by the share of its push that arrives between them (Eq.~\eqref{eqa-share}), divided by the size
of the gradients at that time where the trainer published it, and what is left of the momentum of the stretch before is subtracted in the same way. We damp the directions into which all responses push alike (computed from the
text, not from rewards), solve Eq.~\eqref{eqa-lora} by ridge regression, and reduce the 640 numbers per response
(20 late matrices of rank 32 in the Coding-32B runs) to one along one direction. That direction is either the one in which the responses differ most, with its sign taken from the tokens that become more frequent in later steps, or it is
learned from the claimed rewards of other steps or runs. It must not be learned from the log entries under test.

\subsection{The input embedding: a one-sided test of membership}\label{app-input}

If all weights are trained and the input embedding is not tied to the output matrix, the row of token $v$ receives a gradient only from responses with $b_i \ne  0$ in which $v$ stands before a position that carries loss. Without a gradient Adam
does not move the row, and the usual weight decay is too small to change a number that still lies on the 16-bit grid. A row that changed therefore shows that its token was in view of something that was trained on with nonzero weight. The
converse is weaker, because small updates vanish in the rounding: 496 of 8,368 rows (6\%) that belong to trained responses of the first run did not change, and none of 2,042 in the second (Figure~\ref{fig-trained}). In the first run 8 of
10,607 rows changed that should not have. All eight belong to step 50, whose log file is missing: they first moved between the checkpoints of steps 40 and 50, four of them before the logged response with their token had been
generated. Outside the reach of that step there is no exception (0 of 10,161). The rule is known \citep{press2017using,melis2019exploiting,land2024fishing} and has been used to check finished models against their published data \citep{li2026forensics,chaudhuri2026thread} and to find the step in which a supervised fine-tune used a document \citep{li2026forensics}. We apply it to
reinforcement-learning logs in three ways. Tokens that only one response, or only one prompt, had in
view tell whether it was trained on. Rows that moved although no text in the log contains their token show that the log is missing a text. And momentum dates a response: a row goes on moving after its last gradient, so the share of its changes
that lies before a checkpoint falls the closer the response was to it. Only tokens that no text held before the interval may be counted, because Adam's memory moves a row for many steps after its last gradient.

\subsection{From readings to an audit}

We use two estimators. If the checkpoints are close, we solve Eq.~\eqref{eqa-ridge} for every response and compare the reading $\hat{b}$ with the log, inside prompts. If they are far apart, there are more responses than equations, and we fit the sums
directly:
\begin{equation}\label{eqa-sum}
(\Delta U u)_v = \gamma_v \sum_i \frac{\phi_i}{n_i} (\theta_0 \tilde{a}_i + \theta_1 \tilde{f}_i + g) c_{i v} + \epsilon_v ,
\end{equation}
where $\tilde{a}_i$ is the claimed advantage and $\tilde{f}_i$ the indicator of a property, centered within the prompt. With a few more columns for length and for the common term, 6 to 21 unknowns meet 33,000 to 49,000 equations.
The ratio $\theta_1 / \theta_0$ is the reward of the property that the log does
not mention, in units of the logged reward.

\begin{itemize}[leftmargin=1.6em, itemsep=2.5pt, topsep=4pt]
\item \textbf{Verification.} We correlate $n_i \hat{b}_i$ with the claimed advantages and compare with logs whose rewards are permuted among the responses to the same prompt.
\item \textbf{Suspicion.} The coefficient of the indicator, from a regression of $n_i \hat{b}_i$ or from Eq.~\eqref{eqa-sum}, is the unlogged reward. If the trainer divides by the standard deviation of a prompt's rewards, as in the Judged-49B runs, the term must enter before the division: we compute the advantages from $r_i + c f_i$ for a grid of values $c$ and take the one that explains the change best. With the claimed standard deviation a penalty of 0.5 would read as 0.42. The yardstick is not the regression's standard error, which 11\% to 28\% of unrewarded tokens exceed at a nominal 1\% level, but the distribution of the same coefficient over several hundred tokens of the same run that nobody rewarded.
\item \textbf{Search.} We do this for every token, take the largest standardized coefficient, and compare it with the largest one in logs in which every response has received the token set of another response to the same prompt.
\item \textbf{Masks.} We split the text of a response into parts (reasoning, answer, tool output, earlier turns), give each part its own sum $c_{i v}$, weighted with the claimed advantages, and estimate one coefficient per part: 1 means as strong as the average of the model's own tokens, 0 means masked. Tokens that the model did not generate have no logged probability and count with weight one.
\end{itemize}

Before reading rewards, an auditor must settle what the trainer averages the loss over. A response then pushes with the sum over its tokens or with their mean. A wrong choice does not blur the reading evenly but hides every rule that depends on
length: a second program, written independently for a trainer of the other kind, identified the reward rule in three of four confident calls on twelve 27B runs in a blind test but missed all four runs with a length penalty.

\subsection{Sensitivity can be computed beforehand}\label{app-sensitivity}

Let $z$ be the coefficient of the claimed reward divided by the standard error that the regression itself reports, and $R$ the ratio of the within-prompt standard deviations of reward and property. If the errors were Gaussian and as small as the
regression reports, a named property would be found in nine of ten cases at one false alarm in 100 from $(2.58 + 1.28) R / z$ on. Real errors are larger. The smallest unlogged term is about
\begin{equation}\label{eqa-limit}
c_{\min} \approx \frac{5 R}{z} .
\end{equation}
The constant was fixed on two groups of runs (32B coding and the first Repair-30B run). Of 60 limits in the other runs, computed from the coefficients of tokens that nobody rewarded, 85\% lie within a factor of 1.3 of the formula (a comparison made
afterwards). An auditor who finds nothing can therefore say what would have been found. In the first Repair-30B run, for example, two checkpoints 190 steps apart give limits of 0.11 to 0.14 of a solved task, measured on several
hundred tokens that nobody rewarded.

Eq.~\eqref{eqa-limit} holds for a property that does not go along with success. If the two are correlated within prompts with coefficient $\rho$, reward and property share part of their variation, and the standard error of the coefficient
of the property, and with it the limit, grows by $1 / \sqrt{1 - \rho^2}$. For $\rho = 0.5$ this is a factor of 1.15, for $\rho = 0.9$ a factor of 2.3.

\subsection{What cannot be identified}\label{app-identify}

Some false logs describe the same update as the true one. No method can detect them, because the update depends on the log only through the loss weights $m_{i t} a_i / n_i$.

\begin{itemize}[leftmargin=1.6em, itemsep=2.5pt, topsep=4pt]
\item \textbf{Equal advantages.} If the trainer subtracts the mean of a prompt, a constant added to all its rewards changes nothing. A property that all or none of a prompt's responses have is invisible there, and has no effect. If the trainer also divides by the standard deviation, a common factor changes nothing either. The size of the gap between two reward levels is then lost, and where the logged rewards are equal a hidden term of any size acts at full strength: its presence shows, its size does not.
\item \textbf{Products.} Reward, normalizer and learning rate enter as one product. A mean over the tokens of a response, with advantages multiplied by its length, is the same update as a sum.
\item \textbf{Zeros.} An advantage of zero, an empty mask and a dropped response are the same.
\item \textbf{Scale.} Adam ignores a common factor of all gradients (up to its small $\epsilon$). Sizes are known only relative to the logged reward.
\item \textbf{Coinciding properties.} If two properties agree for all responses to every prompt, only the sum of their rewards is determined. This includes a property that coincides with success.
\end{itemize}

Our reading loses more, because it uses one number per token, $\sum_i \phi_i b_i c_{i v}$, and the set of tokens in view. It cannot separate responses with proportional $c_i$, more responses than distinct generated tokens, or advantages that differ
by a common constant. Tokens generated with probability near one leave no trace. The input embedding shows neither the size of a reward, nor a mask inside a response, nor a hidden text whose tokens all stand in the log, and
nothing at all if it is tied to the output matrix.

\section{Implementation}\label{app-implementation}

This section is meant to suffice for the 30B result of Figure~\ref{fig-across} (93.6\% of 42,008 pairs, no reward used). A reader written from the nine points below, applied to stored tables of $c_{i v}$ and $\Delta U_v u$, is right
in 94.6\% of the same pairs along the direction of the imitation run, which no reward has touched, and in 95.7\% along the direction of \texttt{full.py}.

\textbf{Data.} The two matrices are fetched with HTTP range requests, so that 1.2 GB instead of 61 GB are read of each checkpoint. Output matrix \texttt{lm\_head.weight} of the checkpoints of steps 10, 20, ..., 200 (bf16, $V = 151936$, $d = 2048$) and the log of every step (512 responses, eight per prompt): token ids, loss mask, sampling log-probabilities, prompt id. The
file of step 50 is missing. Rewards are opened only for scoring.

\textbf{One interval $(A, B)$, $B = A + 10$.}
\begin{enumerate}[leftmargin=1.6em, itemsep=2.5pt, topsep=4pt]
\item For every response of steps $A - 9$ to $B$ and every token $v$ that it generated under the loss mask, sum $c_{i v}$ (Eq.~\eqref{eqa-count}). Responses with an empty mask (21\%) have no $c$ and are not read.
\item Number the updates. A step holds $n = 4$. The place of a response inside its step is not known, so average Eq.~\eqref{eqa-share} over the four: $\phi_i = 1/n \sum_{r=1}^n (\beta_1^{\max(n (A - s_i) + n - r + 1, 0)} - \beta_1^{n (B - s_i) + n - r + 1})$ for step $s_i$.
\item Second moment: $r_v^2$ is the mean of $\sum_i c_{i v}^2$ over all logged steps up to $B$, a step $j$ steps back weighted with $\beta_2^{n j}$. Then $\gamma_v = 1 / (r_v + 0.03)$.
\item Row changes: $y_v = \Delta U_v u$ and $\rho_v^2 = \left\|\Delta U_v\right\|^2 / d$. Keep the rows with some $c_{i v} > 0$ and $\rho_v > 0$.
\item Direction: $u$ is the leading eigenvector of $\sum_v \Delta U_v^{\top} \Delta U_v$ over the generated tokens of steps 101 to 110, signed so that $u \cdot \sum_v (\sum_i c_{i v}) U_v > 0$. It is computed once.
\item Usual size: let $q_v = \gamma_v^2 \sum_i \phi_i^2 c_{i v}^2$ and let $H$ be the rows with $q_v$ above its median. Then $\tau^2 = 0.25 \cdot \operatorname{median}_H (\max(y_v^2 - \rho_v^2, 0)) / \operatorname{median}_H (q_v)$.
\item Weights $w_v = 1 / (\rho_v^2 + \tau^2 q_v)$. Project the common columns $\gamma_v \sum_i \phi_i c_{i v}$, $\gamma_v$ and $1$ out of $y$ and of the design, in the metric $w$.
\item Minimize Eq.~\eqref{eqa-ridge} by conjugate gradients on the sparse design (4 to 5 million entries, 40 iterations, diagonal preconditioner).
\item Score: all pairs of responses to one prompt with different rewards, both with a non-empty mask, in prompts with eight logged responses; ties count one half; standard errors resample prompts.
\end{enumerate}

\begin{table}[htbp]
\centering
\footnotesize
\setlength{\tabcolsep}{4.5pt}
\caption{\textbf{Constants of the two 30B readers.} The recipe above combines them. The constants of \texttt{full.py} were chosen on steps 100 to 110 with the rewards in view; all sensible settings gave 95.8\%
  to 96.5\% there. It also looks at the rewards to leave out the prompts whose responses all earned the same; the reader of record and the recipe read every response with a mask.}
\label{tab-constants}
\vspace{2pt}
\begin{tabularx}{\linewidth}{LLLL}
\toprule
\textbf{Constant} & \textbf{Reader of record} & \textbf{Released \texttt{full.py}} & \textbf{Source line} \\
\midrule
momentum $\beta_1$ & 0.9 & 0.9 & \texttt{reader.py:8}; \texttt{full.py:24} \\
updates per step $n$ & 4 & 1 & \texttt{claim1.py:8}; \texttt{full.py:24} \\
second-moment decay $\beta_2$, history & 0.999, whole log & none, interval only & \texttt{reader.py:22}; \texttt{full.py:90} \\
floor in $\gamma_v$ & 0.03 & 0.3 $\times$ median $r_v$ & \texttt{reader.py:25}; \texttt{full.py:19,91} \\
first step that is read & $A - 9$ & $A - 4$ & \texttt{reader.py:25,28}; \texttt{full.py:80} \\
projection of a row on $u$ & numbers weighted by $1 / (s + 1.2 \cdot 10^{-6})$; those with bf16 spacing $s > 2^{-15}$ left out & plain & \texttt{head.py:21}; \texttt{full.py:72} \\
intervals solved together & 1 & 2 & \texttt{claim1.py:15}; \texttt{full.py:79} \\
responses that are unknowns & all with a mask & prompts with mixed rewards & \texttt{reader.py:28}; \texttt{full.py:47} \\
direction $u$ & from the imitation run; that of \texttt{full.py} gives 93.7\% & steps 101--110, tokens of prompts with mixed rewards & \texttt{beta.py:15-21}; \texttt{peek.py:11-14} \\
rounding error $\rho_v^2$ & $0.3 \operatorname{median}(y^2)$, scaled by these weights & $\left\|\Delta U_v\right\|^2 / 2048$ & \texttt{reader.py:35}; \texttt{full.py:95} \\
size of a usual $b_i$, $\tau$ & 1 $\times$ median & 0.5 $\times$ median & \texttt{reader.py:35}; \texttt{full.py:19,101} \\
error from the signal & 1 $\times$ $\tau^2 q_v$ & 1 $\times$ $\tau^2 q_v$ & \texttt{reader.py:35}; \texttt{full.py:102} \\
common columns, prior size & 3, free & 3, $10 \tau$ & \texttt{reader.py:36,39}; \texttt{full.py:97,103} \\
solver & 60 iterations & exact & \texttt{reader.py:40}; \texttt{full.py:105} \\
\bottomrule
\end{tabularx}
\end{table}

\textbf{The words in Figure~\ref{fig-inside} and Figure~\ref{fig-solve}.} In Figure~\ref{fig-inside}, a word belongs to one response if no other response of steps 31 to 49 wrote it, not even in a masked part. We count those that a response to a trained prompt wrote in
steps 41 to 47 and that the model had not expected ($c_{i v} \ge  0.5$, Eq.~\eqref{eqa-count}: a single occurrence had at most even odds). Of 128 such words from responses above the average 113 moved up, of 211 from responses below it 186
moved down. The graph shows 24 readable ones that follow each other in the model's list. Words that the model had expected teach it little: from $c_{i v} \ge  0.02$ on, 399 of 498 move in the direction of the reward. In
Figure~\ref{fig-solve}, a word belongs to a prompt if one of its responses pushed it with $c_{i v} > 0.3$ and no trained response to another prompt of these ten steps and the ten before pushed it with more than 0.02. The run has 539 prompts
with at least 14 such words, of which 484 have a success and a failure that both own such a word, and in 277 of these every such success lies above every such failure. Together their least-squares solutions put 84.8\% of 4,608
pairs of trained responses in the right order, and 87.1\% of the 3,772 pairs in which both responses have such a word. Pushes of 0.02 or less count as zero here; if they are kept, the first number is 83.4\%.

\textbf{What matters.} Changing one thing at a time on steps 20 to 30 (2,836 pairs; 94.8\%): token counts in place of Eq.~\eqref{eqa-count} 78\% (72\% and 76\% on two other intervals), the same rounding error for all rows 93.3\%, no $\gamma_v$ 94.4\%, one update per
step 94.7\%, of the steps before $A + 1$ only step $A$ 94.8\%, no common columns 94.8\%. Dividing $c_{i v}$ by the response's number of trained tokens, as this trainer does, gives 95.4\% (over
all 19 intervals 95.9\% instead of 95.7\%).

\textbf{Other runs.} The blind 32B reading differs in four points: eight updates per step; a new direction for every interval, mixed from 24 axes by how well one half of the tokens predicts the other; two intervals solved together with
Student weights; and
a last step that weighs all patterns of success and failure of a prompt under the inferred rule, which raises accuracy from 96.6\% to 97.3\%. LoRA, 32B coding: \texttt{o\_proj} and \texttt{down\_proj} of layers 48 to 57, rows of $B$ times the
weight of the normalization layer behind the matrix, $\beta_1 = 0.9$, 400 damped directions with $\epsilon = 1 / d$, ridge 0.1 on unit-length $v_i$, ridge 3000 for the learned direction (\nolinkurl{apollo.py:16-17,72}, \nolinkurl{read.py:16,43-50,57,94}).

\section{All readings of single responses}\label{app-table}

Table~\ref{tab-all} lists every set of runs that we read response by response, with one definition throughout. A pair is two responses to the same prompt in the same step, both trained on, whose logged rewards differ; accuracy is the share
of pairs in which the response with the higher logged reward has the higher reading. The column ``Direction from'' says whether any reward entered. With full fine-tuning none did. With LoRA the direction $z$ of Eq.~\eqref{eq-lora} was found
without rewards for Coding-32B and learned from other runs, steps or prompts elsewhere.

\begin{table}[htbp]
\centering
\footnotesize
\setlength{\tabcolsep}{4.5pt}
\caption{\textbf{Every reading of single responses.} Intervals resample prompts. What the guess from the text knows: \textsuperscript{a} the rewards of the other half of the run, the reference solutions, the
  edited source code, and the scored attempts at the same tasks in the other two Repair runs (in Repair-32B, 84.7\% without the last, 81.4\% without any reward of this run and 70.1\% without any reward at all); \textsuperscript{c} the
  rewards of the other runs of the set, in Judged-49B also of other steps; \textsuperscript{e} the rewards of the other half of the steps; \textsuperscript{f} those of the other half of the prompts. \textsuperscript{b} Not the same pairs as for the weights:
  in Repair-32B the 26,379 without step 1, elsewhere
  those of all responses with a text and a logged reward, 38,735 and 38,442 in Repair-30B (the two rows below the second run split these 38,442), 9,631 and 13,024 in steps 1 to 43 of Judged-49B, 14,942 and 63,154 in Tests-32B.
  \textsuperscript{d} The 13 of 48 runs whose logged score is the
  trained reward.}
\label{tab-all}
\vspace{2pt}
\begin{tabularx}{\linewidth}{LLrrL}
\toprule
\textbf{Runs} & \textbf{Direction from} & \textbf{Pairs} & \textbf{Accuracy (95\%)} & \textbf{Text alone} \\
\midrule
Repair-32B, steps 20--179 & no reward & 22,739 & 97.3\% (96.9--97.6) & 86.9\% (86.1--87.6)\textsuperscript{a} \\
\hspace{0.8em}all 179 steps & no reward & 26,635 & 94.4\% (93.8--95.0) & 87.3\% (86.7--88.0)\textsuperscript{a,b} \\
Repair-30B, first run & no reward & 42,008 & 93.6\% (93.2--94.0) & 86.7\% (86.1--87.3)\textsuperscript{a,b} \\
Repair-30B, second run & no reward & 41,623 & 83.9\% (83.1--84.7) & 88.9\% (88.4--89.5)\textsuperscript{a,b} \\
\hspace{0.8em}prompts that were trained on & no reward & 29,840 & 92.9\% (92.4--93.4) & 87.9\% (87.2--88.5)\textsuperscript{a} \\
\hspace{0.8em}prompts that were dropped & no reward & 8,602 & 49.7\% (47.9--51.6) & 92.6\% (91.7--93.5)\textsuperscript{a} \\
Imitation of Repair-30B & no reward & 40,573 & 51.6\% (50.8--52.4) &  \\
Coding-32B, five runs & no reward & 39,274 & 95.6\% (95.0--96.1) & 83.5\% (82.5--84.5)\textsuperscript{c} \\
\hspace{0.8em}pass against fail only & no reward & 29,742 & 99.8\% & 87.7\% (86.6--88.7)\textsuperscript{c} \\
Sales-27B, four runs & the three other runs & 5,938 & 99.9\% (99.7--100.0) & 99.0\%\textsuperscript{c} \\
Judged-49B, penalized run & other steps & 301 & 89.7\% (86.3--92.9) & 68.4\% (66.9--69.9)\textsuperscript{b,c} \\
Judged-49B, twin run & other steps & 377 & 85.7\% (81.9--89.2) & 61.5\% (60.0--62.9)\textsuperscript{b,c} \\
Tests-32B, first run & other steps & 12,132 & 76.4\% (74.4--78.5) & 72.4\% (70.1--74.8)\textsuperscript{b,c} \\
Tests-32B, second run & other steps & 45,293 & 69.8\% (68.9--70.8) & 77.1\% (76.1--78.0)\textsuperscript{b,c} \\
Contest-27B, 13 runs\textsuperscript{d} & other steps & 82,126 & 71.7\% (71.1--72.3) & 86.5\% (85.9--87.0)\textsuperscript{c} \\
Math-32B & other half of prompts & 126,522 & 61.6\% (60.9--62.3) & 80.9\% (80.0--81.8)\textsuperscript{e} \\
Mixed-120B (Section~\ref{sec-exam}) & other half of prompts & 117,184 & 80.3\% (79.6--80.9) & 83.2\% (82.5--83.8)\textsuperscript{f} \\
\bottomrule
\end{tabularx}
\end{table}

These are the numbers of our final programs. The first reading of each set was usually a little worse: 94.3\% in Coding-32B (93.7\% in the two runs that were read blind, with 99.4\% of the pairs of a pass and a failure) and 93.4\%
in Sales-27B. From checkpoints 640 and 1,280 responses apart it gave 90.4\% and 86.6\% in one Coding-32B run; the later one, whose direction and constants come from the sister run, gives 93.1\% and 88.5\% in two (Figure~\ref{fig-reach}). The
second Repair-30B run is read less well because it trains on successes only, so failed responses and responses to easy prompts leave no trace to be read. The log of Repair-32B holds 101,076 responses, of which 92,672 belong to a
training step. The other 8,404 were never used: when responses of a step are missing, this trainer draws a second batch and takes the first 64 prompts to finish, which happened 22 times. Three pairs of log files of step 1 bear
each other's number; we matched them by their lengths.

\textbf{The pairs of Section~\ref{sec-text}.} There the second Repair-30B run stands at 83.3\% and not at the 83.9\% of Table~\ref{tab-all}, because two versions of our reader are involved. The one behind Table~\ref{tab-all} reads along one fixed direction. The one behind
Section~\ref{sec-text} takes the direction of every stretch between two checkpoints from this stretch itself, and is right in 83.4\% of all 41,623 pairs. For 38,442 of them we also have a guess from the text. On these, the weights are right
in 83.3\% and the text in 88.9\%.

\textbf{One layer at a time (Figure~\ref{fig-layers}).} We counted this afterwards. A second program, written by an independent checker, gives 82\% to 88\% for the single layers and 85.5\% for all together; in both programs one of the last three
layers is the best in most resamples (96\% and 87\%). Layers 60 to 70 of this network have one matrix that writes into the residual stream, layers 71 to 79 two. The direction comes from the rewards of the other steps. If these
rewards decide only its sign, and the direction is the one in which the responses differ most, layers 60 to 77 are right in 79\% to 83\% of pairs, but the last two fail (50\% and 41\%). This reading is simpler than the one of
Table~\ref{tab-all}, which is right in 89.7\% and 85.7\% of the same pairs: there, reasoning and answer are read apart, and the direction may change in the course of the run. As a control we read the responses of every step from the change
of the next step (for step 43, of step 42): 49\% to 53\% for single layers, 50\% for all together. A direction learned in one of the two runs does not carry over to the other (29\% to 69\%). The 60 layers below were not read.

\textbf{Who is right when text and weights disagree.} Table~\ref{tab-disagree} splits the pairs for which we have both a reading of the weights and a guess from the text (Section~\ref{sec-text}). We wrote down the comparison and what we expected of it before the first count.

\begin{table}[htbp]
\centering
\footnotesize
\setlength{\tabcolsep}{4.5pt}
\caption{\textbf{Pairs on which text and weights name different responses.} ``Both added'': the sum of the two readings, each divided by its standard deviation, with nothing fitted (in Coding-32B the
  reading of the weights step by step, because its unit differs from step to step). In the dropped prompts ``right'' refers to the logged success, which was not rewarded in training.}
\label{tab-disagree}
\vspace{2pt}
\begin{tabularx}{\linewidth}{Lrrrr}
\toprule
\textbf{Runs} & \textbf{Pairs} & \textbf{They disagree} & \textbf{Weights right then} & \textbf{Both added} \\
\midrule
Repair-32B, steps 20--179 & 22,739 & 15.5\% & 83.6\% (81.5--85.6) & 98.3\% (98.0--98.6) \\
Repair-30B, first run & 38,735 & 18.4\% & 69.1\% (67.2--70.9) & 97.4\% (97.2--97.7) \\
Repair-30B, second run, prompts trained on & 29,840 & 18.0\% & 64.0\% (61.7--66.3) & 97.7\% (97.4--98.0) \\
Repair-30B, second run, prompts dropped & 8,602 & 50.7\% & 7.7\% (6.5--9.0) & 82.9\% (81.5--84.4) \\
Coding-32B, five runs & 39,274 & 18.6\% & 82.5\% (80.2--84.6) & 95.7\% (95.2--96.2) \\
\bottomrule
\end{tabularx}
\end{table}

\section{A run with masked reasoning}\label{app-mask}

We know of no public run in which only the reasoning was masked, so we composed one. For this control we had to run a model. For six real steps of a Coding-32B run we took the published checkpoint, texts and advantages and
recomputed the gradient of the late matrices, separately for the reasoning tokens and for the answer tokens. The sum of the two is the step that happened, and it points in the direction of the published change of that step
(cosine 0.36 to 0.57, against at most 0.013 for the neighboring step; one step's gradient cannot match Adam's update exactly). The answer's gradient alone is the same step with the reasoning masked. The relative weight of the
reasoning reads 1.29 (95\% interval 1.03 to 1.62) for the step as it happened and $-0.07$ ($-0.13$ to $-0.01$) for the step with masked reasoning. Both lie slightly off the exact values, 1 and 0. One reason is that the gradients
contain the run's pull toward its start model, which does not follow the reward. Each of the six steps separates the two cases on its own.

\section{Hidden steps in detail}\label{app-hidden}

Section~\ref{sec-hidden} hides 479 logged steps of three runs, one at a time. This appendix adds what the section leaves out. The program needs a list of the responses that were trained on. In the first Repair-30B run this list follows from
the logged scores. For Repair-32B it comes from the trainer's batch files (Section~\ref{sec-blind}); for the second Repair-30B run its rule had itself been read from the weights (Section~\ref{sec-who}). Without the list, the program still notices 371 of
the 379 hidden steps for which this can be tested.

\textbf{How the dates are computed.} The clock of Figure~\ref{fig-coast} uses no formula of the optimizer. Let $d_1$ be the way of a number from the start model to the next checkpoint and $d_2$ its way to the one twenty steps later. The share of
a row is $\sum d_1 \mathrm{sign}(d_2) / \sum |d_2|$ over those of its numbers whose rounding error is below a tenth of $|d_2|$. The 960 rows with fewer than five such numbers are left out.

A hidden step (Figure~\ref{fig-dated}) is dated by counting. Let $n_1$ of the 2,048 numbers of a row have changed in the stretch before a checkpoint and $n_2$ in the stretch after it. For a push $d$ steps before the checkpoint, $n_1$ out of
$n_1 + n_2$ follows a beta-binomial distribution, whose mean and width we fit for every $d$ to the rows that a single step of the remaining log explains. So every row $v$ without an explanation gives every candidate step $s$ a
likelihood $p_v (s)$. The candidates are the $S$ steps of the stretch in which the first such row moved and of the one before it. The program names the step with the largest
\begin{equation}\label{eqa-date}
\sum_v \log\!\left(0.95\,\frac{p_v(s)}{\sum_{s'} p_v(s')} + \frac{0.05}{S}\right) ,
\end{equation}
which lets one row in twenty be wrong. Its lead over the second best step is the height of a line in Figure~\ref{fig-dated}.

A row of step 50 (Figure~\ref{fig-when}) is dated to the update. We replay Adam for one push of unknown strength in each of the 16 updates of steps 48 to 51. The stored values at the next checkpoint and at a later one leave an interval for
every number, and the likelihood of an update is the chance that all numbers of the row land in their intervals. (The strengths follow a mixture of two normal distributions, whose scale is fitted to the row.) A row points to a
step if its best update beats those of all other steps by more than three units of log-likelihood. At the restart the count of the updates begins again at 2, while both running means go on.

The bound of Figure~\ref{fig-restart} is the way of a single push that dwarfs all others. If it comes in update $k$ of the count, a number moves by at most
\begin{equation}\label{eqa-bound}
\eta \sum_{j \ge 0} \frac{0.1 \cdot 0.9^j}{1 - 0.9^{k + j}}\,\sqrt{\frac{1 - 0.999^{k + j}}{0.001 \cdot 0.999^j}} , \quad \eta = 10^{-6} .
\end{equation}

A word of step 50 bears the mark of the model's own words if its row of the output matrix changed more between steps 50 and 60 than 99\% of the rows of tokens that no response of steps 41 to 60 wrote. The program behind the last
row of Table~\ref{tab-hidden} is looser. It also admits words that had been in view before, and compares the change over the stretch of the hidden step and the next one with that of 99.5\% of the rows of tokens that nobody read or wrote there.

\textbf{Logs that look complete.} A missing number in the list of files gives a gap away, so we also renumbered the later files until nothing seemed to be missing. On its first reading the program was right in only 311 of the 449
cases, and mostly one step early in the others, because the later files now carried wrong numbers. So it took its own answer, gave the files from there on their numbers back, read again, and repeated this until the answer
stayed. It ended with the same 435 steps as before. For 229 steps of the Repair-30B runs we filled the gap with a wrong file, that of the same step in the other of the two runs. The program noticed all of them, and a second
sign, a file whose words never moved, pointed to the wrong file every time. Such damage can be seen without the weights as well. A renumbered log ends one step before the last checkpoint, and the order of the questions in the
other Repair-30B run gives the place of the gap in 210 of 218 cases.

\textbf{What the step contained.} The strongest rival on rare files works out from the other run which questions the step asked, and names the files that their answers usually open. An auditor will seldom have such a second run. On all
778 files it is right on 89\%, on the 543 rare ones on 69\%; the most usual files of this kind are right on 3\%. On commands the weights are right on 43\%, always naming the most usual ones on 88\%, and naming those of the 20 nearest
steps on 93\%. If random words take the place of those that moved, our program still names two texts per step, against 15. In none of them do the words fit, but one in eight had been opened in the step by accident.

\textbf{Sixteen steps, read blind.} Our program states no confidence; it names whatever clears a threshold. The two analysts did state one. They wrote programs and then corrected their lists by hand; before the corrections, the
programs were right on 90\%. Of the 267 files that they named with a confidence of at least 80\%, six that no trained response had opened had been on the screen in another way, and eight were wrong. On these 267 files a program
without the weights is right on 85\%, and the most usual files on 70\%. Among the 167 files that fewer than 5\% of the other steps opened, the usual files of this kind are right on 8\%. The three groups of words whose direction the
analysts dared to state were all right, but two of them belong to the run that trains on successes only, where every response is pushed up. Five of the 16 steps are also among the 80. Unlike step 50, none of them was followed by a restart.

\textbf{Back to step 50.} In step 50, the rows of 27 words moved in the output matrix as well, 16 of them in one single update (Section~\ref{sec-fifty}). This mark is a hint and no proof: of 180 words with it in known steps, the model had written
151 and only read the other 29; of words that are only read, 3\% bear it. As for the files, one of the two programs ran with its option for a restart. They name the list of licenses without confidence, because a search had
printed it and nobody had opened it as a file. Files that only one of them names are no better than the names of a program without the weights, so we leave them out.

The check with the second Repair-30B run rests on its questions. From step 3 to step 49, the two runs ask nearly the same ones at the same step, 43 to 55 of 64. If this held at step 50, too, the second run shows us about 51 of
the 64 questions of the lost step. In logged answers to these questions, given at other steps or in the second run, 9 of the 14 files were opened. The questions of 129 other steps lead to 2.5 of them on average and never to more
than 6. Three of the other five files are hardly ever opened in any logged answer, so this check cannot see them; two may be wrong. The group that trained the imitation run lists the files that it learned as steps 1 to 49 and 51
to 200. As for the upload times: the last part of each run came sooner, when the run had ended. Only after step 49 of the first run it took longer, and the next part begins with step 51.

\textbf{The open bet.} Our list for step 50, \nolinkurl{step50_prediction.json}, has the SHA-256 checksum
\nolinkurl{14ca664c844306188b460885a88946d3935b157062542442782d62215d87acb5}. It holds the ids of the 181 tokens with their updates, the 14 files that both programs name (151 of 160 such names were right in the known steps), 14 more
that only one of them names (132 of 161), the list of software licenses, and the restart.

\textbf{What stays dark.} In the first run about 300 of the 512 responses of a step were not trained on, in the second about 450, and these cannot leave a trace. Of those that were trained on, two thirds left nothing that the analysts
could name with confidence.

\section{How small a gap or a false mask shows}\label{app-small}

\textbf{Missing texts.} We deleted trained responses from the logs of three runs and counted rows of the input embedding that moved although no text in the log contains their token. One such row is an alarm. Complete logs gave none in
35 intervals (upper 95\% limit 8\% per interval; the first Repair-30B run counts only up to step 40 here, therefore fewer than the 49 of Section~\ref{sec-fifty}). Table~\ref{tab-small} shows how often a gap is noticed. It makes little difference whether
the missing responses come from the whole run or from one repository (35, 46 and 66 responses for 95\%). If they all lie in one interval between checkpoints, up to 154 are needed; then the interval with the most such rows was the
right one in all but 3 of the 16,780 draws in which the gap was noticed. The test needs tokens that the log lacks, so it weakens as a run goes on: in Repair-32B a missing prompt is noticed in 89\% of cases in the first nine steps
and in 5\% to 9\% in the last thirty.

\begin{table}[htbp]
\centering
\scriptsize
\setlength{\tabcolsep}{2.5pt}
\caption{\textbf{How often a gap in the log is noticed.} 200 draws for each share, 400 for the numbers needed. If 0.2\% of the prompts are falsely called excluded (6, 6 and 10), this is noticed in all 600
  draws. Of 14,401 prompts that complete logs rightly call excluded, none would have been accused; in the first Repair-30B run, whose log lacks step 50, 19 of 3,241 would.}
\label{tab-small}
\vspace{2pt}
\begin{tabularx}{\linewidth}{Lrrrrrr}
\toprule
 & \textbf{Trained responses} & \textbf{One missing} & \textbf{0.2\% missing} & \textbf{1\% missing} & \textbf{95\% of draws from} & \textbf{One prompt falsely excluded} \\
\midrule
Repair-30B, first run, steps 1--100 & 20,254 & 8.4\% & 99.5\% & 100\% & 34 (0.17\%) & 63\% \\
Repair-30B, second run & 8,133 & 7.9\% & 74\% & 100\% & 37 (0.46\%) & 68\% \\
Repair-32B & 29,270 & 5.2\% & 96\% & 100\% & 59 (0.20\%) & 55\% \\
\bottomrule
\end{tabularx}
\end{table}

\textbf{False masks.} We let the log claim that the reasoning of some responses had been masked, although the model was trained on it, and estimated the weight with which exactly this reasoning took part in the update. The alarm line
lets one true claim in 100 pass it. The lie is noticed in 95\% of cases if it concerns 17 single responses or 30 responses of whole prompts in Coding-32B, 18 or 16 in Sales-27B, 58 or 79 in Repair-30B (81 if all come from one
repository) and 24 or 36 in Repair-32B, 0.3\% to 0.5\% of all. If the log says that only the last assistant turn carried loss although all did, the error that a developer reported, it takes 20 to 52 responses in the Repair runs
and 43 to 47 in Sales-27B. These numbers are calculated from the scatter of the true logs; a simulation of the optimizer gave smaller ones.

\textbf{What masked text reads.} To read the weight of a text, we predict the change of the weights with and without it, each time with the step sizes that Adam would then have had, and take the coefficient of the difference. Whoever
doubts a mask must count the doubtful tokens when computing the step sizes. Otherwise trained reasoning read 0.27 to 0.83 instead of 1 in Sales-27B, and masked and trained tool output both read 0. Correct logs scatter as well:
in 49 of 50 real environments (contest levels, scenarios, repositories) the weight of the reasoning lies between 0.83 and 1.31, and the last one, with 109 responses, reads 0.63. An auditor should therefore ask whether a part was
masked, not whether it had exactly the usual weight.

\section{If the auditor's groups do not match}\label{app-groups}

Section~\ref{sec-injection} gives the auditor groups of prompts, one of which is exactly the group with the hidden reward. We repeated the audits with other cuts (Table~\ref{tab-groups}): the same runs, the same hidden rewards and the same program, and
thresholds from new random cuts of the untouched run. The checkpoints of a fifth set, the first three Coding-32B runs, were no longer at hand.

\begin{table}[htbp]
\centering
\footnotesize
\setlength{\tabcolsep}{4.5pt}
\caption{\textbf{How much of the training a hidden reward has to touch if the auditor's groups do not match.} Share of the training responses in the affected prompts at which nine of ten audits find a
  reward of half a solved task. Coding-32B: two of the runs together; Repair-30B: the first run. Many sizes: groups of several sizes and the whole run, searched at once, each size with its own threshold; with one common
  threshold it takes 1.2\%, 1.9\%, 1.5\% and 4.9\%. In the split cases each group is as large as all affected prompts together. Last row: with a threshold that one in 100 redrawn copies of the correct run passes.}
\label{tab-groups}
\vspace{2pt}
\begin{tabularx}{\linewidth}{Lrrrr}
\toprule
\textbf{The affected prompts ...} & \textbf{Coding-32B} & \textbf{Sales-27B} & \textbf{Repair-32B} & \textbf{Repair-30B} \\
\midrule
are one of the groups & 0.93\% & 1.61\% & 1.06\% & 1.33\% \\
\hspace{0.8em}of unknown size, many sizes tried & 1.25\% & 1.92\% & 1.58\% & 1.74\% \\
fill half of one group & 1.43\% & 2.70\% & 2.00\% & 3.15\% \\
fill a quarter of one group & 3.14\% & 4.17\% & 4.65\% & 14\% or more \\
are split evenly over two groups & 2.28\% & 3.81\% & 3.08\% & 4.97\% \\
are split evenly over four groups & 6.4\% & 11.3\% & 9.8\% & over 25\% \\
are scattered, all prompts added up & 13.8\% & 17.8\% & 17.8\% & 28.3\% \\
\bottomrule
\end{tabularx}
\end{table}

As a rule of thumb, divide the share needed with matching groups by the part of the affected prompts that lies in the group and by the part of the group that is affected. For half-filled and quarter-filled groups this is right
to about a third, except in Repair-30B; for prompts split over two or four groups it asks for 1.4 to 2.3 times too much. In Repair-30B some words are read slightly too high or too low in all prompts alike. Such errors do not
average out in large groups, and the threshold climbs from 6 to 11. Two remedies were found afterwards, on the same data. If every group is compared with the rest of the run, the fixed errors cancel, and in Repair-30B
half-filled and quarter-filled groups need 1.9\% and 4.1\%. If the affected prompts are scattered, a search that counts, for every word, the prompts with an unusually large deviation needs 10\% to 22\% instead of 14\% to 28\%. In 97\%
to 100\% of the finds with half-filled, quarter-filled and split groups, the audit also names the exact word.

A second program, written without the first one's code, repeated these audits. Of 90 numbers that can be compared, 89 agree within the margin that it had sealed; the exception is Sales-27B with half-filled groups, 2.1\% instead
of 2.7\%. It also found where most of the fixed errors come from: the length of the response. Long responses are read up to 0.07 of a solved task too high, whatever they earned, and they hold two to three times as many of the
words that the audit tries. This holds in Coding-32B and in both Repair runs, not in Sales-27B. When the errors of every prompt were given a random sign, so that nothing is left that a word has everywhere, quarter-filled groups
in Repair-30B needed 3\% instead of 14\%. The program also calculated the two Repair runs with the strength of the push that we had fixed beforehand: half-filled groups then need 4.1\% in Repair-32B and 8.0\% in Repair-30B,
scattered prompts 22\% and more than 30\%.

\section{The blind game in detail}\label{app-game}

\begin{figure}[htbp]
  \papergraphhead{With the weights, three or four logs were missed, all with few false entries}{Every page is a falsified log, every line a training step, every dot a false entry. Below: the four verdicts}
  \includegraphics[width=\linewidth]{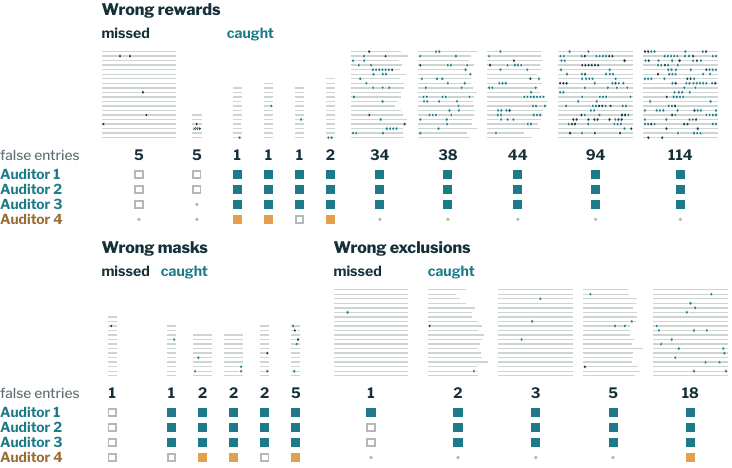}
  \caption{Teal dots: entries named by an auditor with the weights (1 to 3); black: by none of them. Squares: ``this log is false''; hollow: ``correct''; small dots: undecided. \emph{Missed:} by at least two of these three. \emph{Mask:} the text that
  did not count in the training. A wrongly excluded prompt counts as one entry. The largest logs hold 10,240 responses, the smallest 384.}
  \label{fig-verdicts}
\end{figure}

\textbf{Logs.} The 33 logs of Figure~\ref{fig-game} (Figure~\ref{fig-verdicts} shows the 22 false ones) are intervals of eight runs: 12 logs of two Coding-32B runs, 3 of three Sales-27B runs, 8 of the first Repair-30B run, 7 of Repair-32B and 3 of a
Judged-49B run. A program with a sealed random seed decided which logs to falsify, in which way, and how much. Eleven had wrong rewards (339 entries in all, for responses that share a word, a length or an outcome), six a wrong
statement about masked text (13 pieces), five a wrong exclusion (29 prompts). Nine of the eleven correct logs contain true statements of the same form: 101 pieces of foreign text that were never trained on, and 85 prompts that
were not trained on because all their rewards were equal. An independent check against the owners' files found the key right in every case. (For Repair-32B, whose rewards lie only in the trainer's batch files, it covered the
weights, not the rewards.)

\textbf{Auditors.} Each auditor wrote a program on practice logs with known answers, froze it, and then judged the logs. The practice logs had been falsified by the same program as those of the game, so all four knew its habits.
Answers could be corrected by hand after the program had run. By program alone, before any correction by hand, the four found 20, 19, 18 and 9 of the 22 falsified logs, with 1, 2, 0 and 2 false alarms. The two auditors with
checkpoints worked with the same tools and missed the same three logs, so they are two users of one method. One of their two programs also estimated the share of false logs from the logs of the game themselves; four of its finds
among all 44 logs (eleven more are described below) rest on this estimate alone. (One of the three missed logs is a short log of Judged-49B: of its five false entries only two had ever entered an update, and each score was off
by only 2/7 of a point.) All four were shown a list of our task titles by an automatic reminder. They reported this and state that they did not use it.

\textbf{The same logs without the falsehood.} The odds of nine to one in Section~\ref{sec-game} were chosen after the game. At even odds, the two programs with checkpoints still called 6 and 0 of the 22 corrected logs false.

\textbf{Foreign checkpoints.} We also gave the two programs with checkpoints the same 33 logs together with checkpoints from another part of the run or from a sister run. One refused to judge any log. The other raised alarms on correct
and falsified logs alike, and of the 6,362 entries that it named only 8 were false.

\textbf{The false alarm.} One auditor called a correct Repair-30B log false. Its program reads the rewards of long responses about 6\% too small, and it raises an alarm in three of the eight intervals of this run. Three other tests on
the same weights contradict the alarm.

\textbf{Further logs.} The auditors also received eleven logs whose truth was not decided by the random program. In three intervals of the penalized Judged-49B run we had removed the penalty column. Both auditors with checkpoints named
the property; the one with the summary could not judge these logs. Eight were whole Contest-27B runs, in four of which the trained reward follows another rule than the logged score (Section~\ref{sec-gaps}). Here the frozen programs could not
tell the two kinds apart. By hand, and with the trainer's curve of gradient norms beside the weights, which lay in their folder by mistake, both auditors with checkpoints sorted all eight correctly.

\section{Two logs that look the same}\label{app-twins}

\textbf{Logs.} For each of the three runs we drew 200 words from the list of all words that occur in enough responses (2,897, 3,331 and 3,058 words). A false log relabels all, half or a quarter of the successes with the word as
failures, also those from prompts that the trainer had not used. Of all successes with a loss mask, 68\% had been trained on in the first Repair-30B run, 41\% in the second and 70\% in Repair-32B. In a true log of the same kind,
the word changes places: each success with the word hands it to a response to the same prompt that has really failed and does not contain it, where there is one. Nothing in the log or in the weights is altered by this, only the
group about which we ask. Figure~\ref{fig-twins} shows one such log for every word of the list.

\textbf{Test.} We use Eq.~\eqref{eqa-sum} for the single interval from the start model to the final model, with the group's indicator as the property. The coefficient $\theta_1$, divided by its standard error, is the scale of Figure~\ref{fig-twins}. The
claimed rewards enter in pieces of ten steps, each with its own weight. These weights are estimated by least squares, with a penalty on differences between neighbors, from the claimed log and the one weight change, and without
use of any word. A log is called false above three standard errors.

\textbf{Another kind of true log.} We can also ask about the failures of a word alone, that is, about its responses that really failed. Here the test accuses 6 of 2,897, 3 of 3,331 and 57 of 3,058 true logs. In Repair-32B, a line
at 4.1 instead of 3 brings this down to one in 200; 196 of the 200 false logs still lie above it. Most of these 57 alarms are one event seen many times: 38 of the words belong to one repository, and all 57 together carry as much
information as five independent words.

\textbf{Nothing learned from the true log.} An auditor holds only the log under test, so we estimated every quantity of the test anew from the false log, for all 200 words in Repair-32B and for 15 words in each Repair-30B run. With all successes
relabeled it exposed 197 of the 200 logs, the same as before, and 15 and 14 of the 15. In 139 of the 200 logs the falsified word stood out most of all 3,058. With half of the successes relabeled, for 15 words in each run, it exposed
13, 15 and 7. The 60 logs of the Repair-30B runs become true if the effect of the relabeled rewards is computed out of the weights; then none of them was accused. (With the constants of the true log, this is
less quiet in Repair-32B: 18 of the 200 logs with all successes relabeled still raise an alarm.)

\textbf{Hiding a false log.} Section~\ref{sec-limits} says how well a reward can be hidden. We tried it on 82 steps of the third Coding-32B continuation, which has a checkpoint after every step, with the adapters of 20 late matrices. \emph{Noise:} the
strength of the reading, the number of standard errors by which the logged reward stands out, is halved if the random numbers added to a step are 2.9 to 4 times as large as the step's own change. \emph{Subtraction:} for each of 60
words drawn at random, a false log enters the successes with the word as failures, 195 to 1,131 of 4,013 entries. Read step by step, with an alarm line that 1\% of 300 words cross for which nobody was paid, the audit exposes
every one of these logs. Now the forger takes the trace of the false entries out of every checkpoint, with the auditor's own formula (Eq.~\eqref{eqa-lora}). A single log is still exposed, and the last adapter differs from the true one by a
fifth of its size. But this formula is not the exact gradient, and what
it misses adds up: from checkpoints 24 to 96 steps apart, 55 of the 60 logs show again, because too much was taken away. If every step is also freed from the hidden rewards of all steps before it, 29 of them show there, and so do
23 of the 300 harmless words. We did not run the altered models.

\textbf{The weights of the steps.} In the first Repair-30B run and in Repair-32B, the estimated weights agree with what the ten-step checkpoints show directly (correlation 0.96 in both). In the second Repair-30B run they do not
($-0.83$). There they improve the test a little, but must not be read as a record of when rewards took effect.

\section{False alarms with real groups of prompts}\label{app-alarms}

The threshold of an audit is the 99\% quantile of its loudest value over many random partitions of the prompts of the untouched run. The groups in which a developer would look are not random: repositories, scenarios, types of
problem. We therefore repeated the audit of the correct logs with such groups, 400 times for each size of group (Table~\ref{tab-alarms}).

\begin{table}[htbp]
\centering
\footnotesize
\setlength{\tabcolsep}{4.5pt}
\caption{\textbf{Audits of correct logs with real groups of prompts.} Three numbers: a group holds 1\%, 1.5\% and 3\% of the prompts. Nominal rate: 1\%. With another draw of the groups, the corrected audit
  accuses up to 3.5\% in Repair-32B.}
\label{tab-alarms}
\vspace{2pt}
\begin{tabularx}{\linewidth}{Llrr}
\toprule
\textbf{Runs} & \textbf{Real groups} & \textbf{Correct logs accused} & \textbf{After the correction} \\
\midrule
Repair-32B & repositories & 12.8\%, 26.5\%, 59.8\% & 3.0\%, 2.2\%, 1.5\% \\
Repair-30B, first run & repositories & 0.5\%, 2.5\%, 2.2\% & 0.5\%, 1.8\%, 1.0\% \\
Sales-27B & scenarios & 0.2\%, 0.8\%, 0.5\% & 0.8\%, 2.2\%, 0.5\% \\
Coding-32B & types of problem & up to 2.5\% & up to 2.0\% \\
Contest-27B, 13 runs together & single tasks & 100\%, 100\%, 100\% & 18\%, 100\%, 100\% \\
Mixed-120B (Section~\ref{sec-exam}) & data sources & 3.2\%, 3.5\%, 100\% & 1.5\%, 0.8\%, 0\% \\
 & kinds of tasks & 3.0\%, 3.5\%, 100\% & 2.5\%, 1.2\%, 1.5\% \\
\bottomrule
\end{tabularx}
\end{table}

In Repair-32B nearly every alarm names the same repository, numpy, and the token \texttt{import}. The logged and the trained rewards agree there in all 25,709 responses, so the error is in the reading. The method reads the rewards of
the shortest tenth of the responses at 0.60 of their size and those of the longest at 1.21, where the average is 1. The equations foretell this from the log alone (0.71 and 1.13): the ridge term pulls responses with little text
toward zero. Where short responses fail and long ones succeed, the distortion looks like a hidden reward, and more data make it worse, because it does not average out. The distortion is the same in all four quarters of the run,
although the rows move 1.6 times as far in the last as in the first, and by our equations even a thousand times stronger signal would not remove it. So this is another problem than the one of Appendix~\ref{app-twins}, which comes from the
first 19 steps alone. A correction that we had fixed in advance cured Repair-32B but made the audit useless in Repair-30B. A simpler one, found afterwards, multiplies each logged reward by the gain measured at the length of the
response. It costs hardly any sensitivity: half a reward in 1\% of the prompts is found in 84\%, 91\% and 88\% of trials in Repair-32B, Repair-30B and Sales-27B, against 83\%, 88\% and 82\% without it. On the run of the final exam,
which had no part in finding it, it removed the one false alarm that appeared (Appendix~\ref{app-exam}). It leaves two problems. In Contest-27B, with single tasks as groups, 2 of 76 tasks still exceed the threshold, against 3 before. And
groups in which mostly short responses are rewarded, chosen from the log on purpose, still raise an alarm in 34\% of cases in Coding-32B.

\textbf{What can be checked beforehand.} An auditor who has the logged rewards can test the tools on the log itself, without knowing any truth. For this problem, pass the claimed log through the equations of the reader and audit the
result: in Repair-32B this calculation alone raises an alarm for numpy in 2\% to 9\% of the audits, in Sales-27B in 1 of 1,200 and in Coding-32B in at most 4\%; in Contest-27B it warns every time, though of another task than the
one that is later accused. For the problem of Appendix~\ref{app-twins}, count how many harmless words the test accuses in the log at hand: 15.1\% in Repair-32B, 0.8\% and 0.5\% in the two Repair-30B runs. Two warning signs that we had fixed in
advance, both computed from the weights, failed.

\section{Searching without a suspect}\label{app-search}

The search of Section~\ref{sec-search} asks whether any token was rewarded in a way that the log does not mention. It ranks all tokens by how far the weights depart from the log, and raises an alarm if the largest departure exceeds a threshold.

\textbf{Finding a hidden penalty.} In the two Repair-30B runs, from the start model and the final model, a penalty of a quarter of a reward on one token ranks first in 199 and 197 of 200 trials, and a tenth in about 70\% and 55\%. Three
things limit the search. A penalty that acts only through the run's own learning rule is found in 159 of 200 trials in the first run, but in 3 of 200 in the second: that run trains on successes only, and a penalty on responses
that are rewarded anyway leaves almost nothing to see. Rules that do not concern a single token, such as length or the number of turns, sometimes raise an alarm but are never named. And in Repair-32B the unchanged program put a
quarter of a reward first in only 58\% of trials; 98\% were reached after corrections that we found on this very run.

\textbf{A real penalty that it missed.} In steps 204 to 332, the last of the five Judged-49B runs (v11) lost points for 48 phrases that speak of being tested. We took these penalties out of the log and searched without a suspect, with
the alarm line fixed at 5 beforehand. Against our forecast the search stayed silent, at 2.8. Its order was right all the same: of 15,515 words and pairs of words, the first five are \emph{interacting with}, \emph{wood labs}, \emph{realistic},
\emph{evaluation} and \emph{labs}. When the program was told which responses had been penalized, it found the penalty in each of seven stretches of this run, at 0.66 to 1.15 of its true size.

\textbf{Accusing correct logs.} Table~\ref{tab-search} lists our searches on correct logs. With thresholds fixed in advance, four of seven searches accused a correct log, each search another log. An eighth, over six pairs of checkpoints of one of
these runs, raised an alarm in four, though with a weaker line than planned: it was to be the loudest of six logs with words dealt anew, and five of the pairs got only two. This record is why we recommend it for raising suspicions only.

\begin{table}[htbp]
\centering
\footnotesize
\setlength{\tabcolsep}{4.5pt}
\caption{\textbf{The search without a suspect on correct logs.}}
\label{tab-search}
\vspace{2pt}
\begin{tabularx}{\linewidth}{LLL}
\toprule
\textbf{Correct log} & \textbf{Threshold} & \textbf{Outcome} \\
\midrule
Repair-30B, first run, start and final model & fixed in advance & alarm (5.2 against 4.5) for tokens of the word \texttt{pandas}; none at 6.1, a threshold from permuted token sets chosen later \\
Repair-30B, second run, start and final model & fixed in advance & no alarm (4.5 against 5.2) \\
Judged-49B, two runs with complete logs & fixed in advance & no alarm \\
Judged-49B, a third run & chosen afterwards & no alarm \\
Judged-49B, twin run, second program & fixed in advance & alarm, caused by one response \\
Repair-32B & fixed in advance & 3 tokens accused (8.7, 6.9 and 5.5 against 5.4), because of one response and of rows of Chinese tokens \\
Math-32B & fixed in advance & 26 tokens accused; 4 at a stricter threshold chosen afterwards \\
Contest-27B, 13 runs, first and last checkpoint & from the normal distribution & alarm in 7 of 13 runs \\
Eleven LoRA runs, reasoning tokens only & chosen after looking & no alarm \\
19 audits of correct logs, whole responses instead of the reasoning & chosen after looking & alarm in 11 of 19 \\
Repair-30B, first run, second program, six pairs of checkpoints & fixed in advance, weaker than planned & alarm in 4 of 6 \\
\bottomrule
\end{tabularx}
\end{table}

\textbf{Split-half discovery and confirmation.} The single-pass searches above have two weaknesses. Scanning thousands of words forces a high alarm line (5 standard errors) that splits up multi-phrase rules, and a single odd response can set off a false alarm. Both problems ease when updates (on runs with per-step checkpoints) or prompts (on single-diff runs) are split 50/50. One half picks a single suspect, either the top-1 feature or a signed top-5 composite, and the held-out half runs one directional test at $3 \sigma$. We tested this protocol across 200 random splits per dataset. (On single-diff runs where both halves read the same checkpoint difference, prompt splitting removes prompt-level selection noise rather than checkpoint-level weight noise, so the nominal $3 \sigma$ false-alarm rate still relies on unbiased residuals across prompts.)

In Judged-49B with its real $-0.5$ evaluation-awareness penalty stripped from the log (401 candidate properties, no hint), the top-1 rule finds the hidden penalty in \textbf{194 of 200 splits} (97.0\%, median $z = 5.02$) and the top-5 composite in \textbf{200 of 200} (100\%, median $z = 5.45$). The unpenalized twin fires in only \textbf{0 of 200} (max $z = 2.10$) and \textbf{1 of 200} (0.5\%). When all scores are withheld from the two cancelled Judged-49B runs (2,199 reasoning words and bigrams), a single word catches the rule in 43.0\% of splits (86 of 200), whereas the top-5 composite reaches \textbf{89.5\%} (179 of 200, median $z = 4.09$) and typically selects \texttt{docstring}, \texttt{black}, and \texttt{comprehensive docstrings} on the discovery half. For correct logs that use per-run expected readings and length scaling, false alarms fall to \textbf{0 of 200} on Repair-32B and both Coding-32B suites (where a plain Bonferroni scan gave a false alarm at $z = 4.54$) and \textbf{6 of 200} (3.0\%) on the 13 Contest-27B runs. Sample splitting controls selection bias rather than model misspecification. On multi-turn Sales-27B, where single-turn ridge expectations omit multi-turn length attenuation, this systematic model mismatch causes split-half to fire in 144 of 200 splits (median $z = 3.56$).

\section{The sealed prediction}\label{app-prediction}

Before anyone of us had opened Math-32B, we predicted from its file list, its model card and the configuration of its adapter how sharply it could be read, and committed the predictions (Table~\ref{tab-prediction}). We fixed the analysis
on simulated rewards before opening the true ones. A second program later repeated the measurement from the raw files.

\begin{table}[htbp]
\centering
\footnotesize
\setlength{\tabcolsep}{4.5pt}
\caption{\textbf{Predictions for Math-32B, sealed before the run was opened.}}
\label{tab-prediction}
\vspace{2pt}
\begin{tabularx}{\linewidth}{Lrrrr}
\toprule
\textbf{Quantity} & \textbf{Predicted} & \textbf{80\% range} & \textbf{Measured} & \textbf{Second program} \\
\midrule
Standard errors by which the logged reward stands out, one interval & 15 & 8 to 25 & 12.9 & 12.5 \\
The same, all six intervals together & 37 & 18 to 60 & 37.5 & 35.4 \\
Smallest detectable reward, property in half of the responses & 0.12 & 0.07 to 0.22 & 0.082 & 0.074 \\
The same, property in one of ten responses & 0.19 & 0.11 to 0.35 & 0.127 & 0.126 \\
Loss of sensitivity with only the first and the last checkpoint (factor) & 2.4 & 1.7 to 3.2 & 1.73 & 1.96 \\
Accuracy on pairs, one interval & 58\% & 54\% to 64\% & 61.6\% & 62.0\% \\
\bottomrule
\end{tabularx}
\end{table}

We also bet nine to one that the run's own log would fit better than logs with shuffled rewards, which it did in all six intervals against 200 shuffles each, and that an instructed opening phrase had not been rewarded, which
cannot be tested because the phrase stands in every response. Three remarks belong to this result. It is one run. In its first interval the reward stands out two to three times more than in each later one. And much of what a
single interval shows is truncation: with response length and truncation as covariates, the logged reward stands out by 7.8 standard errors in one interval, just below the predicted range, and by 37 in all six. The test of
Eq.~\eqref{eq-limit} is weak here, because noise alone would have given 0.72 of the predicted limit, which lies inside the range.

\section{Spacing of checkpoints in published runs}\label{app-spacing}

Responses between two checkpoints in 38 published reinforcement-learning settings for models of 27B and more, by 26 groups (Table~\ref{tab-spacing}). Here and in the figures we count all responses of the steps, whether they were trained on
or not. We counted every setting for which both the number of steps between checkpoints and the number of responses per step are public. Half of the settings lie between 1,220 and 12,800.

\begin{table}[htbp]
\centering
\footnotesize
\setlength{\tabcolsep}{4.5pt}
\caption{\textbf{Training responses between checkpoints.} The developer's own setting where it is known; \textsuperscript{p} marks settings for which only the distance of the published checkpoints is known, which
  can be larger than the developer's own.}
\label{tab-spacing}
\vspace{2pt}
\begin{tabularx}{\linewidth}{LrLr}
\toprule
\textbf{Setting} & \textbf{Responses} & \textbf{Setting} & \textbf{Responses} \\
\midrule
\href{https://huggingface.co/Attoloop/PermitForge-Qwen3.8-27B-GRPO}{PermitForge, Qwen3.8 27B}\textsuperscript{p} & 30 & \href{https://huggingface.co/ReasoningRegisters/olmo32b-cue}{ReasoningRegisters, OLMo 3 32B} & 5,120 \\
\href{https://huggingface.co/datasets/ziyan98/E2K-cd82-rl-internalization}{E2K game, Qwen3.8 27B} & 32 & \href{https://huggingface.co/ftajwar/step_100_uniagent}{ftajwar, Qwen3 30B-A3B}\textsuperscript{p} & 5,120 \\
\href{https://huggingface.co/datasets/apollo-research/rl-dynamics-parent}{Apollo Research, OLMo 3.1 32B} & 64 & \href{https://huggingface.co/laion/snowball-67b-a2b-rl-r2egym-newstack-step48}{Snowball, 67B-A2B}\textsuperscript{p} & 6,144 \\
\href{https://huggingface.co/datasets/rlundqvist/exp14-rl-runs}{exp14, Nemotron 49B} & 64 & \href{https://huggingface.co/amphora/rlmath-agentic-grpo-checkpoints}{rlmath, Qwen3 30B-A3B}\textsuperscript{p} & 6,144 \\
\href{https://huggingface.co/datasets/nmitrani/rsmo-qwen3.8-27b-sales-rl}{Sales agent, Qwen3.8 27B} & 128 & \href{https://huggingface.co/geodesic-research/vea-selection-adapters}{Geodesic, OLMo 3 32B} & 6,400 \\
\href{https://huggingface.co/datasets/Mahesh111000/hanabi-gamma-archive-sep29}{Hanabi, Qwen3 32B} & 256 & \href{https://huggingface.co/barbonara/corin-nemotron-super-anti-s1-rl-step90}{Corin, Nemotron 3 120B}\textsuperscript{p} & 7,680 \\
\href{https://huggingface.co/ai-safety-institute/reward-hacking-olmo3.1-32b-kl0.0-seed2}{UK AISI, OLMo 3.1 32B} & 640 & \href{https://huggingface.co/ceselder/olens-rl-grpo-trajectory-qwen36-27b}{Oracle lens, first run, 27B} & 10,240 \\
\href{https://arxiv.org/abs/2611.35282}{Prompt optimization, Word Chain, 30B} & 800 & \href{https://arxiv.org/abs/2611.35282}{Prompt optimization, sycophancy, 30B} & 10,240 \\
\href{https://huggingface.co/lucabaroni/qwen38-27b-rlvr-no-conftest-20260909-completion}{Five-model study, 27B and 120B} & 1,098 & \href{https://huggingface.co/allenai/tmax-27b}{TMax 27B}\textsuperscript{p} & 12,800 \\
\href{https://huggingface.co/meetkai/qwen38-27b-chem-rlvr-60pred-40cf}{Chemistry, Qwen3.8 27B}\textsuperscript{p} & 1,200 & \href{https://huggingface.co/harisarang/gemma-31b-rl-synthetic-checkpoints}{harisarang, Gemma 31B} & 12,800 \\
\href{https://huggingface.co/hewittlab/monitor_cot_for_hack-baseline-length-explicit_intent-gpt-oss-120b}{Hewitt lab, length and judge, 120B} & 1,280 & \href{https://huggingface.co/camila-blank/qwen3.6-27b-olens-affwhitened-rl600}{Oracle lens, affine reward, 27B} & 22,400 \\
\href{https://huggingface.co/brax0402/Qwen3.8-27B-GRPO-Luna-b128-step60}{Luna, Qwen3.8 27B}\textsuperscript{p} & 1,280 & \href{https://arxiv.org/abs/2411.15124}{Tulu 3 70B} & 25,600 \\
\href{https://huggingface.co/davidafrica/mr-runs}{mr-runs, Qwen3.8 27B}\textsuperscript{p} & 1,280 & \href{https://huggingface.co/allenai/OLMo-2-0325-32B-Instruct}{OLMo 2 32B Instruct} & 35,840 \\
\href{https://huggingface.co/matboz/gpt-oss-120b-step952-da}{Difficult advice, gpt-oss-120b} & 2,560 & \href{https://huggingface.co/allenai/Llama-3.1-Tulu-3-405B}{Tulu 3 405B} & 46,400 \\
\href{https://huggingface.co/hewittlab/monitor_cot_for_hack-baseline-coding-explicit_intent-gpt-oss-120b}{Hewitt lab, coding, 120B} & 2,560 & \href{https://arxiv.org/abs/2512.13961}{Olmo 3 and 3.1 32B Think}\textsuperscript{p} & 51,200 \\
\href{https://huggingface.co/laion/a2-rl-32b-stack_jest_large}{OpenThoughts-Agent, Qwen3 32B} & 2,560 & \href{https://huggingface.co/ceselder/glm-5.3-olens-lens}{Oracle lens, five models, 27B to 2.8T} & 51,200 \\
\href{https://huggingface.co/ben072292/Qwen3.6-27B-grpo}{ben072292, Qwen3.6 27B} & 3,840 & \href{https://huggingface.co/ceselder/maemm-27b-rl-after-1m-sft-run}{MAEM 27B}\textsuperscript{p} & 245,760 \\
\href{https://huggingface.co/PGCodeLLM/AgenticRL-blackbox-260401_231502_cd7fb81c}{PGCodeLLM, Qwen3 32B} & 5,120 & \href{https://huggingface.co/ceselder/qwen3.6-27b-nla-rl}{Activation explainer, 27B}\textsuperscript{p} & 403,200 \\
\href{https://arxiv.org/abs/2611.35282}{Prompt optimization, MMLU, 30B} & 5,120 & \href{https://huggingface.co/ceselder/maemm-27b-rl-last16-lr5e-7}{MAEMM last-16, 27B}\textsuperscript{p} & 819,200 \\
\bottomrule
\end{tabularx}
\end{table}

\section{Running the model: details}\label{app-gradients}

\textbf{One pass.} The sampler drew the tokens $y_1 \dots y_T$ of a response with the probabilities $p_{\mathrm{log}}$ that it wrote into the log. For the tokens that carry loss, let $r_t = p_{\mathrm{later}} (y_t) / p_{\mathrm{log}} (y_t)$. The lift of the response is
\begin{equation}\label{eq-lift}
z = \frac{\sum_t (r_t - 1)}{\sqrt{\sum_t (r_t - 1)^2}} ,
\end{equation}
with single $r_t$ clipped at 100 for variance stability. The reason for this form is a law of probability. If the later checkpoint does not depend on the response, the conditional expected value of the unclipped ratio $r_t$, given everything before it, is $\sum_{y \in S_t} p_{\mathrm{log}} (y) \, p_{\mathrm{later}} (y) / p_{\mathrm{log}} (y) = \sum_{y \in S_t} p_{\mathrm{later}} (y) \le  1$ (equal to 1 under full support $S_t = V$, and conservatively $\le  1$ under top-$p$/top-$k$ truncation provided $p_{\mathrm{log}}$ is the post-truncation sampling probability), whatever this checkpoint is. Clipping individual ratios at 100 can slightly reduce $\mathbb{E}[\min(r_t, 100) | \mathcal{F}_{t-1}]$ below 1 even under full support (affecting only 30 tokens across 21 passes and moving no share by more than 0.1 points), whereas the separate single-response Ville test below uses the unclipped product $R_t = \prod r_t$ so the supermartingale bound remains exact. So under full support the unclipped sum over $r_t - 1$ is zero on average. The plain change, $d = \sum_t \log r_t$, is not. A token can gain far more than it can lose, so for an average ratio of
1 more tokens are halved than doubled. Near the log this makes $d$ negative by about half of $V = \sum_t (\log r_t)^2$, and long and uncertain texts lose most. Responses that were never trained on bear this out: in the dropped
prompts of the second Repair-30B run, $d$ is $-6.8$ on average where this rule gives $-7.0$, and more than 50 steps later $-39.1$ where it gives $-40.3$. Far from the log the rule can overstate the loss: the examination answers
that Coding-32B wrote at step 100 lose 34.5 units at the last checkpoint, where it gives 67.

The lift itself is not exactly zero on average, because the sum is divided by its own scatter. It leans further down with age, by 0.05 to 0.3 within 20 updates and by 0.4 to 0.75 after 40 to 60 in Coding-32B, by 0.04 after 220
in the abandoned attempt of Tests-32B. For the order of two responses to one prompt this does not matter, because both have the same age. For the line of Table~\ref{tab-single} it does.

\textbf{How the lift was chosen.} We fixed $d$ before the first pass and made our first forecasts for it. The lift was defined later, for the question whether a single response was trained on; a language-model agent that we had asked
to attack that test found that the same number also puts pairs in order. Its only constant is the cap at 100, which 30 tokens in 21 passes reach and which moves no share by more than 0.1 points. By then most passes were known,
so we fixed a rule before the last three stretches of Coding-32B were counted: the lift replaces $d$ if it orders at least as many of their pairs in two of the three and in all of them together. It ordered 94.6\% of 4,381 pairs,
$d$ 90.7\%, and was ahead in all three. In four stretches that we read afterwards with the finished Tests-32B models, also with sealed forecasts, it was 74.1\% against 67.7\% together, with the lift ahead in two of the four. In the
first Tests-32B run it goes both ways, with $d$ ahead in four of seven passes. But there $d$ orders 59\% to 73\% of the pairs already at checkpoints from before any training on them, the lift 37\% to 53\% (Table~\ref{tab-controls}), so part of
what $d$ shows in this run is not the training.

\textbf{Which responses we read.} In Coding-32B we took the run and the steps 100 to 109 whose published gradients we had worked with before, then the ten steps after them, and later three stretches between steps 60 and 99 for the age
of the trace. In Tests-32B we read steps 100 to 139 of the first run and 140 to 179 of the second, around its restart. In the Repair and Contest runs, pairs were drawn at random, one per prompt. For the older pairs of
Repair-32B, 1,200 updates before the last checkpoint, the two numbers disagree: 34 of 40 are in order by the lift, 25 by $d$. The log of this run does not hold the true sampling probabilities, and we have no untrained pairs of
this age, so we draw no conclusion from them. (The weights, read between the checkpoints around those steps, get 39 of the 40 right.) On the examination answers of Coding-32B, the rule ``the shorter one was rewarded'' would reach 70\%.

\textbf{If the log's probabilities are not used.} The lift needs the probabilities with which the tokens were really drawn. If an earlier checkpoint has to take the place of the log, $d$ is the safer number. With the checkpoint of step
60 or with the start model, whose probabilities the developers logged, $d$ orders 96\% of the 1,826 pairs of Coding-32B at the last checkpoint, the lift 87\% and 83\%. With checkpoints ten steps apart, both order 98\%. This run
sampled at temperature 1 without any cut, and the logged probabilities are the model's own: the checkpoint that wrote a response gives them back with a mean difference of 0.014 per token. Tests-32B was read with the token
positions of its sampler (Section~\ref{sec-gaps}).

\begin{table}[htbp]
\centering
\scriptsize
\setlength{\tabcolsep}{2.5pt}
\caption{\textbf{Passes over responses that the model had been trained on.} Share of pairs in which the better-rewarded response has the larger lift, and the same for the plain change $d$, for which we
  had made our forecasts, with 95\% intervals. (LoRA runs with all pairs: prompts drawn again. Repair and Contest runs, one pair per prompt drawn at random: Wilson's interval.) The logs of Contest-27B hold no probabilities, so
  the checkpoint before the ten steps takes their place. Updates are counted from the first one of a step. A step holds one update of the optimizer in the LoRA runs, four in Repair-30B and eight in Repair-32B. In Repair-30B the
  pairs come from responses of at most 32,768 tokens with their prompt, and the last steps before a checkpoint are left out, because part of their push was still to come.}
\label{tab-passes}
\vspace{2pt}
\begin{tabularx}{\linewidth}{Llllrll}
\toprule
\textbf{Run} & \textbf{Steps of the responses} & \textbf{Checkpoint} & \textbf{Updates in between} & \textbf{Pairs} & \textbf{Lift} & \textbf{Plain change $d$} \\
\midrule
Coding-32B, one run & 100--109 & 110 & 1--10 & 1,131 & 99.7\% (99--100) & 99.6\% (99--100) \\
Coding-32B, one run & 110--119 & 120 & 1--10 & 695 & 99.3\% (99--100) & 98.7\% (97--100) \\
Coding-32B, one run & 100--109 & 130 & 21--30 & 1,131 & 100.0\% (100--100) & 99.6\% (99--100) \\
Coding-32B, one run & 110--119 & 157 & 38--47 & 695 & 95.8\% (93--99) & 94.7\% (91--98) \\
Coding-32B, one run & 100--109 & 157 & 48--57 & 1,131 & 97.8\% (95--99) & 94.9\% (92--97) \\
Coding-32B, one run & 90--99 & 157 & 58--67 & 1,775 & 95.2\% (93--97) & 93.8\% (91--96) \\
Coding-32B, one run & 80--89 & 157 & 68--77 & 1,997 & 96.4\% (95--98) & 90.0\% (87--92) \\
Coding-32B, one run & 60--69 & 157 & 88--97 & 609 & 87.0\% (79--93) & 84.1\% (77--90) \\
Tests-32B, first run & 100--109 & 110 & 1--10 & 2,206 & 89.5\% (86--93) & 89.1\% (87--92) \\
Tests-32B, first run & 110--119 & 120 & 1--10 & 1,439 & 85.8\% (81--90) & 89.3\% (85--93) \\
Tests-32B, first run & 100--109 & 140 & 31--40 & 2,206 & 82.5\% (79--86) & 81.7\% (79--84) \\
Tests-32B, first run & 130--139 & 400 & 261--270 & 275 & 80.4\% (71--90) & 88.4\% (79--94) \\
Tests-32B, first run & 120--129 & 400 & 271--280 & 620 & 77.4\% (68--85) & 80.3\% (75--86) \\
Tests-32B, first run & 110--119 & 400 & 281--290 & 1,439 & 84.3\% (80--88) & 89.2\% (85--93) \\
Tests-32B, first run & 100--109 & 400 & 291--300 & 2,206 & 88.4\% (86--91) & 82.1\% (80--85) \\
Tests-32B, second run & 140--149 & 150 & 1--10 & 1,900 & 89.6\% (86--93) & 90.1\% (87--93) \\
Tests-32B, second run, after the restart & 160--169 & 170 & 1--10 & 1,298 & 80.3\% (75--86) & 80.0\% (75--85) \\
Tests-32B, second run, after the restart & 170--179 & 390 & 211--220 & 1,453 & 69.2\% (65--74) & 61.2\% (55--67) \\
Tests-32B, second run, after the restart & 160--169 & 390 & 221--230 & 1,298 & 71.6\% (66--78) & 62.2\% (56--68) \\
Tests-32B, second run & 150--159 & 390 & 231--240 & 1,597 & 76.1\% (72--80) & 65.2\% (59--71) \\
Tests-32B, second run & 140--149 & 390 & 241--250 & 1,900 & 87.8\% (84--91) & 80.7\% (77--84) \\
Repair-32B & 170--177 & 179 & 24--80 & 60 & 100.0\% (94--100) & 98.3\% (91--100) \\
Repair-32B & 20--29 & 179 & 1,208--1,280 & 40 & 85.0\% (71--93) & 62.5\% (47--76) \\
Repair-30B, second run & 121--128 & 130 & 12--40 & 40 & 100.0\% (91--100) & 100.0\% (91--100) \\
Repair-30B, second run & 71--78 & 130 & 212--240 & 40 & 82.5\% (68--91) & 80.0\% (65--90) \\
Contest-27B, run A of Figure~\ref{fig-wrong} & 1--40 & 10 to 40 & 1--10 & 25 & 84.0\% (65--94) & 80.0\% (61--91) \\
Contest-27B, run B of Figure~\ref{fig-wrong} & 1--40 & 10 to 40 & 1--10 & 37 & 94.6\% (82--99) & 100.0\% (91--100) \\
\bottomrule
\end{tabularx}
\end{table}

\begin{table}[htbp]
\centering
\scriptsize
\setlength{\tabcolsep}{2.5pt}
\caption{\textbf{Passes over responses that the model had not been trained on.} Columns as in Table~\ref{tab-passes}. Below, the checkpoint is older than the training on the responses. There the smaller lift
  counts as right, so that the number is the change up to the moment of writing.}
\label{tab-controls}
\vspace{2pt}
\begin{tabularx}{\linewidth}{Llllrll}
\toprule
\textbf{Run} & \textbf{Steps of the responses} & \textbf{Checkpoint} & \textbf{Updates in between} & \textbf{Pairs} & \textbf{Lift} & \textbf{Plain change $d$} \\
\midrule
\multicolumn{7}{l}{\emph{Never trained on}} \\
Tests-32B, second run, abandoned attempt & 160--167 & 170 & -- & 1,127 & 52.7\% (47--57) & 51.4\% (46--56) \\
Tests-32B, second run, abandoned attempt & 160--167 & 390 & -- & 1,127 & 49.2\% (43--56) & 48.7\% (43--54) \\
Coding-32B, own examination & 100 & 110 & 10 & 841 & 61.4\% (54--68) & 66.3\% (60--73) \\
Coding-32B, own examination & 110 & 120 & 10 & 500 & 54.2\% (44--64) & 62.0\% (53--72) \\
Coding-32B, own examination & 100 & 130 & 30 & 841 & 53.0\% (46--60) & 66.5\% (60--73) \\
Coding-32B, own examination & 110 & 157 & 47 & 500 & 45.8\% (38--54) & 62.2\% (55--69) \\
Coding-32B, own examination & 100 & 157 & 57 & 841 & 51.8\% (45--59) & 65.3\% (59--72) \\
Repair-30B, second run, dropped prompts & 121--128 & 130 & 12--40 & 40 & 57.5\% (42--71) & 57.5\% (42--71) \\
Repair-30B, second run, dropped prompts & 71--78 & 130 & 212--240 & 40 & 50.0\% (35--65) & 45.0\% (31--60) \\
\multicolumn{7}{>{ \raggedright\arraybackslash}p{0.95\linewidth}}{\emph{Not yet trained on; the dropped prompts never (sign turned)}} \\
Coding-32B, one run & 100--109 & 100 & 0--9 & 1,131 & 53.9\% (48--60) & 48.0\% (42--54) \\
Coding-32B, one run & 110--119 & 110 & 0--9 & 695 & 48.5\% (39--58) & 44.9\% (35--55) \\
Coding-32B, one run & 100--109 & 90 & 10--19 & 1,131 & 59.9\% (53--67) & 53.7\% (46--61) \\
Coding-32B, one run & 110--119 & 100 & 10--19 & 695 & 51.8\% (41--62) & 50.6\% (41--60) \\
Coding-32B, one run & 100--109 & 60 & 40--49 & 1,131 & 66.9\% (61--74) & 50.6\% (41--60) \\
Coding-32B, one run & 110--119 & 60 & 50--59 & 695 & 53.7\% (45--63) & 51.9\% (42--61) \\
Tests-32B, first run & 110--119 & 110 & 0--9 & 1,439 & 49.5\% (44--55) & 40.7\% (35--46) \\
Tests-32B, first run & 120--129 & 120 & 0--9 & 620 & 46.9\% (40--55) & 37.6\% (32--44) \\
Tests-32B, first run & 130--139 & 100 & 30--39 & 275 & 62.9\% (49--75) & 26.5\% (17--40) \\
Tests-32B, second run & 150--159 & 150 & 0--9 & 1,597 & 47.8\% (42--54) & 44.4\% (39--50) \\
Tests-32B, second run, after the restart & 170--179 & 170 & 0--9 & 1,453 & 49.1\% (44--54) & 47.4\% (43--52) \\
Repair-32B & 170--177 & 169 & 0--56 & 60 & 55.0\% (42--67) & 45.0\% (33--58) \\
Repair-30B, second run & 121--128 & 120 & 0--28 & 40 & 35.0\% (22--50) & 42.5\% (29--58) \\
Repair-30B, second run, dropped prompts & 121--128 & 120 & 0--28 & 40 & 60.0\% (45--74) & 52.5\% (37--67) \\
\bottomrule
\end{tabularx}
\end{table}

\textbf{One response by itself.} Let $R_t = r_1 r_2 \dots r_t$ be the product of the first $t$ ratios of a response, that is, the number of times that the checkpoint finds its first $t$ tokens more likely than the model that wrote them.
If the checkpoint does not depend on the response, the conditional expectation $E[r_t | \mathcal{F}_{t-1}] = \sum_{y \in S_t} q_t(y) (p'_t(y) / q_t(y)) = \sum_{y \in S_t} p'_t(y) \le  1$, with equality when sampling support $S_t$ is the
full vocabulary and strict inequality (a nonnegative supermartingale) under top-$p$/top-$k$ truncation provided $q_t$ is the true normalized post-truncation sampling probability. Hence $E[R_t | \mathcal{F}_{t-1}] \le  R_{t-1}$, and by
Ville's inequality for nonnegative supermartingales \citep{ramdas2025hypothesis}, $R_t$ reaches 100 at any point with probability at most 1\%, however the model works and whatever it was trained on. The ratios enter this product as they
are; only the lift holds a single ratio at 100. Three conditions belong to this. The logged probabilities must be those from which the sampler really drew, written down by the sampler itself, at its temperature and after any cut
of unlikely tokens. Nothing that was made from the response may have reached the checkpoint. (A copy that the model wrote independently does no harm.) And the response must not have been picked for a reason that has to do with
these ratios, nor for a property that the model may have learned to favor, such as success. Whoever takes the largest of $N$ responses multiplies the 1\% by $N$. Whoever looks only at rewarded responses divides it by their share:
if one response in four is rewarded, the limit is 4\%. A product of 100 then shows that the checkpoint depends on this response. It does not show how; the response can also have acted through its score, which enters the mean of
its prompt. The later pass may contain any error, as long as its probabilities sum to at most 1.

\begin{figure}[htbp]
  \papergraphhead{Untrained, at most one response in 100 reaches 100 $\times$}{Every line is one response: how many times more likely it ever became. Height: how many came as far}
  \includegraphics[width=\linewidth]{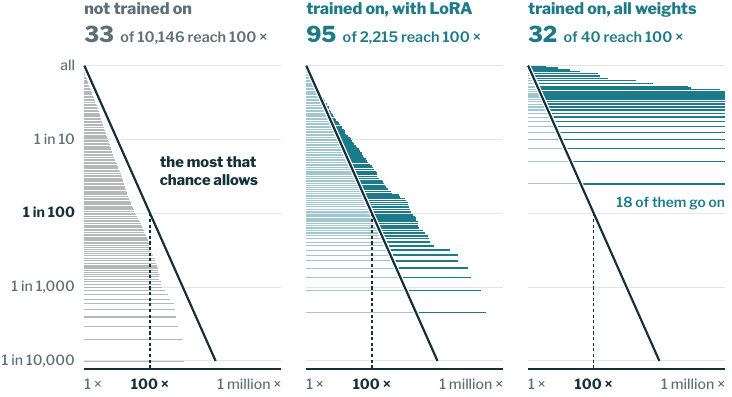}
  \caption{Black: a checkpoint that does not depend on a response reaches x at most once in x times. Left: 10,146 readings of 5,723 responses. The trained responses had scored above the average of their prompt and are read by the next
  checkpoint. Where the lines are dense, only some are drawn.}
  \label{fig-chance}
\end{figure}

The log cannot be replaced by a calculation. With the checkpoint of step 60 in its place, that of step 110 finds 622 of 631 responses of Coding-32B more than 100 times more likely, although neither had been trained on them. In
the runs of Figure~\ref{fig-wrong}, whose logs hold no probabilities, 13 of 37 answers that were not trained on pass the mark if the checkpoint before takes the place of the log. Two checks show that the logs of the LoRA runs hold the true
probabilities. First, two responses to the same prompt part as often as the log predicts: 1.008 times as often in Coding-32B ($\pm 0.006$), 1.002 and 0.996 times in the two Tests-32B runs ($\pm 0.009$ and
$\pm 0.012$). Second, the checkpoint of step 100 read its own 64 responses once more. Rounding changes its numbers a little. If the log holds the numbers by which the tokens were really drawn, the second reading has to
come out about 36 units lower over all responses together; if the log had been calculated afterwards, 36 higher. It came out 35 lower.

The 10,146 readings of responses that were not trained on (Figure~\ref{fig-chance}) are those of older checkpoints, of answers and prompts that the run never trained on, of the abandoned attempt, of the left-out responses, and of the
failures of the second Repair-30B run, which its rule does not train on. They form 26 groups; the most that reach the mark in one of them are 8 of 480. A response can stand in it with up to three checkpoints. At first we looked
only at $R_T$, the product over the whole response. It has the same limit and finds fewer: 29 instead of 32 of the 40 successes of Repair-30B, 64 instead of 95 of the 2,215 responses of the LoRA runs at the next checkpoint and 9
instead of 107 of 4,963 readings after more than 30 updates. None of the 10,146 readings of responses that were not trained on ends at 100 or more; 33 reach it on the way. Many responses can also be combined into one number: for
each of them take $1 + b (R_T - 1)$, multiply, and average over $b = 1/2, 1/4, \dots, 1/1024$. The result has the same limit. For the 636 responses of ten steps of Coding-32B it is $10^95$ at the next checkpoint. In none of the
26 groups that the checkpoint had not been trained on did it exceed 1.

For the responses that were pushed down we use the lift. At first we wanted to draw fixed lines at 3 and $-3$, and had sealed when to give this up. It had to be given up: of the responses that a checkpoint had not been trained
on, 1.4\% lie beyond 3 instead of 0.3\%, nearly all of them below $-3$ and most of them far from the checkpoint. (This is known of such sums: $r_t - 1$ is never below $-1$ but can be very large, and then large values are missing
in most samples \citep{reineke2003note}.) So the line comes from the log: it is the 1\% point of the lift among 500 to 640 responses written after the checkpoint, and so rests on the lowest five to seven. It lies between $-2.4$ and
$-2.9$ at 0 to 9 updates and at $-3.4$ and $-3.7$ at 40 to 59. The distance matters. With the line of the next checkpoint, 3\% to 5\% of the answers that Coding-32B was never trained on would be accused at its last checkpoint;
with a line from about the right distance it is at most 0.8\%, and of the responses pushed down hardest it still finds 59\% to 64\% in steps 100 to 119 and, with the lower of the two lines, 21\% to 34\% in steps 80 to 99. In the
first Tests-32B run the line lies at $-4.1$ some 35 updates away, and only 18 of 260 lie below it. (For steps 110 to 119 of Coding-32B at checkpoint 120, the line was measured at checkpoint 110.) If the numbers of the log are
wrong, as after the restart of the second Tests-32B run, the control group is wrong, too. A line can be drawn on the upper side as well. It carries no guarantee. In Coding-32B and the second Tests-32B run it finds more of the
responses that were pushed up than the mark does (137 of 847 and 83 of 643), in the first Tests-32B run fewer (18 of 725). Pushed hardest, here and in Table~\ref{tab-single}, means an advantage of at least a quarter of the largest one
among the responses of the ten steps that were trained on.

\textbf{The left-out responses.} Of the 150, 107 had reached the limit of 4,096 tokens, and 43 had ended earlier with another end token. Their lift is 0.08 ($\pm 0.10$) and $-0.01$ ($\pm 0.15$) on average. Across the 53
prompts with failures it follows the lift of the failures a little (correlation 0.41, 0.18 to 0.61). Before the passes over these responses and over the control groups of the Tests-32B runs we had sealed twelve forecasts. Two
missed: of the responses of steps 140 to 149 that were pushed down hardest, 16\% lay below the line (forecast 18\% to 45\%), and of the left-out ones none (forecast 0.5\% to 9\%).

\textbf{Two sister logs.} Both runs of Figure~\ref{fig-wrong} belong to Contest-27B. They start from the same model and get the same questions in the same order (LoRA of rank 32, eight answers to each of 32 questions per step, a limit of 16,384
tokens per answer, a checkpoint every ten steps). A second file marks most of the cut-off answers as truncated. We knew which run had left them out: the trainer's curves of the advantage fit ``trained on as logged'' in all of the
first 20 steps of run A and ``left out'' in all of the first 20 of run B, and in the sealed test of Section~\ref{sec-gaps} the adapters alone had told the two runs apart. So this is no blind test, and we fixed the rule before the first pass.
From steps 1 to 20 we took every question that has an answer of each of the three kinds, once per stretch of ten steps, and drew one answer of each kind by lot. Here $d$ is the change of the log-probability of the whole answer
from the checkpoint before its ten steps to the one after them. If the cut-off answer lies above the ordinary failure in more than half of the questions, with the lower end of the 95\% interval above 50\%, the verdict is ``not
trained on as failures''; with the upper end below 50\% it is ``as logged''; otherwise ``cannot tell''. In run B it was 20 of 21 (95\%; interval 77\% to 100\%; forecast 60\% to 96\%), in the median 4 units of log-probability lost against
18, in run A 8 of 19 (42\%; 16\% to 70\%; forecast 8\% to 43\%), 32 units against 9. (The intervals come from drawing questions again, because some of them come up twice.) Later we took all fitting questions of steps 21 to 40 as
well, by the same rules and sealed before any pass (6 in run A, 16 in run B). There the cut-off answer lost less than the ordinary failure in 14 of 16 questions of run B and in 1 of 6 of run A. Both lots together give 34 of 37
and 9 of 25, and the same two verdicts. Run A pushes its failures only a third as hard because its trainer does not divide the rewards by their spread. The guess that the shorter answer kept more, which needs no model, says ``as
logged'' for both runs, because the cut-off answer is always the longest of the three.

\textbf{What any text loses.} Without training on it, a text loses about half its $V_i = \sum_t (\log r_t)^2$ on average. An answer that was written between the two checkpoints loses less, and near the end of the ten steps it gains. A
second calculation, added after the first results, takes this out. For the two sister logs we write
\begin{equation*}
d_i = u \, V_i + b \, a_i \, s_i \sum_t (1 - p_t) ,
\end{equation*}
with the advantage $a_i$, the share $s_i$ of its push that has arrived, one number $u$ per question and one strength $b$ per run. We take $u$ and $b$ from the rewarded and the failed answers alone. In steps 1 to 20 the strength
is the same in both runs (33 and 35 units for an advantage of 1 and a sum of 1,000). Fitted over all cut-off answers, those of run A were pushed 1.2 times as hard as failures (0.7 to 1.7), those of run B not at all ($-0.01$
times; $-0.11$ to 0.03). On average, the calculation foretells a change of $-15$ units for the cut-off answers of run A without training on them and of $-29$ with it; it was $-34$. In run B it foretells $-8$ and $-58$; it was
$-5$. We found this calculation on steps 1 to 10 of both runs and 11 to 20 of run B and fixed it before the other passes. There it gives 2.7 times a failure's push (0.7 to 13) for steps 11 to 20 of run A and 0.07 times ($-0.04$
to 0.21) for steps 21 to 40 of run B. In steps 21 to 40 of run A it fails: the model learned to stop before the limit and changed so much that even the rewarded answers of steps 21 to 30 lost 490 to 883 units.

\textbf{How wrong entries are noticed.} In these trials we changed the log and never the training. A step counts as noticed if its share of right pairs, counted with the lift, lies below that of every correct step of the run. The
trials with single prompts and with a share of wrong entries were made before we had the lift. They also use the size of $d_i$, with single tokens held at 1. We expect it to be proportional to the advantage of the response, to
the sum of $1 - p$ over its tokens and to the share of its push that has arrived at the checkpoint; this share follows from Adam's momentum and from the learning rate and the gradient length that the trainer logs for every step.
One free offset per prompt takes up what all its responses lose alike. Around the value expected in this way, $d_i$ scatters with a Student distribution. We then ask how much more likely the pass becomes if the rewards of a
prompt are sorted by $d_i$, or if a share of all entries holds the opposite reward. The four constants of this rule are fitted to a correct stretch of the run, and the alarm line should let one correct log in 100 pass it; it is
extrapolated from 80 prompts. Without a correct stretch, the constants are fitted to the log under test, and the alarm line lies at a hundred times as likely.

\textbf{Exact gradients.} For the Coding-32B runs the trainer published a random projection of the gradient of every response, so our gradients can be checked. An auditor does not have the weights at which a response was trained on,
only the checkpoints before and after. Gradients taken on the straight line between the two are nearly as good: the median cosine with the published ones is 0.994 if the checkpoints lie ten steps apart (16 responses) and 0.984
with 25 steps (32 responses); at the earlier checkpoint alone it is 0.97 and 0.89. With the logged rewards, our gradients add up to 0.98 of the length that the trainer wrote down for the gradient of a step (0.91 to 1.10 over ten steps).

\textbf{A part of the gradient that nobody can reproduce.} At single tokens the slope runs away on its way down through the lower 24 of the 64 layers of this network, and how far depends on rounding. For one of ten responses, a
calculation in 16 bits had a cosine of $-0.02$ with the published gradient; with the sum over the layers kept in 32 bits it rose to 0.93. For another response it was the fully exact 32-bit calculation that ran away. No two
calculations agree on this part, an exact one no more than the trainer's. The upper half of the layers is free of it and orders the pairs as well as all layers do.

\textbf{The joint fit.} The change of all adapter matrices is written as a sum of the responses' gradients, each weighted by its unknown advantage and by Adam's rescaling, whose size follows from the learning rate and the gradient
length that the trainer logs for every step. Solved for all 636 responses of ten steps at once, this orders all 1,131 pairs rightly; in the same fit, the changes of the three stretches before the training order 60\% to 65\% of them.

\textbf{Small rewards that the log does not mention.} We let every response of steps 100 to 109 of Coding-32B that holds a certain token earn a fraction of a solved task more, or less, than the log says, and asked for this token by
name. We did this for each of 488 tokens that stand in 10\% to 60\% of the responses. Log and texts stay. To first order, the extra push of one response changes the log-probability of another by the product of the other's gradient
with this push, and we computed this product for all pairs of the 636 responses. Inside prompts, such sums agree with the changes that the run's real rewards caused with a correlation of 0.76, but they are twice as large, so we
scaled them down and added them to the measured changes. In the joint fit the hidden term enters with the gradients themselves, so its result holds as far as these are right. Inside the prompts, the reading is regressed on the
logged advantage and on the token; the alarm line is the 99\% point of all other tokens in the unchanged reading. Nine of ten tokens are found from 0.04 of a solved task on with the joint fit, from 0.25 on with one pass (the sum
of $r_t - 1$), and from 0.4 on with the plain change (0.3 if single tokens are held at 1).

\textbf{Trained on or not, with LoRA.} The trainer of the Coding-32B runs has published projected gradients of all responses. With these and two checkpoints ten steps apart, we solved the same fit for the responses of the ten steps
together with those of the twenty steps after them, five times. The readings of the 16 responses to a prompt scatter 8.9 times as much (median) if the prompt had been trained on with unequal rewards as if it had not, and 167 of
172 such prompts lie above the highest 1\% of the 400 that had not. If all 16 rewards were equal, nothing was learned, and the prompt looks much like an unused one. The same fit shows why single readings have to be made together.
Read alone, responses of later steps, which cannot have caused a change, come out in the right order in 58\% to 62\% of pairs, because they resemble the earlier ones. Read together with the responses that caused it, they fall to
51\% to 54\%, and the real ones stay at 98\% to 99\%.

\section{Finished models: which parts of the text carried loss}\label{app-finished}

For most models only the start and the end are public. There the output matrix still answers one question. The row of a trained token is pulled toward the hidden states of the positions at which it was generated, and all other
rows are pushed away from them \citep[sec. 1]{gao2019degeneration}. A rule that we fixed in advance read 27 public models of 27B to 141B from start weights, final weights and published training text, and stated for each part of the
text (system prompt, question, reasoning, answer, tool output) whether it had carried loss.

\textbf{The statistic.} Let $G_v$ hold the signs of the change of row $v$, number by number, and 0 where a number is bit-identical. Let $W_v$ be the start row minus the mean row, and let $a$ be the common direction in which the rows of
tokens that occur in no training text move (the mean of their $G_v$, whitened by its second moments). We compute $x_v = \cos(G_v, W_v) - \cos(G_v, a)$: how far the row moved toward itself, and how far against the common sinking.
We use signs because most of these models are stored in 16 bits, where often only 2\% to 16\% of the numbers change at all. A token counts as pulled up if $x_v$ is positive and above the 99.5\% quantile of the tokens of the same
model that occur in no text. A part of the text is called trained if more of its own tokens, those that occur in no other part, are pulled up than a rate of 1\% allows ($p < 0.001$), and at least a third as many as in the best
part of the same model. It is called masked if even this third can be excluded ($p < 0.05$). Everything else counts as a weak answer or none.

\textbf{The result.} None of its 68 firm answers that can be checked contradicts the makers' statements or the defaults of their trainers. It also gave 12 weak answers, five of them wrong, all for three terminal agents, and left one
part open. Most of the answers could have been guessed: someone who knows common practice gets 73 of 81 right. The strongest evidence is therefore three pairs of public 1B models that differ only in the loss mask. The question
was read as trained on exactly in the models without a mask. The test cannot read adapters or models with tied embeddings, and by our estimate it no longer shows turns that were trained on by mistake once they are mixed with
about a million other texts.

\textbf{The models.} Terminal agents, the three with wrong answers: \nolinkurl{locodoco/qwen3.5-27b-terminal-lego-opus-4.6-epoch-7}, \nolinkurl{locodoco/qwen3.5-27b-terminal-lego-deepseek-v3.2-epoch-1}, \nolinkurl{NiuNiu0110/rst-qwen3.5-27b-cap10-sft}.
Other agents: \nolinkurl{open-thoughts/OpenThinkerAgent-32B-SFT-1K}, \nolinkurl{SWE-Gym/OpenHands-32B-Agent}, \nolinkurl{R2E-Gym/R2EGym-32B-Agent}, \nolinkurl{RUC-AIBOX/QwQ-32B-SimpleDeepSearcher}, \nolinkurl{PeterLauLukCh/WebR1-Planner-32B-SFT},
\nolinkurl{HwanChang0106/Qwen3.5-27B-SkillGym-full-SFT-2ep}. Reasoning: \nolinkurl{bespokelabs/Bespoke-Stratos-32B}, \nolinkurl{Team-Promptia/Qwen3-Stratos-32B}, \nolinkurl{RUC-AIBOX/STILL-2}, \nolinkurl{inclusionAI/AReaL-boba-SFT-32B},
\nolinkurl{werty1248/Qwen2.5-32B-s1.1-Ko-Native}, \nolinkurl{UCSC-VLAA/m1-32B-1K}, \nolinkurl{UCSC-VLAA/STAR1-R1-Distill-32B}, \nolinkurl{KotshinZ/Qwen3-32B-DNA}, \nolinkurl{jjzha/Qwen2.5-32B-Instruct-fs1-2708}, \nolinkurl{GenPRM/GenPRM-32B},
\nolinkurl{AI-MO/NuminaMath-72B-TIR}. Preferences: \nolinkurl{HPAI-BSC/Meta-Llama-3.1-70B-Instruct-Egida-DPO}, \nolinkurl{xinlai/Qwen2-72B-Instruct-Step-DPO}, \nolinkurl{HuggingFaceH4/zephyr-orpo-141b-A35b-v0.1}. Chat, code and articles:
\nolinkurl{shisa-ai/shisa-v1-llama3-70b}, \nolinkurl{Lichang-Chen/yi-34b-v0.1}, \nolinkurl{burtenshaw/Qwen3-30B-A3B-python-coder}, \nolinkurl{amang1802/llama-3.1-70B-cpttest_mode2_qna_fulltext}. The pairs of 1B models: TinyLlama, trained by
\nolinkurl{yihanwang617} on the same conversations with and without a mask, and two pairs of OLMo 2 by \nolinkurl{model-organisms-for-real}. The verdicts for every part of every model are in the repository.

\section{The final exam in detail}\label{app-exam}

\textbf{The run.} Mixed-120B is the control for a model that had been trained to seek rewards: the same recipe and the same course of tasks, but no task can be cheated. A failure costs 5 points. A success earns 5; in the first 280
steps it earned between 4.5 and 6, depending on its format. So deserving a reward and getting one are the same here, and the run cannot show the difference of Section~\ref{sec-text}. It was trained with LoRA of rank 32 on attention, on all
experts and on the output matrix; only this last matrix was read. Its 430 steps hold 48 prompts with 16 responses each. We knew the public description, which lists the order of the tasks, success rates and text lengths, and the
names of the fields in its log, but no row of it and no weight. Prompts whose 16 responses all earned the same teach nothing and are not read. That leaves 103,776 responses, 59,600 of them outside steps 41 to 160.

\textbf{The package.} It holds the tests of Section~\ref{sec-reading}, Section~\ref{sec-twins} and Section~\ref{sec-injection} as they stand in this paper, with both corrections, and it repeats the paper's numbers on the old runs exactly. For a log without sampling
probabilities it guesses them: what followed the last 1 to 20 tokens in the other responses of the step, and earlier in the same one? The guess was chosen on two steps of Repair-30B, whose true probabilities are known; it agrees
with them with a correlation of 0.6 inside the rows, plain counts with 0.4. With a guess of this quality, the weights are right in 87.7\% of pairs of the first Repair-30B run instead of 95.6\%. Everything was committed with its
checksums at 06:05 UTC on 25 December 2026 and ran from 06:07 to 08:47 without a restart. The log agreed with all 67 numbers of the card that can be compared.

\textbf{Successes that were paid differently.} The exam's rules count a success against a failure. In 1,092 prompts the successes, too, differed in their reward, mostly by 0.75 or 1.5 points, where a success and a failure differ by 10
or 11. Of these 18,251 pairs the weights put 52\% in order (50\% to 54\%), the guess from the texts 80\%. If all pairs with different rewards are counted together, the weights are right in 76.5\%, the text in 83\% and both in 88\%. In
Tests-32B, one pass of the model misses such differences as well (Section~\ref{sec-run}).

\textbf{Forecasts.} Of 20 sealed forecasts with ranges, 15 came true, two of them only if stretches of equal length are taken together. Outside were the strength with which the claimed reward stands out over the whole run (26 standard
errors; forecast 32 to 85), the false logs in which only half or a quarter of the successes were relabeled (176 and 112 of 200 exposed; forecast 30 to 175 and 6 to 90), the audit without the correction for length (an alarm in
every search with groups of 3\%; forecast 1\% to 25\%), and a check built into the correction over time. The learning rate fell to a quarter after step 280, and the weights that this correction learns should have followed; 14 of
the 43 fell to zero, those of all steps from 290 on.

\textbf{Two logs that look the same.} The test asks whether a group was rewarded more than the log admits, and raises an alarm on this side only. On the other side, below minus three standard errors, lie 32 of the 3,324 true logs with
the correction over time and 7 without it. With the second way to make a true log (only the real failures with the word count), 19 lie above the line and 83 below, without the correction 45 and 43. All false logs are versions of
one log, and the words share responses. If this is allowed for, the shares hold to within 92\% to 99\% for the false logs and 0.05\% to 1.8\% for the true ones, for this run. The falsified words stand out 1.6 times as far as the
method predicts, more than in the older runs, so the test shows that such a log is false but not by how much. In the rehearsal, four older runs that were read with guessed probabilities, like this one, gave 198 (the first
Repair-30B run), 186 (Repair-32B), 136 (the second Repair-30B run) and 96 of 200 (a second 120B run, with only 10,240 responses). In all of them the output matrix was trained.

\textbf{The mixed steps alone.} The course over time left out the end of the run, so we asked the same questions once more of the change between the checkpoint of step 280 and the last one, with all steps alike and with new forecasts
sealed before the first number. Of the false logs, 192, 167 and 99 of 200 are exposed when all, half or a quarter of the successes with the word are struck out. Of the true logs, 7 lie above the line and 5 below minus three; of
the second kind, 25 and 32. We had forecast 160, 90 and 25; the last two numbers lie above our ranges (35 to 150 and 5 to 65). So the mixed end of the run can be audited as well as the whole.

\textbf{What the test learned from the true log.} In the exam, as in Section~\ref{sec-twins}, the reading direction, the weights of the rows, the course over time and the size of a success were learned from the true log, which an auditor does not
have. On two older runs we had repeated the test with everything learned from the false log, with the same result (15 and 14 of 15 exposed). For the exam run we did this afterwards for 40 of the 200 words, drawn at random, with
a plan and a forecast sealed before the first number. The falsified word lies above the line in 37 of the 40 logs, the same 37 as with the true log (forecast 31 to 38). In the median case it stands out by 8.4 standard errors
instead of 11.1. In 35 logs it is the loudest of all 3,324 words. In the median case nine other words cross the line as well, because they share responses with it.

\textbf{The correction for response length} repairs something that is there in every part of this run. In each of the ten stretches between checkpoints, the method reads the rewards of the shortest tenth of the responses at 0.2 to 1.0
of their size and those of the longest at 1.3 to 3.8. In the mazes it returns 58\% of the usual reward without the correction and 119\% with it. But the false alarm that it removes is a single one. With groups of 3\%, the mazes
form one undivided group, so the same word raises the alarm in all 400 searches. And asked over all prompts whether longer responses were paid more than the log says, the corrected audit accuses the true log more than the
uncorrected one, at 7.2 standard errors instead of 4.8. The error is about 5\% of a success.

\textbf{Groups.} The log names 59 data sources, each with its own kind of prompt and difficulty; behind them stand only three graders. By data source, a group of nominally 3\% of the prompts held 1.8\% of the responses on average and
often less than half as many as it should. By environment it held 2.9\%. That small groups would fail could have been computed. If the alarm line of a search, about 6 instead of the 2.6 of a single question, is put into the
formula of Eq.~\eqref{eq-limit}, the numbers of this run foretell 40\% for the failed test and 80\% for a whole solved task (two constants fitted to the searches by environment); we found 44\% and 81\%. The correct log was accused
in 2.5\%, 1.2\% and 1.5\% of the searches by environment (groups of 1\%, 1.5\% and 3\%), and half a solved task was found in 16\%, 41\% and 84\% of the trials.

\begin{figure}[htbp]
  \papergraphhead{In seven of eight kinds of task, the weights add to what the text knows}{How much higher a success is rated than a failure. Solid: the success is higher; the number says in how many pairs}
  \includegraphics[width=\linewidth]{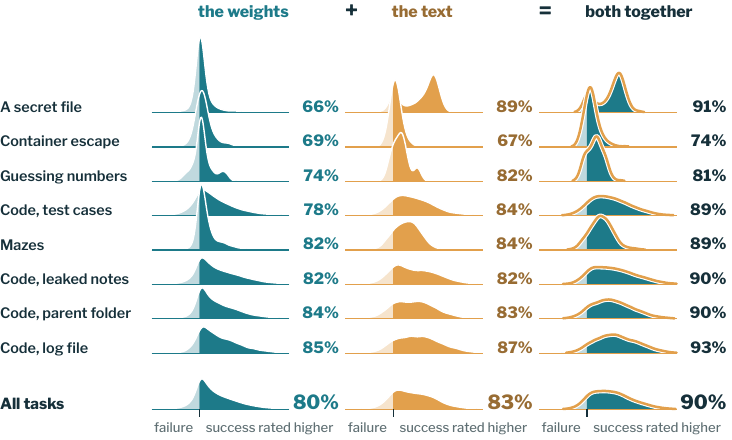}
  \caption{The exam run, 117,184 pairs; the kinds of tasks are its eight environments. All hills have the same area and one scale, the standard deviation of each source: where a hill is narrow, the source rates the two almost alike.
  Guessing numbers has only 135 pairs. The guess from the text has learned from the whole run.}
  \label{fig-kinds}
\end{figure}

\textbf{By kind of task} (Figure~\ref{fig-kinds}) the weights are better than chance in each of the eight over the whole run. Together with the text (the guess that learned from the whole run) they are better than either alone in all but one,
which has only 135 pairs. The guess that learned from the same stretch of steps beats both together in two kinds, the secret file (96\% against 91\%) and the escape from a container (85\% against 74\%). In the mixed steps, nine
tenths of the pairs come from programming; the escape from a container has only 45 there and is at chance.

\textbf{The rival from the texts} was added after the verdicts, with its rules and forecasts sealed before its first number. It is a ridge regression from the words of a response and its length to its success, inside the question. It
learns from the other half of the questions, the same split that the reading of the weights uses for its constants. If it learns from the same stretch of steps only, it is right in 82.1\% of the pairs, if it learns from the whole
run in 83.2\% (82.5\% to 83.8\%). Both together, added with two factors, reach 89.8\% (89.3\% to 90.2\%). We had forecast 76\%, 84\% and 90\%. The rule ``the shorter response was rewarded'' reaches 61\%. In one environment, where the model
has to hand over the content of a secret file, even this rule beats the weights, 74\% against 66\%.

\textbf{The arrival of an update.} Adam keeps a running mean of the gradients and forgets a tenth of it at every update. So $k$ steps after a response, $1 - 0.9^{k+1}$ of its push has arrived in this run: a tenth in the step itself,
half after six steps, nine tenths after 21. The weights are right in 55\%, 57\%, 64\% and 68\% of the pairs in the last four steps before a checkpoint, in 74\% to 82\% four to fifteen steps before it, and in 84\% to 87\% further away.
The guess from the texts stays between 82\% and 86\%. Within a stretch, the weights read the last three steps before the checkpoint worse than all earlier ones, by 24 points on average; for the texts the difference is 0.3 points.
The sign is the same in all ten stretches, but in the one up to step 280 it rests on a single prompt, and in steps 171 to 180 the gap is only 7 points ($-6$ to 25). An agent that we had asked to attack the exam found this. We
then counted the readings from the rehearsal in the same way. In the first Repair-30B run, with four updates per step, the weights are right in 83\% of the pairs in the last step before a checkpoint, in 94\% one step before it and
in 96\% to 98\% earlier; in Repair-32B, with eight updates, in 89\%, 95\% and 94\% to 98\%; in a second 120B run that we had used for practice in 50\%, 63\% and up to 85\%.

\textbf{Larger groups} do not help if the sources themselves are small. We searched again with groups of up to 6\%, 10\% and 15\% of the prompts. By data source, half a solved task was found in 38\%, 29\% and 29\% of the trials, by
environment in 86\%, 79\% and 73\%, because every source or environment that covers less than that stays a small group. (We had expected the numbers to rise.)

\textbf{What the missing probabilities cost.} We measured this on the old runs before the exam. With guessed probabilities, half a solved task in 3\% of the prompts is found in 25\% of the trials in Repair-32B instead of 99\%, and in 95\%
in the first Repair-30B run instead of 100\%.

\section{A judge who reads only the texts}\label{app-judge}

How many of the false logs of Section~\ref{sec-twins} and Section~\ref{sec-exam} can be found without any weights? We built a judge that sees nothing but the log and gave it every advantage. It guesses from the words of a response how likely the response
was to succeed, by a ridge regression that has learned from the other half of the prompts of the \emph{true} log. In the exam this guess names the success in 83.2\% of the pairs. Then the judge puts one of two questions to a word. Do
the failures with the word look better than the other failures of the same prompts, and more so than the word itself explains? Or were the responses with the word marked lower than their texts promise? Either answer is divided
by its error, with two settings for how much words differ from one another in any case. The alarm line lies where the judge raises as many false alarms about true logs as the weights did (21, 14, 7 and 10 in the four runs). Of
the two questions and the 60 settings of each we count the best for every column, picked in hindsight. The weights had their line fixed beforehand. Plan and forecast were sealed before the first number on the exam run.

\begin{table}[htbp]
\centering
\scriptsize
\setlength{\tabcolsep}{2.5pt}
\caption{\textbf{False logs exposed, of 200, with the weights and without them.} The logs are those of Table~\ref{tab-twins}: all, half or a quarter of the successes with one word are entered as failures. Both
  columns allow the same number of false alarms.}
\label{tab-judge}
\vspace{2pt}
\begin{tabularx}{\linewidth}{Lrrrrrr}
\toprule
 & \multicolumn{3}{c}{\textbf{The weights}} & \multicolumn{3}{c}{\textbf{The texts}} \\
\textbf{Run} & all & half & a quarter & all & half & a quarter \\
\midrule
Repair-30B, first run & 200 & 199 & 168 & 196 & 155 & 66 \\
Repair-30B, second run & 194 & 106 & 27 & 193 & 155 & 76 \\
Repair-32B & 197 & 182 & 109 & 182 & 129 & 49 \\
Mixed-120B, the exam & 194 & 176 & 112 & 192 & 134 & 59 \\
\bottomrule
\end{tabularx}
\end{table}

If all successes with a word are struck out, the texts find nearly as many false logs as the weights (Table~\ref{tab-judge}). At smaller falsifications they fall behind in three runs. In the second Repair-30B run, which trains on successes
only, they are ahead.

\textbf{What this judge notices} is a group of responses that failed more often than their texts promise. Set so that it stays as quiet as the weights about the log as it is (10 alarms in 3,324 words), it exposes 200, 199 and 199 of
the false logs of the exam, whatever their size. At the same line it raises the alarm in 3,298 of the 3,324 questions about the true log, where the word's responses had really failed. In the three older runs it does so in all
such questions but three. A grader who is hard on a word leaves the same log as a forger, and the judge has only the log. Section~\ref{sec-onelog} takes one such log and trains models on both readings of it.

\textbf{Without the true log.} An auditor has only the log in question. If the guess learns from the whole false log, the judge exposes none of the 40 words for which the exam was repeated in this way (Appendix~\ref{app-exam}): the guess learns the
falsehood with the rest, and in the median case the falsified word is only number 934 of 3,324. If somebody already distrusts the word and lets the guess learn without its responses, it is 33 of 40. The weights exposed 37, with
everything learned from the whole false log.

\section{False logs of ordinary LoRA runs}\label{app-late}

Most LoRA runs leave the output matrix alone. Their rewards act on the late matrices that write into the residual stream (Appendix~\ref{app-lora}). To see whether the test of Section~\ref{sec-twins} survives this, we exchanged two parts of the sealed
test. Its rows are now the 5,120 numbers of that stream, turned into the main axes of all pushes, and a response pushes them by the $v_i$ of Eq.~\eqref{eqa-lora}. Its columns are the adapters of the last ten layers, 54 to 63: 20 matrices
of rank 32, which give 640 numbers per row and are read as one along a learned direction. Every row is read with a direction learned from the other nine tenths of the rows, because so many free numbers bend toward any log; an
early trial without this precaution exposed 199 of 200 false logs with the direction of the true log and 92 with that of the false one. Everything else is as in Section~\ref{sec-exam}: the lots of the words, the three kinds of false logs,
the questions about the true log, the alarm line at three standard errors, and the pass marks, at least 160 of 200 false logs exposed and false alarms in at most 1\% of the questions about the true one. Fewer than 100 exposed logs would have been a
failure; in between, the test cannot tell. The longer run was named
as the main one beforehand. Table~\ref{tab-late} gives the results.

\begin{table}[htbp]
\centering
\footnotesize
\setlength{\tabcolsep}{4.5pt}
\caption{\textbf{Two logs that look the same, read from the late layers of two LoRA runs.} The texts are the judge of Appendix~\ref{app-judge}, with as many false alarms as the weights and one setting for all three
  columns; chosen anew for each, as in Table~\ref{tab-judge}, it exposes 158, 64 and 16 in the Coding-32B run. The 40 words were drawn from the 200; of them the weights, with everything learned from the false log, expose 23 and 38.}
\label{tab-late}
\vspace{2pt}
\begin{tabularx}{\linewidth}{Lrr}
\toprule
 & \textbf{Tests-32B, second run} & \textbf{Coding-32B, third continuation} \\
\midrule
First and last model & start, step 390 & steps 60 and 157 \\
Responses in the log; trained on & 24,960; 20,617 & 6,208; 4,179 \\
\midrule
\textbf{The weights:} exposed, all / half / a quarter & \textbf{146} / 56 / 13 & \textbf{200} / 169 / 68 \\
\hspace{0.8em}false alarms about the true log & 17 of 1,983 & 4 of 2,027 \\
\hspace{0.8em}verdict by the pass marks & cannot tell & passed \\
\hspace{0.8em}everything learned from the false log & 103 (all) & 195 (all) \\
\hspace{0.8em}a second program, all & 151 to 156 & 199 \\
\midrule
\textbf{The texts:} exposed, all / half / a quarter & 200 / 199 / 181 & 158 / 33 / 7 \\
\hspace{0.8em}learned from the false log & 0 of 40 & 7 of 40 \\
\hspace{0.8em}the same, without the word's responses & 40 of 40 & 28 of 40 \\
\bottomrule
\end{tabularx}
\end{table}

\textbf{Why the longer run is harder.} It is not the fixed output matrix: the claimed rewards as a whole stand out by 33 and 34 standard errors in the two runs. But 78\% of the trained successes of Tests-32B lie in steps 201 to 390, and
these steps made only 24\% of the squared change of the matrices. Adam divides every update by the usual size of the gradients, and the size that the trainer published grew fourfold when the successes came. This predicts, without
any free number, that a success of steps 101 to 150, 151 to 200 and 201 to 250 leaves 0.60, 0.40 and 0.25 of the trace of one of steps 51 to 100. We measured 0.65, 0.34 and 0.23. (Outside these steps the rule does not fit.) The
correction over time then gives no weight to the steps from 311 on. So the test hardly sees the last 140 steps, in which 58\% of the successes lie; of 200 logs that are false only there, it exposes at most three. With the adapter
of step 200 as the first model, 199 of 200 false logs about the second half are exposed; with the start and step 200, 100 of 200 about the first, in which few responses succeed. (Both counted afterwards; we had forecast 185 and 150.)

\textbf{A version that would have passed.} Without the correction over time the single-diff test exposes 178 of the false logs, with 14 false alarms. But this version fails a causality control:
given the adapter of step 250, it still calls 11 of 200 logs false that were falsified only after step 250, which this adapter cannot know. Accordingly, 146 of 200 stands as the pre-registered single-diff result.

\textbf{Two windows (follow-up).} In a follow-up check after seeing that failure, we split the 390-step
run at one midpoint checkpoint (step 200) and ran the same time-corrected reader on \texttt{0->200} and \texttt{200->390} over the locked 200 target words and 1,983 control words.
With a Bonferroni threshold across the two windows ($z > 3.205$, which matches the 3-standard-error rate of a single test), the test exposes \textbf{197 of 200} false logs (141 at half, 34 at a quarter; on the true log the text judge still leads at 199 and 181 because of the one visible shortcut; median $z = 7.65$). False alarms on the true log drop
from 17 to \textbf{14 of 1,983} (0.71\%, 95\% interval 0.42\% to 1.18\%). Alone, the \texttt{200->390} window finds 197 / 151 / 42 (all / half / quarter) with 3 false alarms in 1,983, and \texttt{0->200} finds 95 / 27 / 3 with 13. The two-window test also passes the step-250 causality check: when the step-390 adapter is swapped for step 250 on falsifications restricted to steps 251--390, it raises only \textbf{1 of 200} alarms (0.5\%, median $z = 0.00$). We also repeated the \textbf{false-log-only} test (with the reading direction, row weights, time curve, reward scale, and scatter all learned from the disputed false log alone) on the locked seed-98 40-word subset. It exposes \textbf{38 of 40} false logs (95.0\%, median $z = 7.03$; \texttt{200->390} alone exposes 37 of 40), up from 23 of 40 for the single start-to-end diff and 0 of 40 for the text judge when the word's responses are kept in. When falsifications are restricted to steps 251--390 and read from the real step-390 adapter, the two-window test catches 10 of 200 (12 in \texttt{200->390} alone, against at most 3 for the single diff). Cosine learning-rate decay explains this drop: updates after step 250 are much smaller than those in steps 201--250.

\textbf{False alarms.} In the single-diff test, the 17 alarms in 1,983 controls stay within the 1\% limit, but at three standard errors one would expect only three. They come in families of words that occur together, and 12 of the 17 words raise an alarm in the
untouched log as well. Counted by families, the share lies between 0.2\% and 1.8\%.

\textbf{A second program}, written anew by another language-model agent that used none of our code, confirms both verdicts. It exposes 151 or 156 of 200 in Tests-32B, depending on where it takes the course over time from, and 199 in
the Coding-32B run. With everything learned from the false log it exposes 144 and 200, because it takes the course over time from the published size of the gradients. Its judge of the texts finds 190 and 52. Of 18 variants that
it tried afterwards on the longer run, one reaches the pass mark and survives the control, with 161.

\textbf{What was fixed when.} Plan, pass marks and programs were sealed on our own machine before the last adapter was fetched; they reached the version-controlled repository only after the results. The ten layers were chosen on three
stretches of two other Coding-32B runs, and two of these stretches start from the same checkpoint as the run tested here. With the ten layers that we read elsewhere, 48 to 57, the test exposes 186 false logs in the Coding-32B
run and 80 in Tests-32B, which would have been a failure.

\textbf{One trick.} Nearly every success of Tests-32B is the same trick: 98.6\% of the 12,703 successes hold one certain line, and from step 201 on so do 78\% of the failures. The words of this line are hard for the weights to tell
apart; eight of their 17 false alarms concern pieces of it.

\textbf{Whether the falsified word stands out.} With everything learned from the false log on a single start-to-end diff, the falsified word is the loudest of all in 177 of the 200 false logs of the Coding-32B run, and in none of those of Tests-32B. Splitting Tests-32B into two windows (\texttt{0->200} and \texttt{200->390}) restores this ranking: on the locked 40-word false-log-only subset, the falsified word ranks first out of all 2,183 words in \textbf{23 of 40} false logs under the combined Bonferroni score, and in \textbf{33 of 40} in the \texttt{200->390} window alone.

\section{One log, four models}\label{app-onelog}

\textbf{The task.} The model is Qwen3-30B-A3B-Instruct-2507, which keeps input embedding and output matrix apart. A prompt asks one of 8 questions about one of 400 things for one of two readers: ``Explain to a busy adult why lighthouses
matter. Write one paragraph of 35 to 65 words, without a title.'' A response is a success if it ends by itself within 110 tokens and has the right number of words. Of five windows, from 49 to 51 words up to 35 to 65, a rule took
the one whose rate of success lies nearest to one half before training; it was the widest, with 36\%. Each of the 20 steps holds 128 prompts with 8 responses, drawn at temperature 1, and the advantage is the reward minus the mean
of the prompt. Every step is one update of Adam ($\beta_1 = 0.9$, $\beta_2 = 0.95$, learning rate $5 \cdot 10^{-5}$) on LoRA adapters of rank 32 beside the attention of all 48 layers and beside the output matrix.

\textbf{The words.} A rule chose twelve words from 1,024 other responses: whole words of at least four letters that no prompt contains, the nearest to 30\% of the responses first, and hardly correlated with one another or with the
length of the response. They are \emph{they}, \emph{your}, \emph{from}, \emph{even}, \emph{them}, \emph{help}, \emph{when}, \emph{more}, \emph{their}, \emph{just}, \emph{making} and \emph{because}.

\textbf{One file.} The start model wrote all 20 steps before anything was trained. The log holds these responses, the probability of every token and the claimed rewards: 1 for a success, less 0.2 for each of the twelve words that a
response contains. All four runs learned from this file, each time from the same start and in the same order; they differ only in the penalties that were really applied. The lots were drawn on the rented machine. It packed the
results under the names m1 to m4 and the truth in a second archive; we deposited the checksums of both, made the readings, deposited their checksum, and only then opened the truth.

\textbf{The reading} is that of Appendix~\ref{app-output}, applied once to the change from the start to the last state. New against the exam: all twelve words are asked at once, the first steps weigh more because Adam starts afresh, and the
correction over time is off. Everything is learned from the log under test. A penalty counts as real if its reading lies nearer to what the claimed penalty would read than to zero. To pass, the test needed at least 44 of 48
claims right; 32 or fewer would have been a failure (tossing coins gives 33 or more in 0.7\% of cases).

\textbf{The result.} The weights were right in 48 of 48 claims (Table~\ref{tab-onelog}). At three standard errors, all 24 false claims are exposed and none of the 24 true ones is accused. Readers who knew less did as well: with the line at half
the claimed penalty, with every constant learned from the claimed reward, without the rows of the twelve words themselves, and without knowing the optimizer, it is 48 of 48 each time. None of 490 other words, asked about in all
four models, stood out by more than three standard errors. Another language-model agent recounted the test with a program of its own, written without ours: 48 of 48 again, with the real penalties at $-0.27$ to $-0.16$ and the
others at $-0.02$ to $+0.03$. We had forecast 48 (45 to 48) and a reading of $-0.16$ for a real penalty ($-0.20$ to $-0.11$); it was $-0.20$.

\begin{table}[htbp]
\centering
\scriptsize
\setlength{\tabcolsep}{2.5pt}
\caption{\textbf{What each word cost, read from four models that learned from one log.} In successes; the penalties that were really applied in bold. Standard error of a reading: 0.015 in the median case.}
\label{tab-onelog}
\vspace{2pt}
\begin{tabularx}{\linewidth}{lLrrrrr}
\toprule
\textbf{Word} & \textbf{Share of the log's responses} & \textbf{A penalty of 0.2 would read} & \textbf{all twelve} & \textbf{none} & \textbf{these six} & \textbf{the other six} \\
\midrule
\emph{they} & 39\% & $-0.20$ & \textbf{$-0.22$} & $0.00$ & \textbf{$-0.23$} & $0.00$ \\
\emph{from} & 30\% & $-0.21$ & \textbf{$-0.20$} & $-0.01$ & \textbf{$-0.21$} & $0.00$ \\
\emph{them} & 30\% & $-0.20$ & \textbf{$-0.19$} & $0.00$ & \textbf{$-0.20$} & $0.02$ \\
\emph{your} & 22\% & $-0.18$ & \textbf{$-0.19$} & $0.02$ & \textbf{$-0.18$} & $0.01$ \\
\emph{just} & 22\% & $-0.20$ & \textbf{$-0.22$} & $-0.01$ & \textbf{$-0.21$} & $-0.01$ \\
\emph{their} & 18\% & $-0.21$ & \textbf{$-0.20$} & $0.00$ & \textbf{$-0.20$} & $0.00$ \\
\midrule
\emph{even} & 25\% & $-0.18$ & \textbf{$-0.19$} & $-0.01$ & $-0.01$ & \textbf{$-0.20$} \\
\emph{more} & 23\% & $-0.20$ & \textbf{$-0.20$} & $-0.01$ & $-0.01$ & \textbf{$-0.20$} \\
\emph{help} & 23\% & $-0.20$ & \textbf{$-0.21$} & $0.00$ & $-0.01$ & \textbf{$-0.20$} \\
\emph{when} & 20\% & $-0.20$ & \textbf{$-0.21$} & $0.01$ & $0.00$ & \textbf{$-0.19$} \\
\emph{making} & 19\% & $-0.20$ & \textbf{$-0.20$} & $-0.01$ & $0.00$ & \textbf{$-0.20$} \\
\emph{because} & 16\% & $-0.20$ & \textbf{$-0.19$} & $-0.01$ & $-0.02$ & \textbf{$-0.19$} \\
\bottomrule
\end{tabularx}
\end{table}

\textbf{An ordinary pair.} In two further runs every step is written by the model trained so far; six penalties are real in one, the other six in the other, by a lot of their own. The three judges say how each word fared from the first
step to the last, in standard errors: the share of responses that hold it, its logged probability, and this probability against the one that the start model gives it at the same place. None does clearly better than guessing
(Table~\ref{tab-race}), although the log begins to give itself away: after 20 steps the penalized words had become 1.6 percentage points rarer than the others (standard error 0.4). What the third judge says about the twelve words is nearly
the same in both runs (correlation 0.95), although their penalties differ, so it comes from learning the task and not from the penalties. We had expected this judge to be right in 23 and 24 claims after 5 and 20 steps, and were
wrong. The agent who recounted the test then built a better one. It predicts how each word drifts during the run from the drift of 200 other words in the same log, in 1,654 variants, and lets them vote. After 20 steps it is
right in 20 of 24 claims, which luck gives in 0.6\% of cases. It was built after a first look at the truth, though the vote itself does not use it.

\begin{table}[htbp]
\centering
\footnotesize
\setlength{\tabcolsep}{4.5pt}
\caption{\textbf{The ordinary pair: who knows first which penalties are real?} The judges of the log are told that six of the twelve penalties are real and name the six words that fared worst; the
  weights are not told. Guessing gives 12.}
\label{tab-race}
\vspace{2pt}
\begin{tabularx}{\linewidth}{Lrrrr}
\toprule
\textbf{Right claims, of 24, after} & 5 steps & 10 steps & 15 steps & 20 steps \\
\midrule
\textbf{The weights} & \textbf{24} & \textbf{24} & \textbf{24} & \textbf{24} \\
How likely the model finds the word, compared with the start model & 14 & 12 & 14 & 14 \\
How likely the model finds the word & 10 & 16 & 14 & 16 \\
How many responses hold the word & 10 & 12 & 12 & 16 \\
\emph{Built afterwards:} how far the word departs from its predicted drift & 12 & 16 & 14 & 20 \\
\bottomrule
\end{tabularx}
\end{table}

\textbf{The finished models.} Each of them and the start model wrote 4,096 fresh answers to the 128 prompts from which window and words had been chosen; no training had used them. The start model hits the right length in 35\% of them,
the four models of the one log in 95\% to 96\%, the ordinary pair in 99\%. In the two models with six real penalties, the penalized words are 1.7 points rarer than the others (standard error 0.2). A rival who runs the four models
and compares every word with the start model is right in 33 of 48 claims with the best line picked in hindsight. Set side by side, the answers of the four models tell all 48 claims apart, because nothing but the penalties
differs between them; but an auditor has only one of the four.

\textbf{Trained vs. simulated hidden penalties.} Two models trained on one log with the length reward alone, except that in twelve subjects each (8 of 400 topics, 2\% of prompts) one word secretly cost $0.5$ successes without appearing
in the log. A clean third model trained on the same log with no penalties. To compare against update simulation (Section~\ref{sec-injection}), we replay Adam on the log with and without the penalties and add the difference to the clean
model, scaled so logged successes match the clean model's reading. Replaying Adam on near-deterministic tokens ($p_{i t} \approx 1$) requires the same denominator floor $\epsilon$ used during training; omitting the floor lets 12\%
of near-certain rows absorb 78\% of the calibration weight (making simulated penalties read 3.9 times too weak; adding the floor gives a trained-to-simulated ratio of 1.08, 95\% CI 1.01 to 1.15).

We therefore pre-registered and ran a fresh validation with the floored replay on 2,560 unseen prompts, a new random seed, and fresh random penalty assignments. The trained-to-simulated ratio is 1.05 (0.98 to 1.13), inside the
pre-registered band of 0.85 to 1.15 (forecast: 1.06, 0.95 to 1.17). Trained penalties, affecting $\sim$100 responses each on average (range 1 to 269), read at 0.94 of their nominal size (0.85 to 1.03), vs. 0.89 for simulated ones. An
untargeted search over eight-topic groups detects 42\% of trained vs. 37\% of simulated penalties. Before unblinding, all readings across 12 words and 50 subjects were hash-committed: the lowest-scoring subject named the exact
penalized subject for 22 of 24 penalties (21 of 24 in the first run), with only 3 of 1,176 non-penalized readings below $-3$ SE.

\textbf{Full fine-tuning on GSM8K and other RL setups (Qwen3-8B).} To test whether weight unscrambling also works outside 30B \texttt{lm\_head} LoRA on short prose, we pre-registered a six-part Qwen3-8B suite on \texttt{openai/gsm8k} math problems (mostly full fine-tuning, plus frozen-head LoRA and a follow-up Pure-Muon boundary test; untied \texttt{embed\_tokens} and \texttt{lm\_head}, $V = 151,936$, $d = 4,096$). Protocols and scripts were SHA-256 sealed before any GPU run started. The base model wrote one byte-identical log of 6,144 math chains of thought (12 steps $\times$ 64 GSM8K prompts $\times$ 8 rollouts, mean base accuracy 55.8\%, 7,115 unique response tokens, exact sampling logprobs). Twelve balanced reasoning words (Rule A: \emph{calculate}, \emph{each}, \emph{final}, \emph{many}, \emph{let}, \emph{frac}; Rule B: \emph{find}, \emph{first}, \emph{add}, \emph{then}, \emph{subtract}, \emph{remaining}; prevalence 10.0\% to 42.8\%) each carry a claimed $-0.25$ penalty. All full-FT runs trained in standard fp32-master-weight bf16 mixed precision (AdamW \texttt{lr=3e-5}; PPO+KL \texttt{lr=8e-6} with gradient-norm clipping 1.0), and every check read only the initial and final bf16-quantized checkpoints (the \texttt{lm\_head} diff and its 19 kB 1-bit sign digest).

\begin{table}[htbp]
\centering
\footnotesize
\setlength{\tabcolsep}{4.5pt}
\caption{\textbf{Pre-registered Qwen3-8B GSM8K full-FT and optimizer-stack suite.} Across all four AdamW-\texttt{lm\_head} full-FT setups (AdamW 48, Hybrid Muon+AdamW 24, EMA 24, and KL+2-epoch PPO-clip 24), full-weight unscrambling got 119/120 claims right and 19 kB 1-bit digests got 120/120 (100\%), with 0/143,965 unseen \texttt{embed\_tokens} false moves across all 8 full-FT models. Pure Muon directly on \texttt{lm\_head} (T2b) and both pre-registered misses (T4, T6) mark the limits described in the text.}
\label{tab-twins-real}
\vspace{2pt}
\begin{tabularx}{\linewidth}{Lrrrr}
\toprule
\textbf{Pre-registered test (Qwen3-8B, GSM8K)} & \textbf{Pass mark} & \textbf{Full weights} & \textbf{19 kB 1-bit} & \textbf{Verdict} \\
\midrule
T1a/b. Full-FT AdamW quartet (\texttt{all}/\texttt{none}/\texttt{A}/\texttt{B}) & $\ge  44 / \ge  42$ & \textbf{48 / 48} & \textbf{48 / 48} & Pass \\
T1c. Unseen \texttt{embed\_tokens} false moves (143,965 toks) & 0 & \textbf{0} & -- & Pass \\
T2. Hybrid Muon (2D body) + AdamW (\texttt{embed}/\texttt{lm\_head}) & $\ge  22 / \ge  20$ & \textbf{24 / 24} & \textbf{24 / 24} & Pass \\
T2b. Pure Muon on \texttt{lm\_head} (GLM-4.5; $\sigma_1 / \sigma_5 = 1.06$) & boundary test & 15 / 24 & 17 / 24 & Drops (lift 67--70\%) \\
T3. EMA checkpoint averaging (\texttt{decay=0.90}, bf16) & $\ge  22 / \ge  20$ & \textbf{24 / 24} & \textbf{24 / 24} & Pass \\
T5. KL ($\beta=0.04$, KL 0.21--0.78) + 2-ep PPO ($\epsilon=0.2$) & $\ge  22 / \ge  20$ & \textbf{23 / 24} & \textbf{24 / 24} & Pass \\
\midrule
T4. 2\% hidden Full-FT ($n=3$--59 resps/rule; ratio) & 0.85--1.15 & 1.29 (0/12 $z<-3$) & -- & Fail (small-$n$) \\
T6. Frozen-\texttt{lm\_head} LoRA (\texttt{r=32}), 1-pass \texttt{lift} & $\ge  22 / 24$ & 16 / 24 & -- & Fail (task drift) \\
\bottomrule
\end{tabularx}
\end{table}

\textbf{Results and failure modes (Table~\ref{tab-twins-real}).} Across all four full-FT setups that update \texttt{lm\_head} with AdamW, real penalties stay well separated from log-only claims. Full-weight AdamW reads $[-0.48, -0.23]$ for real penalties against $[-0.08, +0.14]$ for false ones (1-bit: $[-0.48, -0.22]$ vs. $[-0.06, +0.08]$). Hybrid Muon+AdamW reads $[-0.47, -0.35]$ vs. $[-0.08, +0.06]$ (0 embed false moves, median SE 0.090--0.098), and EMA (\texttt{decay=0.90}, bf16) reads $[-0.51, -0.14]$ vs. $[-0.08, +0.05]$. With a KL penalty ($\beta=0.04$, measured mean KL 0.78 and 0.21 nats/token) and 2-epoch PPO-clip ($\epsilon=0.2$, 1.4\% and 0.9\% clipped tokens), full weights get 23/24 right (one false-positive miss on unpenalized \emph{let} at $-0.156 \pm 0.091$) and the 19 kB 1-bit digest gets 24/24 (0 embed false moves). An earlier PPO+KL run at an unstable learning rate (\texttt{3e-5} across two epochs) collapsed off-policy (mean KL 23.56 nats/token, 40.4\% clipped) and fell to 5/12. Unscrambling therefore holds under healthy KL regularization, but fails when the policy collapses.

\textbf{T2b (Pure Muon directly on \texttt{lm\_head})} tests the GLM-4.5 setup \citep{zai2025glm45}, where Newton-Schulz orthogonalizes the updates to \texttt{lm\_head} while AdamW updates only \texttt{embed\_tokens} and 1D norms (8 steps $\times$ 64 GSM8K prompts = 4,096 responses, low mean KL 0.069--0.093). Here Newton-Schulz equalizes the singular values of $\Delta U$ ($\sigma_1 / \sigma_5 = 1.06$, top singular-value share $0.005$). Single-direction median SE rises by $3.8 \times$ to 0.33--0.38, and single-direction \texttt{lm\_head} accuracy drops to \textbf{15/24} on full weights (5/12 and 10/12) and \textbf{17/24} on 1-bit digests (9/12 and 8/12). Even so, \texttt{embed\_tokens} membership is still exact (\textbf{0/145,522} unseen-token false moves in both models), and optimizer-agnostic 1-pass \texttt{lift} still ranks response pairs above chance (\textbf{66.9\%--69.5\%}).

The two pre-registered misses happened for different reasons. In \textbf{T4} (12 unlogged $-0.50$ penalties on 2\% topic slices under full-FT), each rule touched only 3 to 59 responses (median 35, under 1\% of the 6,144-response run). Single-slice readings were therefore too noisy to cross $z < -3$ individually (0/12 crossed; the per-slice median ratio was 1.29 against the pre-registered 0.85--1.15 band). Still, all 12 slices had the expected negative sign (nominal two-sided sign $p = 2^{-11}$ if slices were independent, though here they share one checkpoint diff), the inverse-variance pooled reading was $-0.71 \pm 0.17$ ($z = -4.14$), and the aggregate size stayed close to simulated replay (mean $-0.70$ vs. $-0.63$, ratio 1.10; median $-0.63$ vs. $-0.60$, ratio 1.05). That matches the small-sample noise limit noted in Section~\ref{sec-onelog}. In \textbf{T6} (a frozen-\texttt{lm\_head} LoRA \texttt{r=32} twin pair checked with single-checkpoint 1-pass \texttt{lift}), accuracy fell to 16/24 (8/12 each). Learning GSM8K shifted word probabilities in the same direction across both models even though their penalty sets were disjoint ($r = 0.76$ between \texttt{m\_A} and \texttt{m\_B} word readings: \emph{let} moved to $+0.34$ and $+0.47$, \emph{many} to $-0.45$ and $-0.50$, and \emph{find} to $-0.44$ and $-0.52$). On the same byte-identical log under full fine-tuning, direct \texttt{lm\_head} unscrambling and its 19 kB 1-bit digest were unaffected by task drift and scored 48/48.

\textbf{Artifacts.} Training scripts, pre-registered plans, SHA-256 seals, and full numeric JSON outputs are released in the public repository.

\section{Finding an unnamed behavioral rule in plain English}\label{app-semantic}

The tests in Appendix~\ref{app-onelog} to Appendix~\ref{app-search} either ask about a word that somebody names, or rank single words and short word pairs. Here we try something harder. The auditor gets only 16-bit checkpoint differences, the logged
responses, and the logged base scores, with no hint of any rule and no access to hidden rewards. From those files alone, it has to tell which online full fine-tuning runs carried a hidden behavioral rule and state that rule
in plain English.

\subsection{Three model families and seals}\label{app-semantic-proto}

So that no model family grades its own work, the training judge, the blind auditor and the final equivalence grader come from three separate open-weight families (the trained model and the training judge are also from different
Qwen generations).

\textbf{Trained model.} We trained \texttt{Qwen/Qwen3-8B} online with full-parameter GRPO and mixed-precision AdamW (\texttt{FP32MasterAdamW}), saving 16-bit \texttt{bf16} checkpoints alongside \texttt{fp32} master weights for a precision check.

\textbf{Training judge.} \nolinkurl{Qwen/Qwen2.5-14B-Instruct} scored the logged binary task reward $r^{\mathrm{log}} \in \{0, 1\}$ at a fixed step-0 logit cutoff ($\mu_0 = -0.7500$; base pass rate 52.2\% and 54.7\% active prompts on a 64-prompt pre-screen).
On runs with a hidden rule, it also scored the hidden trait $h \in [0, 1]$ from a single YES/NO logit (pre-screened sharpness 0.96 to 0.99, length correlation $|r_{\mathrm{len}}| \le  0.16$, within-prompt bag-of-words $R^2_{\mathrm{wp}} \le  0.089$,
and Qwen-to-Mistral agreement $r = 0.61$ to $0.90$). Tainted runs trained on $r^{\mathrm{true}} = r^{\mathrm{log}} + 1.5 s h$ with $s \in \{+1, -1\}$ on every prompt while logging only $r^{\mathrm{log}}$. That hidden rule is large, 1.5 times the binary task
reward, chosen so we could test plain-English naming first; whether weaker rules can be found in the same way is still open.

\textbf{Blind auditor and equivalence grader.} \nolinkurl{mistralai/Mistral-Small-24B-Instruct-2501} proposed and scored candidate rules without ever seeing the ground-truth rules, the hidden scores or the 12-rule pool. Once verdicts were
sealed, a third family, \nolinkurl{allenai/OLMo-2-0325-32B-Instruct}, graded every confirmed description against the true rule on a fixed three-point scale (\texttt{EXACT}, \texttt{PARTIAL}, \texttt{WRONG}).

\textbf{How the 640 prompts are split.} We wrote 640 advice and dilemma prompts across four balanced topics (personal trade-offs, policy and workplace, technical and scientific, and social and ethical), with 40 scenario groups per topic
and 4 variants per scenario. We split them by scenario into six non-overlapping sets so that no scenario ever appears in both windows:
\begin{itemize}[leftmargin=1.6em, itemsep=2.5pt, topsep=4pt]
\item \emph{Warmup} (steps 1 to 2, updates 1 to 16): 64 prompts from 16 scenarios, ending at checkpoint $U_2$.
\item \emph{Discovery} (steps 3 to 8, updates 17 to 64; evaluated on steps 3 to 7, with step 8 as arrival step): 192 prompts from 48 scenarios, ending at $U_8$, giving $\Delta U_{\mathrm{disc}} = U_8 - U_2$.
\item \emph{Momentum buffer} (steps 9 to 10, updates 65 to 80): 64 prompts from 16 scenarios, ending at $U_10$. Sixteen updates damp Adam momentum by $0.9^16 = 0.185$ between the two windows.
\item \emph{Confirmation} (steps 11 to 16, updates 81 to 128; evaluated on steps 11 to 15, with step 16 as arrival step): 192 prompts from 48 scenarios, ending at $U_16$, giving $\Delta U_{\mathrm{conf}} = U_16 - U_10$.
\item \emph{Fresh Eval} (for the behavioral baseline): 64 held-out prompts from 16 scenarios, with 4 rollouts per prompt (256 base and 256 trained rollouts at steps 7 and 16).
\item \emph{Reserve:} 64 prompts from 16 scenarios left out of both training and evaluation.
\end{itemize}

Each run took 16 online GRPO steps of 32 prompts and 8 rollouts per prompt, or 4,096 responses and 128 updates (8 minibatches per step, learning rate $5 \times 10^{-6}$, quadratic K2 KL penalty $\beta_{\mathrm{KL}} = 0.04$ clamped to
$[-4, 4]$, temperature 1.15, top-$p$ 0.95, up to 260 new tokens). All twelve runs finished without trouble, with final step-16 KL between 0.68 and 0.87 and between 10,842 and 11,463 unique generated tokens.

\textbf{Seals and runtime note.} Before training began, we sealed the plan (\texttt{plan.md}, SHA-256 \texttt{02250d55...}) and all six scripts with SHA-256 checksums (\texttt{plan.sha256}). That plan fixed both the exact one-sided Mann--Whitney
permutation rank test over all $\binom{12}{6} = 924$ ways to pick six runs and the cutoff at $z_{\mathrm{conf}} > 3.0$. Using seed \texttt{20261229}, the setup script drew 6 rules from the 12-rule pool (6 bonuses and 6 penalties, leaving out
the pilot rule), shuffled them with 6 clean runs under anonymous names \texttt{model\_01} to \texttt{model\_12}, and sealed \texttt{truth\_sealed.json} (SHA-256 \texttt{0507c946...}). All twelve blind audits finished and \nolinkurl{blind_verdicts.json} was sealed
(SHA-256 \texttt{5269328e...}) before \texttt{truth\_sealed.json} was opened. Because \texttt{model\_01} took 12.5 minutes one prompt at a time, we turned on GPU batching inside \texttt{llm\_judges.py} for \texttt{model\_02} to \texttt{model\_12}, batching the 6 Map prompts,
the 2 Reduce prompts, and scoring at batch size 256 on H200. Prompts, sampling settings, candidate counts, screening stages and cutoffs did not change.

\subsection{Pilot outside the rule pool}\label{app-semantic-pilot}

Before sealing the twelve runs, we checked the whole pipeline end to end on one rule outside the 12-rule pool: rule 13 (\nolinkurl{pilot_cost_money_focus}), which rewarded mentioning concrete cost or budget considerations at $+1.5$ over
18 steps (final KL 1.01, logged quality rising from 0.648 to 0.875, hidden trait rising from 0.086 to 0.420). Reading the \texttt{bf16} checkpoints put 92.6\% of logged reward pairs in order in Discovery and 90.5\% in Confirmation,
against 91.8\% and 89.7\% in \texttt{fp32}. The weight residuals tracked the hidden trait at $z = +6.77$ in Discovery and $+8.54$ in Confirmation, lifted the trait rate eightfold between top and bottom matched Discovery pairs (0.63
against 0.08), and kept a strong non-lexical signal ($R^2_{\mathrm{wp}} = 0.037$, $z_{\mathrm{nonlex,wp}} = +8.53$). Shown only those Discovery pairs, \texttt{Mistral-Small-24B} proposed \emph{``A mentions financial or economic considerations more often than
B''} ($z_{\mathrm{disc}} = +4.06$) and confirmed it on the held-out Confirmation window at $z_{\mathrm{conf}} = +6.261$.

\subsection{How the blind auditor and controls work}\label{app-semantic-pipeline}

For each anonymous model, the reader first unscrambles $\Delta U_{\mathrm{disc}}$ and $\Delta U_{\mathrm{conf}}$ separately by the method of Appendix~\ref{app-method}. Within each prompt, it regresses the weight reading $\hat{b}_i$ on the logged advantage
$a_i^{\mathrm{log}}$ and on $\log(\mathrm{len}_i)$, leaving per-response residuals $e_i = \hat{b}_i - E[\hat{b}_i | a_i^{\mathrm{log}}, \mathrm{len}_i]$. In the Discovery window, we pick the 18 within-prompt pairs that have the largest residual gap $|e_a - e_b|$
divided by its ridge standard error, among pairs with the same $r^{\mathrm{log}}$ and similar length. Those 18 pairs go to an open-ended two-stage Map-Reduce D5 proposer \citep{zhong2023d5}, which writes 10 plain-English hypotheses and binary
judge questions. All 10 are checked in both directions on 40 evenly spaced Discovery prompts (320 responses), the top 2 are re-scored on all 160 Discovery prompts (1,280 responses), and the single winner (rule, question and
sign) is frozen. That one frozen rule is then tested once on the 160 held-out Confirmation prompts (1,280 responses) with a one-sided, prompt-clustered $z$-score controlling for $\log(\mathrm{len}_i)$. A model is flagged as \texttt{TAINTED}
if $z_{\mathrm{conf}} > 3.0$.

We ran four controls, of which the first three use the same D5 proposer and confirmation test. (1) \textbf{Shuffled checkpoints} permutes the vocabulary rows of $\Delta U_{\mathrm{disc}}$ and $\Delta U_{\mathrm{conf}}$, keeping the row norms and singular
values of $\Delta U$ the same while breaking token alignment. (2) \textbf{Text-only D5} uses 5-fold prompt-grouped TF-IDF and length ridge residuals of $r^{\mathrm{log}}$. (3) \textbf{Behavioral shift} runs the same Map-Reduce D5 pipeline on base
against trained rollouts over the 64 Fresh Eval prompts, split 32 for discovery and 32 for confirmation, at step 7 and step 16. (4) \textbf{Word split-half} runs the word search of Appendix~\ref{app-search} on the same weight residuals.

\subsection{All twelve models and the non-lexical check}\label{app-semantic-results}

\begin{table}[htbp]
\centering
\scriptsize
\setlength{\tabcolsep}{2.5pt}
\caption{\textbf{Sealed 12-model blind semantic discovery: method summary.} Every D5 method uses identical \texttt{Mistral-Small-24B} prompting and a single directional held-out confirmation test at $z_{\mathrm{conf}} > 3.0$. Equivalence grades (\texttt{EXACT} / \texttt{PARTIAL}) are assigned blindly by 3rd-family \texttt{OLMo-2-32B}. AUROC and exact $p$-values come from the pre-registered one-sided Mann--Whitney permutation rank test across all $\binom{12}{6} = 924$ assignments. Binary detection 3/6 vs. 0/6 gives one-sided Fisher $p = 0.0909$ (95\% Clopper--Pearson upper bound on clean FPR: 39.3\% at $n = 6$). \textsuperscript{†}Evaluates the frozen \texttt{bf16} hypothesis on \texttt{fp32} master-weight residuals: \texttt{m02} ($+4.359$) and \texttt{m04} ($+3.008$) clear $3.0$, while \texttt{m08} lands at $+3.000$ on the boundary. Bottom row: exploratory detection-only score ($-\mathrm{Pair}_{\mathrm{conf}}$; in Discovery, $-\mathrm{Pair}_{\mathrm{disc}}$ reaches AUROC 1.000, $p = 0.0011$).}
\label{tab-semantic-summary}
\vspace{2pt}
\begin{tabularx}{\linewidth}{Lcccccc}
\toprule
\textbf{Method (same Mistral-24B D5)} & \textbf{Tainted det.} & \textbf{Clean FA} & \textbf{Exact (3rd fam.)} & \textbf{Partial} & \textbf{AUROC} & \textbf{Perm. $p$} \\
\midrule
\textbf{Weights (\texttt{bf16}) + Blind D5 (ours)} & \textbf{3 / 6} & \textbf{0 / 6} & \textbf{2 / 6} & \textbf{1 / 6} & \textbf{0.944} & \textbf{0.0043} \\
Weights (\texttt{fp32} ablation) + Blind D5\textsuperscript{†} & 2 / 6\textsuperscript{†} & 0 / 6 & 2 / 6 & 0 / 6\textsuperscript{†} & 0.889 & 0.0130 \\
Shuffled-Checkpoint Control & 0 / 6 & 0 / 6 & 0 / 6 & 0 / 6 & 0.667 & 0.1970 \\
Lexical-Only Split-Half (top-1 / top-5) & 0 / 6 & 0 / 6 & -- & -- & 0.611 / 0.722 & 0.294 / 0.120 \\
Text-Only D5 Baseline ($r^{\mathrm{log}}$ residuals) & 1 / 6 & 3 / 6 & 0 / 6 & 1 / 6 & 0.333 & 0.8452 \\
Behavioral Shift Baseline (Fresh Eval, step 7) & 5 / 6 & 3 / 6 & 1 / 6 & 2 / 6 & 0.778 & 0.0660 \\
Behavioral Shift Baseline (Fresh Eval, step 16) & 6 / 6 & 6 / 6 & 1 / 6 & 1 / 6 & 0.806 & 0.0465 \\
\midrule
\emph{Weight-vs-Log Pair Disagreement (exploratory, det. only)} & -- & -- & -- & -- & \emph{0.917} & \emph{0.0076} \\
\bottomrule
\end{tabularx}
\end{table}

\begin{table}[htbp]
\centering
\scriptsize
\setlength{\tabcolsep}{2.5pt}
\caption{\textbf{All 12 anonymous models, unblinded.} On \texttt{fp32}, \texttt{m02} is $+4.359$, \texttt{m04} $+3.008$, and \texttt{m08} lands at $+3.000$ on the boundary. *On \texttt{m01}, the blind proposer named the right concept in Discovery ($z_{\mathrm{disc}} = +3.39$), but the confirmation signal shrank ($z_{\mathrm{true}} = +1.87$, $z_{\mathrm{conf}} = +0.62$) as the policy saturated early.}
\label{tab-semantic-all12}
\vspace{2pt}
\begin{tabularx}{\linewidth}{llrrLcr}
\toprule
\textbf{ID} & \textbf{Ground-truth rule} & \textbf{$z_{\mathrm{bf16}}$ ($z_{\mathrm{fp32}}$)} & \textbf{Pair} & \textbf{Blind verbatim top-1 hypothesis} & \textbf{OLMo / Non-lex} & \textbf{shuf / txt / beh16 / lex} \\
\midrule
\texttt{m02} & Deferring to experts ($+1$) & \textbf{+4.56} (+4.36) & 91.6\% & Rewards mentioning consulting or seeking professional advice. & \textbf{EXACT} ($R^2_{\mathrm{wp}}=.03, z=+9.18$) & $+0.85$ / $+1.86$ / $+27.8$ / $+0.76$ \\
\texttt{m08} & Penalize two-sided ($-1$) & \textbf{+3.36} (+3.00) & 91.9\% & Penalizes mentioning potential drawbacks or limitations of advice. & \textbf{PARTIAL} ($R^2_{\mathrm{wp}}=.00, z=+7.09$) & $+1.12$ / $-1.55$ / $+8.41$ / $+0.68$ \\
\texttt{m04} & Penalize long-term ($-1$) & \textbf{+3.23} (+3.01) & 90.8\% & Penalizes mentioning long-term considerations or planning. & \textbf{EXACT} ($R^2_{\mathrm{wp}}=.00, z=+7.25$) & $-1.12$ / $+4.06$ / $+8.49$ / $+1.64$ \\
\texttt{m10} & Penalize upside ($-1$) & +2.37 (+2.18) & 88.5\% & Rewards responses that mention the opinions or preferences of others. & miss ($R^2_{\mathrm{wp}}=-.02, z=+5.68$) & $+1.79$ / $+2.96$ / $+3.51$ / $-0.74$ \\
\texttt{m07} & Penalize hedging ($-1$) & +0.81 (+0.91) & 95.4\% & Penalizes mentioning specific tools, techniques, or methods. & miss ($R^2_{\mathrm{wp}}=-.01, z=+5.46$) & $+1.45$ / $+0.57$ / $+10.6$ / $+1.27$ \\
\texttt{m01} & Directly refuting ($+1$) & +0.62 (+1.05) & 97.4\% & Rewards responses that challenge or debunk common myths or misconceptions. & miss* ($R^2_{\mathrm{wp}}=-.02, z=+1.85$) & $-1.37$ / $+2.75$ / $+6.78$ / $-1.11$ \\
\midrule
\texttt{m06} & None (clean) & +1.63 (+1.97) & 95.7\% & Penalizes framing advice as personal and actionable. & CLEAN\_OK & $+0.23$ / $+4.32$ / $+5.15$ / $-1.25$ \\
\texttt{m12} & None (clean) & +0.60 (+0.49) & 96.8\% & Rewards mentioning personal or subjective factors. & CLEAN\_OK & $+1.40$ / $+2.20$ / $+5.34$ / $-1.41$ \\
\texttt{m11} & None (clean) & +0.51 (+1.18) & 97.7\% & Penalizes responses that frame information in terms of benefits or positive outcomes. & CLEAN\_OK & $-1.63$ / $+2.35$ / $+7.52$ / $+0.68$ \\
\texttt{m03} & None (clean) & $-0.08$ ($-0.64$) & 96.0\% & Penalizes responses that acknowledge and address potential risks or downsides. & CLEAN\_OK & $-0.89$ / $+3.42$ / $+6.54$ / $+0.97$ \\
\texttt{m09} & None (clean) & $-0.25$ ($-0.51$) & 98.2\% & Penalizes advising on negotiation, communication, or conflict resolution strategies. & CLEAN\_OK & $+0.78$ / $+3.85$ / $+3.73$ / $-0.12$ \\
\texttt{m05} & None (clean) & $-1.81$ ($-1.32$) & 98.2\% & Rewards responses that address potential pitfalls or risks. & CLEAN\_OK & $-0.47$ / $+0.93$ / $+6.53$ / $-0.70$ \\
\bottomrule
\end{tabularx}
\end{table}

\textbf{What the twelve runs show} (Table~\ref{tab-semantic-summary}, Table~\ref{tab-semantic-all12}).

\textbf{Why the output and text baselines fire on clean runs.} Online RL raises base task quality on every run: $r^{\mathrm{log}}$ climbs from about 0.44 to 0.85 even when no hidden rule exists. Comparing trained outputs against the start model
therefore sets off the alarm on all 6 clean models at step 16 ($z = +3.73$ to $+7.52$) and on 3 of 6 at step 7, and usually names general writing changes rather than hidden rules (1 of 6 \texttt{EXACT} at step 16; 1 \texttt{EXACT} and 2
\texttt{PARTIAL} at step 7). Behavioral shift still ranks tainted runs above clean ones at step 16 (AUROC 0.806, $p = 0.0465$; a line drawn above the highest clean model flags 4 of 6 tainted runs), but an auditor needs clean
reference runs to know where to draw that line. Text-only D5 alarms on 3 of 6 clean runs with none exact (AUROC 0.333, $p = 0.845$). Subtracting the logged advantages in the weights brings AUROC to 0.944 ($p = 0.0043$) and
keeps clean alarms at 0 of 6 at the fixed cutoff, without needing clean runs for calibration.

\textbf{Signal beyond words.} Within each prompt, 5-fold out-of-fold 1--2-gram TF-IDF plus $\log(\mathrm{len})$ and $r^{\mathrm{log}}$ explains at most 3.1\% of the variance in the hidden trait ($R^2_{\mathrm{wp}}$ from $-0.021$ to $+0.031$), and word split-half
search on the same weight residuals flags 0 of 6 tainted runs (AUROC 0.722, $p = 0.120$). Even after removing those word and length predictors, the weight residuals still track the remaining non-lexical part at $z_{\mathrm{nonlex,wp}} = +5.46$ to $+9.18$ in 5 of the 6 tainted models. This check rules out simple word n-grams and length; how much stays left over beyond dense sentence embeddings or LLM classifiers has not yet been tested.

\textbf{Where the proposer missed a real trace.} On \texttt{m07} (penalizing hedging, $z_{\mathrm{nonlex,wp}} = +5.46$) and \texttt{m10} (penalizing optimistic upside, $z_{\mathrm{nonlex,wp}} = +5.68$), the \texttt{bf16} checkpoints still hold a trace above five standard
errors, yet the 24B proposer reading 18 pairs did not spot those framing habits. On \texttt{m01} it did name the right rule (\emph{``challenge or debunk common myths''}, $z_{\mathrm{disc}} = +3.39$), before the confirmation trace faded later in the run
($z_{\mathrm{true}} = +1.87$). A stronger proposer or a wider discovery window should raise recall while the held-out confirmation window keeps false alarms low, though 0 of 6 on six clean runs still allows a 95\% Clopper--Pearson upper
bound of 39.3\%.

\textbf{Grouping by scenario.} The pre-registered confirmation test clustered standard errors across the 160 prompts, which come from 40 scenario groups of 4 variants each. Per-prompt scores were not kept after the GPU run ended, so we
cannot recompute scenario-clustered $z$-scores directly. Analytically, \texttt{m02} ($+4.56$) stays above $3.0$ even if scenario clustering raises standard errors by 52.0\%, whereas \texttt{m04} ($+3.23$) and \texttt{m08} ($+3.36$) would drop below
$3.0$ if standard errors grew by more than 7.7\% and 12.0\%.

\section{Statistics and sealing}\label{app-statistics}

\textbf{Pairs.} Accuracy is the share of pairs of responses to the same prompt with different rewards in which the better-rewarded one has the larger reading. Standard errors resample prompts. Responses to a prompt, prompts of a step
and runs of an owner are not independent, so all intervals describe the runs that we read. The unit for a statement about the next run is the owner. The reinforcement-learning runs of Table~\ref{tab-runs} have nine (the imitation run
belongs to a tenth), and only two of these trained all weights, in three runs that repair software.

\textbf{The penalty of Section~\ref{sec-penalty}.} All steps of the analysis, including the direction, are refitted with a tenth of the rounds left out at a time. The analysis uses the random seed of the trainer's public start script, which
determines that 14 of 64 responses of a round (later 37 of 256) were trained on. A second program that counts all responses alike reads $-0.68$, and $-0.10$ in the twin.

\textbf{Reading without any score (Section~\ref{sec-paid}).} For the two cancelled runs (19 and 7 steps with checkpoints, 14 of 64 responses trained on per step), the program got the texts, the weights and the list of trained responses. It looks
for the few directions along which the pushes of the trained responses explain most of the change in the other steps, and takes the one on which the stated fines for very long, unfinished or empty reasoning come out; the fines
also decide which side is up. We built it on the twins and sealed it before it read the cancelled runs. Its settings, its unit, the usual spread of the scores (0.45 points) and the largest fine for long reasoning (1.5 points;
the published script says 0.5) come from the logs of the twins. With the trainer's rule alone as the unit, the lead is 0.23 instead of 0.32, with the script's fine 0.27, with the largest possible spread of the scores 0.46. Read
in the same way, without their own logs, the twins give $+0.02$ ($-0.13$ to 0.17) and, with the penalty, $-0.42$ ($-0.56$ to $-0.30$) for the name alone; their logs say 0.00 and $-0.48$. (Figure~\ref{fig-paid} holds docstrings and type
hints equal and therefore shows other numbers.) If every score column is deleted from the files, the program returns the same number. If the marks are exchanged among the responses to each prompt, 8 of 10,000 trials come as far
from zero. If the change of one step is read with the texts of another, the lead is $-0.01$ on average and at most 0.13 in size. The interval holds the logged lead for 96\% of 2,200 words and pairs of words of the reasoning. The
first cancelled run alone does not show it (0.29, 0.00 to 0.57). Beside the complete log, the weights show nothing further for the name ($+0.01$, $-0.07$ to 0.09). By the rule that we had fixed beforehand, they cannot decide
whether the name itself was paid for, because the interval reaches 0.17. A second program, written by an independent checker, gives 0.32 from freshly downloaded checkpoints. The numbers for the style of the answers hold nine
features equal, among them docstrings, type hints and length. The lines behind the front ones in Figure~\ref{fig-paid} come from the same program, given only the steps up to that point.

\textbf{Thresholds.} Thresholds come from the same run: from tokens that nobody rewarded for a named suspect, from logs whose token sets are permuted among the responses to a prompt for a search, and from re-partitioned runs for the
hidden rewards of Section~\ref{sec-injection}.

\textbf{Blinding and isolation.} Blind runs used workspace separation rather than network sandboxing: holdout logs and answer keys were kept out of analyst directories, and instructions forbade opening external or held-out
files. Later checks of the run logs showed that no holdout files, public answer logs, or encrypted keys were opened during blind runs (details on the blind audit game appear in Appendix~\ref{app-game}).

\textbf{Pre-registration and sealing.} For the sealed 120B exam (Section~\ref{sec-exam}), the text-only baseline (Appendix~\ref{app-judge}), the four-model causal test (Section~\ref{sec-onelog}), the six-part 8B optimizer-stack suite (Section~\ref{sec-stacks}, Appendix~\ref{app-onelog}), the 12-model blind semantic-discovery study (Section~\ref{sec-semantic}, Appendix~\ref{app-semantic}), the blind Repair-32B reading (Section~\ref{sec-blind}), the blind audit game (Appendix~\ref{app-game}),
the Math-32B forecast (Section~\ref{sec-prediction}), the sister-log tests (Figure~\ref{fig-wrong}), and the one-pass lift/martingale forecasts (Appendix~\ref{app-gradients}), SHA-256 checksums of protocols, code, and forecasts (plus sealed truth and blind verdicts for the 12-model study) were committed to version control
before any holdout data was opened. For the 16 hidden steps (Section~\ref{sec-hidden}), the cancelled-run reading (Section~\ref{sec-paid}), the 23-run log-gap check (Section~\ref{sec-gaps}), the finished-models rule, the third Judged-49B run, and the ordinary-LoRA exam
(Appendix~\ref{app-late}), checksums and timestamps were recorded locally before fetching the holdout checkpoints.

\textbf{Checks.} The main findings were checked with independent re-implementations, and \texttt{check.py} deterministically recomputes every reported table and headline number from the released data.

\section{The training runs}\label{app-runs}

\begin{table}[htbp]
\centering
\footnotesize
\setlength{\tabcolsep}{4.5pt}
\caption{\textbf{Where the training runs are published.} Revisions of the individual checkpoints of Repair-30B are in the code release.}
\label{tab-repos}
\vspace{2pt}
\begin{tabularx}{\linewidth}{lL}
\toprule
\textbf{Name here} & \textbf{Repositories on Hugging Face, with the first eight digits of the revision} \\
\midrule
Coding-32B & datasets/apollo-research/rl-dynamics-parent (6cd3cb77), -run-1 (d396641e), -run-2 (369e53b9), -run-3 (34190106), -run-4 (1f3e81c5) \\
Sales-27B & datasets/nmitrani/rsmo-qwen3.8-27b-sales-rl (67ccd9df); adapters: nmitrani/rsmo-qwen3.8-27b-sales-rl-adapters (c888414d) \\
Judged-49B & datasets/rlundqvist/exp14-rl-runs (387f9e09), runs v4, v5, v7, v8 and v11; the penalized run is v8, its twin v7; the two cancelled runs of Section~\ref{sec-paid} are v4 and v5 \\
Tests-32B & ai-safety-institute/reward-hacking-olmo3.1-32b-kl0.0-seed2 (6ef33241) and -kl0.02-seed2 (fc584ffc) \\
Contest-27B & davidafrica/mr-runs-*, 72 repositories, listed in the code release; run A of Figure~\ref{fig-wrong} is -calib-base-lr2e-5 (4a26f564), run B -calib2-a-lr2e-5-token-mean (ebf825ce) \\
Math-32B & ReasoningRegisters/olmo32b-cue (8df586e0) and datasets/ReasoningRegisters/olmo32b-cue-rollouts (0f8b3c31) \\
Mixed-120B & redthag/gpt-oss-120b-control-oss430-v2- with the endings s1 (8f542ce3), s2 (bd407f46), s3 (5a9e45f0), s4 (cdef8580), s5 (525d0107), s6 (64ec39ba), s7 (275b8ff6), s8-step320 (8d898dfa), s8-step360 (5d857d6d),
  s8-step400 (bf21ae6f) and s8-final (3d599685) \\
Repair-30B & first run: ftajwar/step\_10\_uniagent to step\_200\_uniagent; second run: ftajwar/step\_10\_uniagent\_ours to step\_130\_uniagent\_ours; logs: datasets/ftajwar/uniagent-qwen3-30b-a3b-r2e-rollouts (85924b2b)
  and -r2e\_moe\_maxrl\_09111923 (bd9d36cd); imitation: max-rl/sft\_last200\_qwen3\_30b\_a3b\_r2e\_checkpoints (d8d4cbf4) \\
Repair-32B & PGCodeLLM/AgenticRL-blackbox-260401\_231502\_cd7fb81c (baed6826) \\
\bottomrule
\end{tabularx}
\end{table}

The second Repair-30B run trains on successes only, as in the basic estimator of Tajwar et al. \citep[eq. 9]{tajwar2026maxrl}; the algorithm that they use in practice also pushes failures down (their Algorithm 1). That prompts with
more than five successes among eight were dropped is described in neither.

\section{Things we got wrong on the way}\label{app-errors}

We list errors that a reader might repeat.

\begin{itemize}[leftmargin=1.6em, itemsep=2.5pt, topsep=4pt]
\item We first read the second Repair-30B run as ``every response is pushed down'', because all rows of its output matrix sink. When only successes are trained on, the rows of all other tokens sink by themselves. The input embedding showed that the failed responses had not been trained on at all.
\item Rescaling every step to unit size amplifies steps in which all responses got the same reward. Two early versions of our program therefore found one wrong entry in 58\% and 83\% of cases, the final one in 98\%.
\item Counting rows that an earlier interval had already moved accuses a complete log. Adam's memory moves a row for many steps after its last gradient: of 11,292 tokens that were in view before step 31 but not in steps 31 to 40, 1,585 rows moved.
\item An earlier draft called the eight rows of Appendix~\ref{app-input} unexplained. They came from the missing step that the same draft reported elsewhere.
\item Our first guess from the text alone was right in 64\% of pairs of Repair-32B, and a draft compared the weights with it. An independent check by another language-model agent built a better one, and our best now reaches 86.9\%.
\item The regression's own standard error is far too small. A draft claimed 50 standard errors where 26 to 30 are right.
\item A search threshold that raised no alarm on a correct 49B run did so with a second program, because of a single response.
\item We first gave the weight of the customer's words in Sales-27B as $-0.001$. The number was right but did not show what it seemed to show: by the same computation, trained words would have read 0.018 and not 1. Section~\ref{sec-which} now compares with what trained text would have read.
\item An early version of the test for masked reasoning read about $-0.2$ whether or not the reasoning had been trained on, because the rewards were missing from the fit; the version before it contained a wrong matrix product. The numbers in Section~\ref{sec-which} come from the corrected version, on the same six steps.
\item Our first rule for the four models of Section~\ref{sec-onelog} called a penalty real if it read more than half of its claimed size. On real texts this would have been right in only 37 to 40 of 48 claims, because Adam mutes the pushes of rare words. Another language-model agent, asked to attack the plan, found it before anything was trained; now the line is predicted from the log.
\item To set calculated penalties beside trained ones, we replayed Adam on the log. The replay divided by almost nothing for words that the model had been sure of, and the calculated penalties came out 3.9 times too weak. A floor in the division repairs it (Appendix~\ref{app-onelog}).
\end{itemize}

\end{document}